\documentclass[11pt,a4paper]{article}
\usepackage[T1]{fontenc}
\usepackage[utf8]{inputenc}
\usepackage{lmodern}
\usepackage{amsmath,amssymb,amsthm,bm,mathrsfs}
\usepackage[margin=25mm]{geometry}
\usepackage{booktabs,array,needspace}
\usepackage[authoryear,round]{natbib}
\usepackage{xcolor}
\usepackage[hidelinks]{hyperref}
\usepackage{microtype}
\usepackage{graphicx}
\usepackage{algorithm}
\usepackage{algpseudocode}
\algrenewcommand{\algorithmicrequire}{\textbf{Input:}}
\algrenewcommand{\algorithmicensure}{\textbf{Output:}}
\hypersetup{
 pdftitle={Renewable Sparse Tensor Regression via Modewise Summaries},
 pdfauthor={Wenxing Guo},
 pdfsubject={Tensor-aware renewable summaries, penalized estimation, and complete proofs},
 pdfkeywords={tensor regression, renewable estimation, Kronecker moments, subspace correction}
}
\allowdisplaybreaks[2]
\newtheorem{theorem}{Theorem}[section]
\newtheorem{proposition}[theorem]{Proposition}
\newtheorem{lemma}[theorem]{Lemma}
\newtheorem{corollary}[theorem]{Corollary}
\theoremstyle{definition}
\newtheorem{assumption}{Assumption}[section]

\theoremstyle{remark}

\DeclareMathOperator{\vecop}{vec}
\DeclareMathOperator{\tr}{tr}

\DeclareMathOperator{\sign}{sign}

\newcommand{\R}{\mathbb R}
\newcommand{\E}{\mathbb E}
\newcommand{\Prob}{\mathbb P}
\newcommand{\op}{\mathrm{op}}
\newcommand{\ind}{\mathbf 1}
\newcommand{\cB}{\mathcal B}
\newcommand{\cX}{\mathcal X}
\newcommand{\cY}{\mathcal Y}
\newcommand{\cE}{\mathcal E}
\newcommand{\pen}{\mathcal P}
\newcommand{\SOFT}{\mathcal S}

\numberwithin{equation}{section}

\newcommand{\authors}{
Wenxing Guo\textsuperscript{1},
Linglong Kong\textsuperscript{2},
Bei Jiang\textsuperscript{2}, 
Hongsheng Dai\textsuperscript{3}
}

\newcommand{\affils}{
\textsuperscript{1}
\small School of Mathematics, Statistics and Actuarial Science, University of Essex, United Kingdom,\\
\textsuperscript{2}
\small Department of Mathematical and Statistical Sciences, University of Alberta, Canada,\\
\textsuperscript{3}
\small School of Mathematics, Statistics and Physics, Newcastle University, United Kingdom.
}

\title{Renewable sparse tensor-on-tensor regression
with modewise subspace correction}

\author{\authors\\[6pt]\affils}

\date{}
\begin{document}
\maketitle

\begin{abstract}
\noindent
Low-rank tensor regression reduces coefficient complexity but does
not eliminate the quadratic storage cost of historical predictor
Gram matrices, presenting a fundamental challenge for renewable
estimation with streaming data. We propose modewise renewable tensor
regression with subspace correction (MRT-SC), a unified framework
for sparse tensor-on-tensor regression that combines structured
historical compression, penalized estimation and statistical inference.
The proposed method integrates additive modewise second moments
with empirical Gram actions on a fixed multilinear subspace,
yielding a positive semidefinite Gram surrogate that preserves the
empirical loss and gradient along retained coefficient directions,
maintains range compatibility under singular designs and admits
matrix-free computation without revisiting historical observations.
A central statistical insight is that the effect of Gram compression
on estimation depends on its interaction with the underlying
coefficient structure rather than on global approximation accuracy
alone. We derive finite-sample estimation and prediction bounds
that explicitly separate sampling variability, directional
compression error, regularization bias and numerical optimization
error. Consistency and root-sample-size convergence rates in fixed
dimensions are established under appropriate separability or
coefficient--subspace alignment conditions, together with regularity,
tuning and optimization accuracy requirements.
We further characterize the induced factor-sparsity penalty,
establish the existence of penalized solutions and develop a cyclic
block-proximal algorithm with whole-sequence convergence to a
stationary point. An independent Gaussian validation scheme provides
probabilistic bounds on compression error. Based on an independent
calibration least-squares estimator and renewable tangent-space
summaries, we develop a separate unpenalized one-step inference
procedure and establish its asymptotic normality, equivalence to
local full-data least-squares estimation and consistent sandwich
covariance estimation under suitable regularity and sample size
conditions. Simulation studies demonstrate the importance of
subspace alignment and the ability of the proposed method to
maintain estimation, prediction and coefficient support recovery
accuracy under substantial historical compression.
An empirical application to international portfolio risk forecasting
further illustrates that MRT-SC can achieve predictive accuracy
comparable to exact-Gram renewable estimation while substantially
reducing computational and storage costs. These results highlight
the statistical--computational advantages of structured historical
compression for renewable tensor regression.

\noindent\textbf{Keywords:}
Tensor-on-tensor regression;
renewable estimation;
modewise summaries;
subspace correction;
sparse regularization;
statistical inference.
\end{abstract}


\section{Introduction}
\label{sec:introduction}

Multiway observations arise naturally in modern statistical applications,
including neuroimaging, longitudinal studies, environmental monitoring and
financial risk forecasting. For example, the histories of characteristic-sorted
portfolios can be organized by market, portfolio type and lag, while their
future risks can be indexed by market and multiple firm characteristics.
Tensor regression provides a direct way to model such relationships without
treating the different modes as an undifferentiated collection of variables.
A second challenge arises when observations arrive in successive batches:
models must be updated using new data and retained information, without
repeated access to all historical observations. In this setting, the
complexity of the coefficient representation and the complexity of the
historical data representation are distinct statistical and computational
issues.

Low-rank tensor decompositions provide a foundation for structured regression
\citep{kolda2009tensor}. \citet{zhou2013tensor} developed generalized linear
models with CP-structured tensor coefficients, including sparsity-inducing
regularization, and \citet{li2018tucker} investigated Tucker regression with
mode-specific ranks. Bayesian multiway shrinkage provides another approach
to structured coefficient estimation \citep{guhaniyogi2017bayesian}.
For tensor-valued responses, \citet{sun2017store} combined low rank and
sparsity in regression on vector predictors, while \citet{lock2018tensor}
formulated regression between tensors of arbitrary orders using a contracted
product and CP-rank restriction. General risk bounds for multivariate tensor
regression under convex regularization were obtained by
\citet{raskutti2019convex}; nonconvex projected-gradient methods and their
statistical guarantees were studied by \citet{chen2019nonconvex}.
These developments substantially reduce the complexity of estimating a
coefficient tensor. They motivate our coefficient model but do not, by a
rank restriction alone, determine a compact representation of the historical
least-squares criterion.

The literature on online and renewable estimation addresses a complementary
problem. \citet{schifano2016online} developed online updating procedures for
linear models and estimating equations, and \citet{luo2020renewable}
established renewable estimation and incremental inference for generalized
linear models. Subsequent work has extended online inference to
high-dimensional generalized linear models through debiasing and retained
historical summaries \citep{luo2023online}. More directly related to tensor
learning, \citet{li2026online} studied online Riemannian gradient methods,
statistical error and regret, while \citet{wen2026inference} developed online
low-rank tensor estimation and inference via stochastic gradient descent
and online debiasing. These approaches demonstrate that low-memory
sequential tensor learning is possible. Our objective is different from
updating an iterate using only the latest stochastic gradient: we retain an
additive representation of an accumulated quadratic criterion, so that its
penalty parameters and CP rank can be changed without reconstructing the
historical data, provided the feature coordinates and probe space remain fixed.

To see the remaining storage bottleneck, let $p=\prod_{l=1}^L K_l$ and
$J$ denote the vectorized predictor and response dimensions, respectively.
For squared loss, exact renewable estimation needs only a predictor Gram
matrix, a predictor--response cross-moment, a response sum of squares and,
when fitting an intercept, first moments. The dominant second-moment arrays
have $p^2+pJ$ entries under dense storage. This cost is independent of the
accumulated sample size, but the Gram component grows quadratically in the
product of the predictor-mode dimensions. Even when the regression coefficient
has a small CP rank, a nonseparable empirical Gram need not have a small rank
or a Kronecker product structure. Reducing the coefficient parameter count
therefore does not, in general, resolve the historical Gram storage problem.

A natural starting point is the literature on separable covariance models.
The array-normal formulation of \citet{hoff2011separable} exploits
mode-specific covariance factors. \citet{linton2022quadratic} developed a
quadratic-form estimator for Kronecker covariance models, and
\citet{mccormack2025information} analyzed the corresponding partial-trace
estimator, including its asymptotic inefficiency and a rescaled alternative.
In regression, \citet{xu2024incomplete} used structured estimates of predictor
covariance and predictor--response cross-covariance to handle incomplete
longitudinal tensor observations. These works provide direct precedents for
using mode moments and covariance-based criteria in tensor regression.
However, a Kronecker product fitted from marginal mode moments generally
loses information about nonseparable interactions. The approximation
error relevant to regression need not be small merely because the baseline
preserves those moments; it depends on how the omitted covariance structure
acts on the coefficient directions.

Related matrix approximation methods also inform our construction.
Randomized range finding and Nystr\"om approximation use matrix actions to
capture low-dimensional structure \citep{halko2011finding,gittens2016revisiting}.
Frequent Directions constructs a mergeable covariance sketch in the row-stream
model \citep{ghashami2016frequent}, and Kronecker regression sketching exploits
product structure in a regression design matrix \citep{diao2018sketching}.
Low-rank approximations with structured residuals appear in spatial covariance
estimation \citep{sang2012fullscale} and factor-based high-dimensional
covariance estimation \citep{fan2013large}. There is also a direct algebraic
connection with block BFGS: when the projected cores are nonsingular, the
completion used below has the same form as the block Hessian update of
\citet{gao2018block}. In contrast to a quasi-Newton curvature update along
optimization directions, our completion uses a baseline constructed from
additive tensor mode moments and empirical actions on a fixed product
subspace. Its role is to define a renewable regression criterion, including
when empirical mode moments or projected cores are singular.

We propose modewise renewable tensor regression with subspace correction
(MRT-SC). Let $\bm G_b$ be the empirical predictor Gram after batch $b$,
$\bm K_b$ its trace-normalized Kronecker mode-moment baseline, and $\bm W$
an orthonormal product basis of dimension $q$. The corrected Gram is
\[
 \bm S_b=\bm K_b-\bm K_b\bm W(\bm W^\top\bm K_b\bm W)^\dagger
                 \bm W^\top\bm K_b
       +\bm V_b(\bm W^\top\bm V_b)^\dagger\bm V_b^\top,
 \qquad \bm V_b=\bm G_b\bm W.
\]
The empirical action $\bm V_b$ is renewable and the Moore--Penrose inverses
permit singular projected cores. The completion preserves the empirical
Gram on the probe space and replaces only the residual generalized
Schur complement by its mode-moment counterpart. The coefficient factors
are not constrained to this subspace. The central contribution is not a
new low-rank tensor decomposition, partial-trace estimator or matrix
completion identity in isolation, but a renewable statistical framework
that links structured historical compression to regression accuracy,
optimization and inference.

The main contributions are as follows.
\begin{enumerate}
 \item Renewable summaries and operator geometry. We establish
 positive semidefiniteness, exact interpolation on the probe space and
 range compatibility even for singular empirical mode moments. A matrix-free
 representation uses two Kronecker operators and one low-rank term. With
 fixed feature coordinates and probe bases, the underlying summaries are
 additive and partition invariant. Excluding coefficient factors, first
 moments and optional validation summaries, the retained and cached state
 scales as
 \[
 O\!\left(\sum_{l=1}^L K_l^2+pJ+pq+q^2+\sum_{l=1}^L K_lq_l\right),
 \]
 rather than $O(p^2+pJ)$ for dense exact-Gram renewal. The exact $pJ$
 cross-moment remains a storage cost.

 \item Directional approximation and statistical accuracy.
 For the coefficient matrix $\bm C$ and
 $\bm E_b=\bm S_b-\bm G_b$, we show that the loss and coefficient-gradient
 errors are controlled, respectively, by
 $\tfrac12\|\bm E_b\|_{\mathrm{op}}\eta_W(\bm C)^2$ and
 $\|\bm E_b\|_{\mathrm{op}}\eta_W(\bm C)$, where
 $\eta_W(\bm C)=\|(\bm I_p-\bm W\bm W^\top)\bm C\|_F$.
 Both errors vanish on the retained coefficient directions. An optional
 independent Gaussian validation summary bounds the compression error
 probabilistically. Under the stated sampling, regularity and optimization
 conditions, we obtain consistency and fixed-dimensional root-sample-size
 rates through two sufficient mechanisms: separable population predictor
 second moments, or alignment of the true coefficient with the probe
 space. We also characterize the population target when distortion persists.

 \item Sparse estimation and numerical convergence.
 The CP-rank restriction is combined with an entrywise $\ell_1$ penalty on
 the factors and a quadratic penalty on the reconstructed coefficient.
 The possible nonclosedness of CP-rank-constrained coefficient sets
 \citep{desilva2008rank} makes existence nontrivial. We establish compact
 penalized sublevels and existence, develop a matrix-free cyclic block
 proximal algorithm, and prove convergence to a stationary point using
 the Kurdyka--{\L}ojasiewicz framework \citep{bolte2014palm}. The statistical
 error bounds explicitly retain the global objective value gap: stationary
 convergence alone does not establish the required statistical accuracy.

 \item Renewable inference in a regular local model.
 Building on classical one-step estimation \citep{lecam1956}, we construct
 separate frozen-tangent summaries for an unpenalized one-step estimator
 around a sufficiently accurate independent calibration pilot. Under the
 stated fixed-dimensional regularity and sampling conditions, these summaries
 yield local full-data least-squares equivalence, asymptotic normality and
 consistent sandwich covariance estimation. This is an inference procedure
 for a prespecified regular model, not a claim of automatic post-selection
 inference for the penalized CP estimator.
\end{enumerate}
Simulation studies investigate the statistical and computational performance of the proposed framework under separable and nonseparable predictor designs, varying degrees of subspace alignment, and different tensor structures. An empirical application to international portfolio risk forecasting further illustrates the practical utility of MRT-SC in substantially reducing computational and historical storage costs while maintaining predictive accuracy comparable to exact-Gram renewable estimation.

The remainder of the paper is organized as follows. Section~\ref{sec:general_model}
introduces the tensor model and penalty geometry. Section~\ref{sec:summaries}
develops renewable modewise summaries, subspace correction and approximation
certification. Section~\ref{sec:renewable} presents penalized estimation and
the deterministic optimization algorithm, and Section~\ref{sec:theory}
establishes the statistical results and renewable inference procedure.
The subsequent sections report simulation studies, the international portfolio
risk forecasting application (Section~\ref{sec:empirical}) and concluding
remarks. Proofs and additional technical details are provided in the appendices.

\section{Tensor model and coefficient geometry}
\label{sec:general_model}

\subsection{Regression, ordering and the estimation target}
\label{subsec:model_ordering}

Batch $h$ contains observations indexed by a deterministic set
$\mathcal I_h$, with $|\mathcal I_h|=n_h\ge1$ and
$N_b=\sum_{h=1}^b n_h$ and $N_0=0$. Relabel the disjoint batches
in arrival order so that $\mathcal I_h=\{N_{h-1}+1,\ldots,N_h\}$.
For $L,M\ge1$, the primary model has zero intercept:
\begin{equation}
 \cY_i=\langle\cX_i,\cB_0\rangle_L+\cE_i,\qquad
 \cX_i\in\R^{K_1\times\cdots\times K_L},\quad
 \cY_i\in\R^{J_1\times\cdots\times J_M}.
 \label{eq:tensor_model}
\end{equation}
The contracted product sums over all predictor indices.
The coefficient tensor has dimensions
$K_1\times\cdots\times K_L\times J_1\times\cdots\times J_M$.
Let $p=\prod_l K_l$, $J=\prod_m J_m$, and declare the first
index to vary fastest within each predictor and response
vectorization. The corresponding predictor-by-response
matricization $\bm C_0\in\R^{p\times J}$ satisfies
\begin{equation}
 \bm y_i=\bm C_0^\top\bm x_i+\bm e_i,\qquad
 \bm Y^{(h)}=\bm X^{(h)}\bm C_0+\bm E^{(h)},
 \label{eq:vectorized_model}
\end{equation}
where $\bm x_i=\vecop(\cX_i)$, $\bm y_i=\vecop(\cY_i)$ and
$\bm e_i=\vecop(\cE_i)$. The rows of
$\bm X^{(h)}$, $\bm Y^{(h)}$ and $\bm E^{(h)}$ are respectively
$\bm x_i^\top$, $\bm y_i^\top$ and $\bm e_i^\top$, $i\in\mathcal I_h$.
Define the cumulative matrices
\begin{equation}
\begin{aligned}
 \bm X_{1:b}&=\begin{pmatrix}\bm X^{(1)}\\\vdots\\\bm X^{(b)}\end{pmatrix}
        \in\R^{N_b\times p},&
 \bm Y_{1:b}&=\begin{pmatrix}\bm Y^{(1)}\\\vdots\\\bm Y^{(b)}\end{pmatrix}
        \in\R^{N_b\times J},\\
 \bm E_{1:b}&=\begin{pmatrix}\bm E^{(1)}\\\vdots\\\bm E^{(b)}\end{pmatrix}
        \in\R^{N_b\times J},&
 \bm Y_{1:b}&=\bm X_{1:b}\bm C_0+\bm E_{1:b}.
\end{aligned}
\label{eq:cumulative_model}
\end{equation}
Matricization preserves inner products and Frobenius norms.
The cumulative matrices are notation for analysis, not retained state.
Throughout, $\bm e_j^{[k]}$ denotes the $j$th canonical basis vector of
$\R^k$, distinct from the regression error $\bm e_i$.

For fixed $R\ge1$, define
\begin{equation}
 \cB(\Theta)=
 \sum_{r=1}^R
 \bm p_{1r}\circ\cdots\circ\bm p_{Lr}
 \circ\bm q_{1r}\circ\cdots\circ\bm q_{Mr}.
 \label{eq:cp}
\end{equation}
Here $\circ$ denotes the outer product of vectors,
$\bm P_l=[\bm p_{l1},\ldots,\bm p_{lR}]$ and
$\bm Q_m=[\bm q_{m1},\ldots,\bm q_{mR}]$.
Put $D=L+M$, $\bm F_l=\bm P_l$, $\bm F_{L+m}=\bm Q_m$,
$I_l=K_l$, and $I_{L+m}=J_m$.
The full factor tuple is $\Theta=(\bm F_1,\ldots,\bm F_D)$.
With $\odot$ denoting the columnwise Kronecker product,
\begin{equation}
 \bm C(\Theta)=
  (\bm P_L\odot\cdots\odot\bm P_1)
  (\bm Q_M\odot\cdots\odot\bm Q_1)^\top.
 \label{eq:cp_matricization}
\end{equation}
We assume that $\bm C_0$ belongs to
$\mathcal C_R=\{\bm C(\Theta):\Theta\}$.
The number $R\sum_d I_d$ counts raw factor entries, not
necessarily identifiable coordinates.

Factor permutations and compensating rescalings leave
$\cB(\Theta)$ unchanged. Matrix factorizations admit additional
changes of basis. The basic target is therefore $\cB_0$.
No factor identification is inferred from alternating optimization.
Rank underfitting changes the target. Rank overfitting can preserve
coefficient consistency while making the factor representation
singular, which matters for the regular inference model in
Section~\ref{sec:inference}.

\subsection{Penalty geometry without arbitrary factor normalization}

Let $\|\cdot\|_1$ denote the entrywise $\ell_1$ norm. Define
\begin{equation}
 \pen(\Theta)=\sum_{d=1}^D\|\bm F_d\|_1,\qquad
 \rho_R(\bm C)=
 \begin{cases}
  \displaystyle\inf_{\Theta:\,\bm C(\Theta)=\bm C}\pen(\Theta),
       &\bm C\in\mathcal C_R,\\[2pt]
  +\infty,&\bm C\notin\mathcal C_R.
 \end{cases}
 \label{eq:induced_penalty}
\end{equation}
Unlike $\|\bm C\|_1$, $\rho_R$ profiles a factor-entry penalty over
all CP representations with rank at most $R$.

\begin{proposition}[Induced-penalty geometry]
\label{prop:profile_geometry}
For every $\bm C\in\mathcal C_R$, the infimum in
\eqref{eq:induced_penalty} is attained. The function $\rho_R$ is lower
semicontinuous, with compact sublevel sets, and
\begin{equation}
 \rho_R(\bm C)\ge D\|\bm C\|_1^{1/D}.
 \label{eq:penalty_lower}
\end{equation}
Equality holds for zero and CP-rank-one coefficients. Every minimizing
representation satisfies
\[
 \|\bm f_{1r}\|_1=\cdots=\|\bm f_{Dr}\|_1,
 \qquad r=1,\ldots,R,
\]
where $\bm f_{dr}=\bm F_d[:,r]$; a zero component has all factors zero.
\end{proposition}

For $\omega_r=\prod_{d=1}^D\|\bm f_{dr}\|_1>0$, optimal
rescaling follows from the arithmetic--geometric mean inequality:
\begin{equation}
 \min_{\substack{t_d>0,\;d=1,\ldots,D\\\prod_{d=1}^D t_d=1}}
 \sum_{d=1}^D t_d\|\bm f_{dr}\|_1
 =D\omega_r^{1/D},\qquad
 t_d^*=\frac{\omega_r^{1/D}}{\|\bm f_{dr}\|_1}.
 \label{eq:optimal_component_balance}
\end{equation}
Let $\mathcal A$ be the set of matricizations of
$\bm u_1\circ\cdots\circ\bm u_D$ with $\|\bm u_d\|_1=1$ for all $d$.
Then $\|\bm A\|_1=1$ for every $\bm A\in\mathcal A$.

\begin{proposition}[Component representation and scaling laws]
\label{prop:component_penalty_geometry}
For $D\ge2$ and $\bm C\in\mathcal C_R$,
\begin{equation}
 \rho_R(\bm C)=D
 \min_{\substack{\omega_r\ge0,\;\bm A_r\in\mathcal A\\
                 \sum_{r=1}^R\omega_r\bm A_r=\bm C}}
 \sum_{r=1}^R\omega_r^{1/D}.
 \label{eq:component_penalty_representation}
\end{equation}
Moreover, for $a\in\mathbb R$ and $R'\ge R$,
\begin{equation}
 \rho_R(a\bm C)=|a|^{1/D}\rho_R(\bm C),\qquad
 \rho_{R'}(\bm C)\le\rho_R(\bm C).
 \label{eq:penalty_homogeneity}
\end{equation}
For $\bm C_j\in\mathcal C_{R_j}$, $j=1,2$,
\begin{equation}
 \rho_{R_1+R_2}(\bm C_1+\bm C_2)
 \le\rho_{R_1}(\bm C_1)+\rho_{R_2}(\bm C_2).
 \label{eq:penalty_rank_subadditivity}
\end{equation}
Equality in \eqref{eq:penalty_lower} holds if and only if
$\bm C=\bm0$ or $\bm C$ has CP rank one. In particular, $\rho_R$ is
nonconvex.
\end{proposition}

For $\omega>0$ and $0<a<1$,
\[
 D\{(a\omega)^{1/D}+[(1-a)\omega]^{1/D}\}
 >D\omega^{1/D}.
\]
Thus redundant component splitting increases the balanced penalty,
without implying rank selection consistency or factor identifiability.
Although $\mathcal C_R$ need not be closed for $D\ge3$
\citep{desilva2008rank,kolda2009tensor}, compact sublevels imply
\[
 \bm C_k\in\mathcal C_R,\quad
 \bm C_k\to\bm C\notin\mathcal C_R
 \quad\Longrightarrow\quad \rho_R(\bm C_k)\to+\infty.
\]
This property underlies the existence result in Section~\ref{sec:renewable}.

For $D\ge2$, $\lambda>0$ and any $f$ continuously differentiable near
$\bm0$, there exists $K<\infty$ such that, locally,
\begin{equation}
 f(\bm C)+\lambda\rho_R(\bm C)-f(\bm0)
 \ge -K\|\bm C\|_F+\lambda D\|\bm C\|_F^{1/D}.
 \label{eq:zero_penalty_barrier}
\end{equation}
Since $1/D<1$, zero is a strict local minimizer of the profiled
criterion and the all-zero factor tuple is a strict local minimizer of
$f\{\bm C(\Theta)\}+\lambda\pen(\Theta)$. Hence nonzero
initializations are required to explore nonzero solutions.
The local lower regularity in Section~\ref{sec:theory} remains an additional
assumption. Equation~\eqref{eq:optimal_component_balance} characterizes
minimizing representations, not a normalization constraint for proximal
iterations.

\subsection{Feature maps, centering and the renewable estimation target}
\label{subsec:feature_centering}
\noindent
For a raw predictor $\bm U_i$, let
$\cX_i=\mathcal T(\bm U_i)\in\R^{K_1\times\cdots\times K_L}$
and $\bm x_i=\vecop(\cX_i)$. The feature map $\mathcal T$
(including imputation and scaling) and any response transformation are
fixed across production batches. For an observation-wise summary $\psi$,
\begin{equation}
 \mathcal S_b=\sum_{h=1}^b\sum_{i\in\mathcal I_h}
 \psi\{\mathcal T(\bm U_i),\bm y_i\}.
 \label{eq:feature_map_additivity}
\end{equation}
Partition invariance holds under a common map; batch-specific maps
$\mathcal T_h$ generally do not reproduce this state. A new map must
be recoverable from the retained state or applied in a new production
epoch. For an independently calibrated map and probe, the assumptions
and probability statements are conditional on calibration; varying
calibration maps require uniform control or a joint-limit argument.

Consider nonsingular modewise transformations
\begin{equation}
 \bm T_x=\bm T_L^{(x)}\otimes\cdots\otimes\bm T_1^{(x)},\qquad
 \bm T_y=\bm T_M^{(y)}\otimes\cdots\otimes\bm T_1^{(y)},
 \label{eq:feature_mode_transform}
\end{equation}
where $\otimes$ denotes the Kronecker product,
$\bm T_l^{(x)}$ and $\bm T_m^{(y)}$ are square
matrices of sizes $K_l$ and $J_m$, respectively.
Under the model
\begin{equation}
 \bm y_i=\bm\alpha_0+\bm C_0^\top\bm x_i+\bm e_i,
 \qquad \mathbb E(\bm e_i\mid\bm x_i)=\bm0,
 \label{eq:feature_intercept_model}
\end{equation}
with $\bm\alpha_0\in\R^J$, a known intercept can be subtracted;
an unknown intercept is profiled as below. Fixed affine transformations
$\bm x_i^*=\bm T_x(\bm x_i-\bm a_x)$ and
$\bm y_i^*=\bm T_y(\bm y_i-\bm a_y)$ yield
\begin{equation}
 \begin{aligned}
 \bm C_0^*&=\bm T_x^{-\top}\bm C_0\bm T_y^\top,\qquad
 \bm\alpha_0^*=\bm T_y(\bm\alpha_0+\bm C_0^\top\bm a_x-\bm a_y),\qquad
 \bm e_i^*=\bm T_y\bm e_i.
 \end{aligned}
 \label{eq:feature_coefficient_transform}
\end{equation}
The transformed factors are
$\bm p_{\ell r}^*=(\bm T_\ell^{(x)})^{-\top}\bm p_{\ell r}$ and
$\bm q_{mr}^*=\bm T_m^{(y)}\bm q_{mr}$. Invertibility therefore preserves
CP rank. If $\operatorname{Cov}(\bm x_i)=\bm\Sigma_L\otimes\cdots\otimes\bm\Sigma_1$,
then
\begin{equation}
 \operatorname{Cov}(\bm x_i^*)=
 \bigotimes_{\ell=L}^{1}\{\bm T_\ell^{(x)}\bm\Sigma_\ell(\bm T_\ell^{(x)})^\top\},
 \label{eq:feature_covariance_transform}
\end{equation}
where $\bigotimes_{\ell=L}^{1}$ denotes the ordered
Kronecker product taken from mode $L$ to mode $1$.
Neither penalty magnitude nor factor support is generally invariant
under these transformations; nonsingular diagonal rescaling preserves
factor support but not necessarily penalty magnitude. No such
preservation is assumed for a generic nonlinear map.

Set $\bm\mu_x=\mathbb E\bm x_i$, $\bm\mu_y=\mathbb E\bm y_i$,
$\bm x_i^\circ=\bm x_i-\bm\mu_x$, $\bm y_i^\circ=\bm y_i-\bm\mu_y$ and
$\bm\Sigma_{x,c}=\operatorname{Cov}(\bm x_i)$. A zero intercept does
not require $\bm\mu_x=\bm0$. Under \eqref{eq:feature_intercept_model},
\begin{equation}
 \begin{aligned}
 \bm\mu_y&=\bm\alpha_0+\bm C_0^\top\bm\mu_x,\\
 \bm y_i^\circ&=\bm C_0^\top\bm x_i^\circ+\bm e_i,\qquad
 \mathbb E(\bm e_i\mid\bm x_i^\circ)=\bm0.
 \end{aligned}
 \label{eq:population_centered_model}
\end{equation}
With $\bm\Delta=\bm C-\bm C_0$, profiling the unpenalized intercept gives
\begin{equation}
 \begin{aligned}
 \bm\alpha(\bm C)&=\bm\mu_y-\bm C^\top\bm\mu_x,\\
 \mathcal L_c(\bm C)&=\tfrac12\mathbb E
       \|\bm y_i^\circ-\bm C^\top\bm x_i^\circ\|_2^2,\\
 \mathcal L_c(\bm C)-\mathcal L_c(\bm C_0)
   &=\tfrac12\operatorname{tr}(\bm\Delta^\top\bm\Sigma_{x,c}\bm\Delta).
 \end{aligned}
 \label{eq:population_profile_risk}
\end{equation}
Thus $\bm\Sigma_{x,c}\succ0$ identifies the slope uniquely. With an
unknown intercept, separability concerns $\bm\Sigma_{x,c}$ rather than
$\bm\Sigma_x=\bm\Sigma_{x,c}+\bm\mu_x\bm\mu_x^\top$.

Write $\bar{\bm x}_b,\bar{\bm y}_b$ for cumulative means and
$\bar{\bm x}^{(h)},\bar{\bm y}^{(h)}$ for batch means. The empirical
profiled intercept is
\begin{equation}
 \widehat{\bm\alpha}_b(\bm C)=\bar{\bm y}_b-\bm C^\top\bar{\bm x}_b.
 \label{eq:feature_profile_intercept}
\end{equation}
The distinction between global and batchwise centering follows from
\begin{equation}
 \begin{aligned}
 \sum_{i\le N_b}(\bm x_i-\bar{\bm x}_b)(\bm y_i-\bar{\bm y}_b)^\top
 &=\sum_{h=1}^b\sum_{i\in\mathcal I_h}
    (\bm x_i-\bar{\bm x}^{(h)})(\bm y_i-\bar{\bm y}^{(h)})^\top
 +\sum_{h=1}^b n_h(\bar{\bm x}^{(h)}-\bar{\bm x}_b)
                      (\bar{\bm y}^{(h)}-\bar{\bm y}_b)^\top.
 \end{aligned}
 \label{eq:between_batch_centering}
\end{equation}
The same identity with $\bm y_i=\bm x_i$ applies to the Gram.
Global centering instead retains
$\sum_{i\le N_b}\bm x_i$ and $\sum_{i\le N_b}\bm y_i$ together with
raw second moments ($p+J$ additional entries); see
Section~\ref{subsec:centering} for the exact summary updates.

Define $\bm d_{x,b}=\bar{\bm x}_b-\bm\mu_x$,
$\bar{\bm e}_b=N_b^{-1}\sum_{i\le N_b}\bm e_i$ and
\begin{equation}
 \bm G_b^\circ=\frac1{N_b}\sum_{i\le N_b}\bm x_i^\circ(\bm x_i^\circ)^\top,
 \qquad
 \bm T_b^\circ=\frac1{N_b}\sum_{i\le N_b}\bm x_i^\circ\bm e_i^\top.
 \label{eq:population_centered_summaries}
\end{equation}
Let $(\bm G_b^c,\bm M_b^c)$ be the globally sample-centered Gram and
cross-moment, and let $\bm S_b^\circ,\bm S_b^c$ be the corresponding
population- and sample-centered corrected empirical operators of
Section~\ref{sec:summaries} with common fixed probe $\bm W$. The superscript $\circ$
denotes population centering of the observations, not a population limit.

\begin{proposition}[Centered slope and compression error]
\label{prop:centered_renewal_rates}
Suppose \eqref{eq:feature_intercept_model} holds with i.i.d. pairs
$(\bm x_i,\bm e_i)$, fixed dimensions, rank bound and orthonormal
multilinear probe, $\bm C_0\in\mathcal C_R$, $\bm\Sigma_{x,c}\succ0$, and
\[
 \mathbb E\|\bm x_i\|_2^4+\mathbb E\|\bm e_i\|_2^2
 +\mathbb E(\|\bm x_i\|_2^2\|\bm e_i\|_2^2)<\infty.
\]
Then
\begin{equation}
 \begin{aligned}
 \bm M_b^c&=\bm G_b^c\bm C_0+\bm T_b^c,\qquad
 \bm T_b^c=\bm T_b^\circ-\bm d_{x,b}\bar{\bm e}_b^\top,\qquad
 \bm G_b^c=\bm G_b^\circ-\bm d_{x,b}\bm d_{x,b}^\top.
 \end{aligned}
 \label{eq:centered_score_identity}
\end{equation}
At deterministic analysis times, we have
\begin{equation}
 \begin{aligned}
 \|\bm T_b^c-\bm T_b^\circ\|_F+
 \|\bm G_b^c-\bm G_b^\circ\|_{\mathrm{op}}&=O_p(N_b^{-1}),\\
 \|\bm T_b^c\|_F+
 \|\bm G_b^c-\bm\Sigma_{x,c}\|_{\mathrm{op}}&=O_p(N_b^{-1/2}),\\
 \|\bm S_b^c-\bm S_b^\circ\|_{\mathrm{op}}&=O_p(N_b^{-1}).
 \end{aligned}
 \label{eq:centered_moment_rates}
\end{equation}
Moreover, $\bm S_b^c\to_p\bm S_c^*\succ0$, where $\bm S_c^*$ is the
corrected population operator constructed from $\bm\Sigma_{x,c}$.
If either $\bm\Sigma_{x,c}=\bm\Sigma_L\otimes\cdots\otimes\bm\Sigma_1$
with $\bm\Sigma_\ell\succ0$ or $\bm C_0=\bm W\bm B_0$, then
\begin{equation}
 \|(\bm S_b^c-\bm G_b^c)\bm C_0\|_F=O_p(N_b^{-1/2}).
 \label{eq:centered_directional_error}
\end{equation}
Under the alignment condition, $(\bm S_b^c-\bm G_b^c)\bm C_0=\bm0$
for every sample.
\end{proposition}

Proposition~\ref{prop:centered_renewal_rates} provides the required
stochastic orders without assuming independence of the
sample-centered observations.
For the intercept estimator
$\widehat{\bm\alpha}_b
=\widehat{\bm\alpha}_b(\widehat{\bm C}_b)$,
we have
\begin{equation}
 \widehat{\bm\alpha}_b-\bm\alpha_0
 =\bar{\bm e}_b
 -(\widehat{\bm C}_b-\bm C_0)^\top\bar{\bm x}_b.
 \label{eq:intercept_error_identity}
\end{equation}
Thus, if
$\|\widehat{\bm C}_b-\bm C_0\|_F=O_p(r_b)$
with $r_b\to0$, then
\[
 \|\widehat{\bm\alpha}_b-\bm\alpha_0\|_2
 =O_p(N_b^{-1/2}+r_b).
\]
Joint intercept--slope inference is developed in
Section~\ref{sec:inference}.

\section{Modewise renewable summaries and subspace correction}
\label{sec:summaries}

\subsection{Additive mode moments and Kronecker approximation}

For the accumulated sample $i\le N_b$, define
\begin{equation}
\begin{aligned}
 \bm G_b&=\frac{1}{N_b}\sum_{i\le N_b}\bm x_i\bm x_i^\top
          =N_b^{-1}\bm X_{1:b}^\top\bm X_{1:b},\\
 \bm M_b&=\frac{1}{N_b}\sum_{i\le N_b}\bm x_i\bm y_i^\top
          =N_b^{-1}\bm X_{1:b}^\top\bm Y_{1:b},\\
 s_{yy,b}&=\sum_{i\le N_b}\|\bm y_i\|_2^2.
\end{aligned}
\label{eq:exact_summaries}
\end{equation}
The exact average squared loss is
\begin{equation}
 \ell_b(\bm C)=\frac{s_{yy,b}}{2N_b}-\langle\bm M_b,\bm C\rangle_F
       +\frac12\tr(\bm C^\top\bm G_b\bm C).
\label{eq:exact_loss}
\end{equation}

Let $\bm X_{i(l)}\in\R^{K_l\times(p/K_l)}$ denote
the mode-$l$ unfolding of $\cX_i$, and let
$\mathcal P_l$ denote the partial trace over all
predictor modes except $l$, under the ordering
specified in Section
\ref{prop:profile_geometry}.
Instead of retaining $\bm G_b\in\R^{p\times p}$,
retain the additive summaries
\begin{equation}
\begin{aligned}
 \bm D_{l,b}
 &=\sum_{i=1}^{N_b}
   \bm X_{i(l)}\bm X_{i(l)}^\top,
 \qquad l=1,\ldots,L,\\
 t_b
 &=\sum_{i=1}^{N_b}\|\cX_i\|_F^2,
 \qquad
 \bm S_{xy,b}
 =\sum_{i=1}^{N_b}\bm x_i\bm y_i^\top,\\
 s_{yy,b}
 &=\sum_{i=1}^{N_b}\|\bm y_i\|_2^2,
 \qquad
 N_b=\sum_{h=1}^{b}n_h.
\end{aligned}
\label{eq:mode_state}
\end{equation}
The normalized summaries satisfy
\[
\begin{aligned}
 \bm A_{l,b}
 :=\frac{\bm D_{l,b}}{N_b}
 =\mathcal P_l(\bm G_b),\qquad
 s_b
 :=\frac{t_b}{N_b}
 =\tr(\bm A_{l,b})
 =\tr(\bm G_b),\qquad
 \bm M_b
 =\frac{\bm S_{xy,b}}{N_b}.
\end{aligned}
\]
The trace identity holds for every $l=1,\ldots,L$,
so $t_b$ can be recovered from any $\bm D_{l,b}$.
The Kronecker baseline
\citep{linton2022quadratic,mccormack2025information}
is defined by
\begin{equation}
 \bm K_b=
 \begin{cases}
 s_b^{\,1-L}
 \displaystyle\bigotimes_{l=L}^{1}\bm A_{l,b},
 &s_b>0,\\
 \bm 0,&s_b=0,
 \end{cases}
 \label{eq:mode_baseline}
\end{equation}

\begin{proposition}[Mode-moment preservation and population approximation]
\label{prop:mode_population}

For every finite sample, the Kronecker baseline $\bm K_b$
defined in \eqref{eq:mode_baseline} satisfies
\begin{equation}
 \bm K_b\succeq0,\qquad
 \mathcal P_l(\bm K_b)=\bm A_{l,b},\quad l=1,\ldots,L,
 \qquad
 \operatorname{tr}(\bm K_b)=s_b.
 \label{eq:mode_preservation}
\end{equation}
Moreover, $\bm K_b$ is the unique positive semidefinite Kronecker product
of positive semidefinite mode factors having these partial traces.
\\
For i.i.d.\ predictors with finite second moments, let
$\bm\Sigma_x=\E(\bm x_i\bm x_i^\top)$,
$\bm A_l^0=\mathcal P_l(\bm\Sigma_x)$, and
$s_0=\tr(\bm\Sigma_x)>0$. Then
\begin{equation}
 \bm K_b\xrightarrow{\ p\ }\bm K_*=s_0^{\,1-L}
       \bigotimes_{l=L}^{1}\bm A_l^0.
\label{eq:mode_population_limit}
\end{equation}
If $\bm\Sigma_x=\bm\Sigma_L\otimes\cdots\otimes\bm\Sigma_1$
with positive semidefinite mode factors, then
\[
 \bm A_l^0=\bm\Sigma_l\prod_{e\ne l}\tr(\bm\Sigma_e),
 \qquad \bm K_*=\bm\Sigma_x.
\]
In fixed dimensions, $\E\|\bm x_i\|_2^4<\infty$ implies
$\|\bm K_b-\bm K_*\|_{\op}=O_p(N_b^{-1/2})$.
\end{proposition}

\begin{lemma}[Nonidentifiability from mode moments]
\label{lem:mode_information_loss}
For a $2\times2$ tensor predictor, let
$\bm D=\operatorname{diag}(1,-1)$ and $0<\epsilon<1$.
Consider the empirical Gram matrices
\[
 \bm G_\pm=\bm I_4\pm\epsilon(\bm D\otimes\bm D).
\]
Both matrices are positive definite and have identical
mode moments and trace, whereas
\(
 \|\bm G_+-\bm G_-\|_{\op}=2\epsilon.
\)
It follows that any deterministic reconstruction
$\widehat{\bm G}$ based solely on these summaries satisfies
\[
 \max_{\sigma\in\{+,-\}}
 \|\widehat{\bm G}-\bm G_\sigma\|_{\op}\ge\epsilon.
\]
In particular, mode moments alone do not uniquely determine
the empirical Gram matrix or all its associated quadratic forms.
\end{lemma}

\subsection{Multilinear subspace correction and operator geometry}

Let $\bm W_l\in\R^{K_l\times q_l}$, $1\le q_l\le K_l$, be fixed
orthonormal bases, or bases frozen after independent calibration. Put
\begin{equation}
 \bm W=\bm W_L\otimes\cdots\otimes\bm W_1,\qquad
 q=\prod_lq_l,\qquad \bm W^\top\bm W=\bm I_q.
\label{eq:probe_basis}
\end{equation}
For $\bm z_i=\bm W^\top\bm x_i$, retain the additive action summary
\begin{equation}
 \bm Z_{W,b}=\sum_{i\le N_b}\bm x_i\bm z_i^\top,\qquad
 \bm V_b=N_b^{-1}\bm Z_{W,b}=\bm G_b\bm W.
\label{eq:cross_probe}
\end{equation}
For $\bm H\succeq0$, define its Nystr\"om term and residual by
\[
 \mathcal N_W(\bm H)=\bm H\bm W(\bm W^\top\bm H\bm W)^\dagger
       \bm W^\top\bm H,\qquad
 \mathcal R_W(\bm H)=\bm H-\mathcal N_W(\bm H),
\]
where $\dagger$ is the Moore--Penrose inverse
\citep{halko2011finding}. The corrected Gram is
\begin{equation}
\begin{aligned}
 \bm S_b&=\mathcal R_W(\bm K_b)+\mathcal N_W(\bm G_b)
 =\bm K_b-\bm K_b\bm W(\bm W^\top\bm K_b\bm W)^\dagger
             \bm W^\top\bm K_b
 +\bm V_b(\bm W^\top\bm V_b)^\dagger\bm V_b^\top.
\end{aligned}
\label{eq:corrected_gram}
\end{equation}

\begin{theorem}[Positivity, empirical interpolation and range]
\label{thm:summary_geometry}
For every finite predictor sample, even when the mode
moments are singular, the corrected Gram operator
$\bm S_b$ satisfies
\begin{equation}
\begin{gathered}
 \bm S_b\succeq0,\qquad \bm S_b\bm W=\bm G_b\bm W,\\
 \operatorname{range}(\bm G_b)\subseteq
 \operatorname{range}(\bm S_b)\subseteq
 \operatorname{range}(\bm K_b).
\end{gathered}
\label{eq:summary_geometry}
\end{equation}
Let $\bm A=\bm W^\top\bm K_b\bm W$ and
$\bm B=\bm W^\top\bm G_b\bm W$. Then
\begin{equation}
\begin{aligned}
 \ker(\bm S_b)&=\ker(\bm K_b)+\bm W\ker(\bm B),\\
 \operatorname{rank}(\bm S_b)&=\operatorname{rank}(\bm K_b)
                -\operatorname{rank}(\bm A)+\operatorname{rank}(\bm B).
\end{aligned}
\label{eq:completion_kernel_rank}
\end{equation}
The sum of subspaces in \eqref{eq:completion_kernel_rank}
is direct if and only if $\bm A$ is nonsingular, since
\[
 \ker(\bm K_b)\cap\bm W\ker(\bm B)
 =\bm W\ker(\bm A).
\]
In particular, $\operatorname{range}(\bm M_b)\subseteq
\operatorname{range}(\bm S_b)$; if $\bm K_b\succ0$, then
$\bm S_b\succ0\iff\bm B\succ0$.
If $\bm K_b=\bm G_b$ or $q=p$, then $\bm S_b=\bm G_b$.
\end{theorem}

The residual has the variational characterization
\begin{equation}
 \bm v^\top\mathcal R_W(\bm H)\bm v
 =\min_{\bm a\in\R^q}
      (\bm v-\bm W\bm a)^\top\bm H(\bm v-\bm W\bm a).
\label{eq:residual_variational}
\end{equation}
For an orthogonal completion $\bm O=[\bm W,\bm W_\perp]$, write
\[
 \bm O^\top\bm H\bm O=
 \begin{pmatrix}\bm H_{11}&\bm H_{12}\\\bm H_{21}&\bm H_{22}\end{pmatrix},
 \qquad
 \bm R_H=\bm H_{22}-\bm H_{21}\bm H_{11}^\dagger\bm H_{12}.
\]
With $\bm H=\bm G_b$ or $\bm K_b$, use subscripts $G$ or $K$
on the blocks and residuals. The generalized Schur-complement form is
\begin{equation}
 \bm O^\top\bm S_b\bm O=
 \begin{pmatrix}
 \bm G_{11}&\bm G_{12}\\
 \bm G_{21}&\bm G_{21}\bm G_{11}^\dagger\bm G_{12}+\bm R_K
 \end{pmatrix}.
\label{eq:completion_schur}
\end{equation}
Thus the empirical blocks on and across the probe space are preserved,
while $\bm R_G$ is replaced by $\bm R_K$, even for singular projected cores.

\begin{proposition}[Matrix-free modewise representation]
\label{prop:mode_operator}
For $s_b>0$, define
\[
 \bm B_{l,b}=\bm A_{l,b}/s_b,\qquad
 \bm C_{l,b}=\bm B_{l,b}\bm W_l
 (\bm W_l^\top\bm B_{l,b}\bm W_l)^\dagger\bm W_l^\top\bm B_{l,b}.
\]
Then
\begin{equation}
\begin{aligned}
 \bm S_b={}&s_b\left(\bigotimes_{l=L}^{1}\bm B_{l,b}
                  -\bigotimes_{l=L}^{1}\bm C_{l,b}\right)
 +\bm V_b(\bm W^\top\bm V_b)^\dagger\bm V_b^\top.
\end{aligned}
\label{eq:matrix_free}
\end{equation}
In particular, for $\bm v=\vecop(\mathcal V)$, we have
\[
 \left(\bigotimes_{l=L}^{1}\bm B_{l,b}\right)\bm v
 =\vecop(\mathcal V\times_1\bm B_{1,b}
                       \cdots\times_L\bm B_{L,b}),
\]
where $\times_l$ denotes the mode-$l$ product; the same identity
holds for $\bm C_{l,b}$. No dense $p\times p$ array is required.
\end{proposition}

\subsection{Directional approximation and distortion certification}

Define the surrogate loss
\begin{equation}
 \widetilde\ell_b(\bm C)=\frac{s_{yy,b}}{2N_b}
       -\langle\bm M_b,\bm C\rangle_F+\frac12\tr(\bm C^\top\bm S_b\bm C).
\label{eq:surrogate_loss}
\end{equation}
Set $\bm\Pi_W=\bm W\bm W^\top$, $\bm Q_W=\bm I_p-\bm\Pi_W$,
$\bm E_b=\bm S_b-\bm G_b$, $\delta_b=\|\bm E_b\|_{\op}$, and
$\eta_W(\bm C)=\|\bm Q_W\bm C\|_F$. By \eqref{eq:completion_schur}, we obtain
\begin{equation}
 \bm E_b=\bm Q_W\bm E_b\bm Q_W
        =\bm W_\perp(\bm R_K-\bm R_G)\bm W_\perp^\top,\qquad
 \delta_b=\|\bm R_K-\bm R_G\|_{\op}.
\label{eq:residual_distortion}
\end{equation}
For $q=p$, the empty residual is interpreted as zero.

\begin{proposition}[Loss, score, and modewise leakage]
\label{prop:summary_loss}
For every $\bm C\in\R^{p\times J}$, we have
\begin{equation}
\begin{aligned}
 \widetilde\ell_b(\bm C)-\ell_b(\bm C)
 &=\tfrac12\tr\{(\bm Q_W\bm C)^\top\bm E_b(\bm Q_W\bm C)\},\\
 |\widetilde\ell_b(\bm C)-\ell_b(\bm C)|
 &\le\tfrac12\delta_b\eta_W(\bm C)^2,\\
 \|\nabla\widetilde\ell_b(\bm C)-\nabla\ell_b(\bm C)\|_F
 &=\|\bm E_b\bm C\|_F\le\delta_b\eta_W(\bm C).
\end{aligned}
\label{eq:loss_distortion}
\end{equation}
The projected score is exact for every $\bm C$:
$\bm W^\top\{\nabla\widetilde\ell_b(\bm C)-\nabla\ell_b(\bm C)\}=\bm0$.
Both the loss and full score are exact on $\bm C=\bm W\bm B$.
For the CP representation \eqref{eq:cp}, the modewise leakage satisfies
\begin{equation}
 \eta_W(\bm C)\le\sum_{r=1}^R
 \left(\prod_{m=1}^M\|\bm q_{mr}\|_2\right)
 \left\{\prod_{l=1}^L\|\bm p_{lr}\|_2^2
       -\prod_{l=1}^L\|\bm W_l^\top\bm p_{lr}\|_2^2\right\}^{1/2}.
\label{eq:cp_leakage}
\end{equation}
\end{proposition}

The factor space is not restricted by $\bm W$.
The coefficient Hessian discrepancy is $\bm I_J\otimes\bm E_b$;
in particular it vanishes on probe directions, but not necessarily elsewhere.

\begin{lemma}[Stability relative to the Kronecker baseline]
\label{lem:completion_stability}
Let $\bm A=\bm W^\top\bm K_b\bm W$ and
$\bm B=\bm W^\top\bm G_b\bm W$. Then
\begin{equation}
\begin{aligned}
 \bm E_b={}&(\bm I_p-\bm G_b\bm W\bm B^\dagger\bm W^\top)
 (\bm K_b-\bm G_b)
 (\bm I_p-\bm W\bm A^\dagger\bm W^\top\bm K_b).
\end{aligned}
\label{eq:completion_error}
\end{equation}
Taking operator norms in \eqref{eq:completion_error} yields
\begin{equation}
\begin{aligned}
 \delta_b\le{}&(1+\|\bm G_b\bm W\bm B^\dagger\|_{\op})
 (1+\|\bm K_b\bm W\bm A^\dagger\|_{\op})
 \|\bm K_b-\bm G_b\|_{\op}.
\end{aligned}
\label{eq:completion_bound}
\end{equation}
The bound is uniform whenever the oblique-projection
factors are uniformly bounded. Such boundedness is not
guaranteed when the ranks of the projected matrices
$\bm A$ and $\bm B$ change.
\end{lemma}

Let $\bm z_j^{(v)}\stackrel{\mathrm{i.i.d.}}{\sim}N(\bm0,\bm I_p)$,
$j=1,\ldots,r_v$, independently of the data, $\bm W$ and the construction
of $\bm S_b$. Put $\bm Z=[\bm z_1^{(v)},\ldots,\bm z_{r_v}^{(v)}]$
and retain the numerator of
\begin{equation}
 \bm U_b=N_b^{-1}\sum_{i\le N_b}\bm x_i(\bm x_i^\top\bm Z)=\bm G_b\bm Z.
\label{eq:validation_summary}
\end{equation}

\begin{proposition}[Probabilistic compression error bound]
\label{prop:certificate}
Let $\Phi$ be the standard normal distribution function, $r_v\ge1$,
and $0<\alpha<1$. Define
\begin{equation}
\begin{aligned}
 c_{\alpha,r_v}&=\Phi^{-1}\!\left(\frac{1+\alpha^{1/r_v}}2\right),\\
 \overline\delta_b&=c_{\alpha,r_v}^{-1}
       \max_{j\le r_v}\|(\bm S_b\bm Z-\bm U_b)_{:j}\|_2.
\end{aligned}
\label{eq:certificate}
\end{equation}
Conditionally on the data and $\bm W$,
$\Prob_{\bm Z}(\delta_b\le\overline\delta_b)\ge1-\alpha$.
On this event, \eqref{eq:loss_distortion} holds simultaneously for all
$\bm C$ with $\delta_b$ replaced by $\overline\delta_b$.
For deterministic analysis times and $\sum_b\alpha_b\le\alpha$,
\[
 \Prob_{\bm Z}\!\left(\bigcap_b
      \{\delta_b\le\overline\delta_b(\alpha_b)\}\right)\ge1-\alpha
\]
conditionally on the data and $\bm W$, including reuse of $\bm Z$.
\end{proposition}
The probabilistic bound quantifies the compression error
rather than the numerical optimization error. Its validity
requires that the construction and selection of $\bm S_b$
be independent of the Gaussian validation vectors.

\subsection{Exact renewal, storage and intercept profiling}
\label{subsec:centering}

For fixed feature coordinates and a fixed multilinear subspace basis, let $\mathcal S_b$ collect
all unnormalized summary arrays in \eqref{eq:mode_state},
\eqref{eq:cross_probe}, and, optionally, \eqref{eq:validation_summary}.
Then
\begin{equation}
 \mathcal S_b=\mathcal S_{b-1}+\Delta\mathcal S_b
             =\sum_{h=1}^b\Delta\mathcal S_h,
 \qquad \Delta\mathcal S_h=\sum_{i\in\mathcal I_h}\psi(\bm x_i,\bm y_i),
\label{eq:summary_merge}
\end{equation}
where $\psi$ collects the corresponding observation-wise contributions.
In exact arithmetic, $\mathcal S_b$ and hence $\widetilde\ell_b$ are
partition invariant; generally $\widetilde\ell_b\ne\ell_b$.

Excluding CP factors and optional validation summaries,
the total storage complexity is
\begin{equation}
 O\!\left(\sum_l K_l^2+pq+pJ+q^2+\sum_lK_lq_l\right),
\label{eq:storage}
\end{equation}
including a derived $q\times q$ core and implicit mode bases. Additional
storage is $R\sum_d I_d$ for factors and $2pr_v$ for validation.
After core preparation, the dense arithmetic costs satisfy
\begin{equation}
\begin{aligned}
 \operatorname{cost}(\bm S_b\bm v)&=O\!\left(p\sum_lK_l+pq+q^2\right),\\
 \operatorname{cost}(\Delta\mathcal S_b)&=O\!\left(n_b\left[p\sum_lK_l+pq+pJ\right]\right)
\end{aligned}
\label{eq:renewal_cost}
\end{equation}
for the basic state, with an additional $O(n_bpr_v)$ for validation.
The $pJ$ cross-moment remains exact and $q=\prod_lq_l$.

For $\bm W'=\bm W\bm T$, $\bm T^\top\bm T=\bm I$,
\(
 \bm V_b'=\bm V_b\bm T=\bm G_b\bm W'.
\)
Actions outside $\operatorname{range}(\bm W)$ are not recoverable in
general from the basic retained state (see Appendix~\ref{app:summary}).
The two-Kronecker formula requires a product subspace. Data-adaptive
reductions preserve the algebra but require separate statistical analysis;
changes of coefficient rank or penalties do not require new summaries.
Additionally retain $\bm s_{x,b}=\sum_{i\le N_b}\bm x_i$ and
$\bm s_{y,b}=\sum_{i\le N_b}\bm y_i$. Put
$\overline{\bm x}=\bm s_{x,b}/N_b$, $\overline{\bm y}=\bm s_{y,b}/N_b$,
and let $\overline{\bm X}_{(l)}$ be the corresponding predictor mean
unfolding. For an unpenalized intercept, the profiled estimator is
\[
 \widehat{\bm\alpha}_b(\bm C)=\overline{\bm y}-\bm C^\top\overline{\bm x}.
\]
The globally centered summaries are
\begin{equation}
\begin{aligned}
 \bm A_{l,b}^c&=\bm A_{l,b}-\overline{\bm X}_{(l)}\overline{\bm X}_{(l)}^\top,
 &s_b^c&=s_b-\|\overline{\bm x}\|_2^2,\\
 \bm V_b^c&=\bm V_b-\overline{\bm x}(\bm W^\top\overline{\bm x})^\top,
 &\bm M_b^c&=\bm M_b-\overline{\bm x}\,\overline{\bm y}^\top,\\
 s_{yy,b}^c&=s_{yy,b}-N_b\|\overline{\bm y}\|_2^2,
 &\bm U_b^c&=\bm U_b-\overline{\bm x}(\overline{\bm x}^\top\bm Z).
\end{aligned}
\label{eq:centered_mode_summaries}
\end{equation}
Write $\bm X_{1:b}^c=\bm X_{1:b}-\bm1_{N_b}\overline{\bm x}^\top$ and
$\bm G_b^c=N_b^{-1}(\bm X_{1:b}^c)^\top\bm X_{1:b}^c
=\bm G_b-\overline{\bm x}\,\overline{\bm x}^\top$.
Construct $\bm K_b^c$ and $\bm S_b^c$ from these centered inputs, with
$\bm K_b^c=\bm S_b^c=\bm0$ if $s_b^c=0$. Then
\begin{equation}
\begin{aligned}
 \ell_b^c(\bm C)&=\frac{s_{yy,b}^c}{2N_b}
   -\langle\bm M_b^c,\bm C\rangle_F+\tfrac12\tr(\bm C^\top\bm G_b^c\bm C),\\
 \widetilde\ell_b^c(\bm C)&=\frac{s_{yy,b}^c}{2N_b}
   -\langle\bm M_b^c,\bm C\rangle_F+\tfrac12\tr(\bm C^\top\bm S_b^c\bm C).
\end{aligned}
\label{eq:centered_losses}
\end{equation}
Here $\ell_b^c$ is the exact loss profiled over the intercept, whereas
$\widetilde\ell_b^c$ is its renewable surrogate. All finite-sample
operator identities hold for the centered inputs, in particular
\[
 \bm S_b^c\succeq0,\qquad \bm S_b^c\bm W=\bm G_b^c\bm W,\qquad
 \operatorname{range}(\bm M_b^c)\subseteq\operatorname{range}(\bm S_b^c).
\]
If validation is retained, $\bm U_b^c=\bm G_b^c\bm Z$ and the certificate
applies to $\delta_b^c=\|\bm E_b^c\|_{\op}$, where
$\bm E_b^c=\bm S_b^c-\bm G_b^c$. The first-moment state adds $p+J$ entries. Section~\ref{subsec:feature_centering} gives the
centered statistical rates without assuming independence of the
sample-centered observations; Section~\ref{sec:inference} treats the
intercept jointly with the slope.

Proofs are given in Appendix~\ref{app:summary}; the validation argument
is in Appendix~\ref{app:statistics}.

\section{Penalized estimation and a deterministic algorithm}
\label{sec:renewable}

\subsection{Penalized objective, existence and value-gap control}

For fixed $b$, let $\lambda_{1,b}>0$, $\lambda_{2,b}\ge0$ and
$\widetilde{\bm\Gamma}_b=\bm S_b+\lambda_{2,b}\bm I_p$. Define
\begin{equation}
 \widetilde F_b(\Theta)=\widetilde\ell_b\{\bm C(\Theta)\}
 +\lambda_{1,b}\pen(\Theta)+\tfrac{\lambda_{2,b}}2\|\bm C(\Theta)\|_F^2.
 \label{eq:structured_objective}
\end{equation}
For an unknown intercept, use instead
\begin{equation}
\begin{aligned}
 \widetilde F_b^c(\Theta)&=\widetilde\ell_b^c\{\bm C(\Theta)\}
 +\lambda_{1,b}\pen(\Theta)+\tfrac{\lambda_{2,b}}2\|\bm C(\Theta)\|_F^2,\\
 \widetilde{\bm\Gamma}_b^c&=\bm S_b^c+\lambda_{2,b}\bm I_p,
 \qquad \widehat{\bm\alpha}_b=\bar{\bm y}_b-\widehat{\bm C}_b^\top\bar{\bm x}_b.
\end{aligned}
\label{eq:centered_structured_objective}
\end{equation}
All deterministic optimization results apply to this criterion after
replacing the raw loss, moments and curvature by their centered counterparts.
In particular, the value gap is measured relative to $\inf_\Theta\widetilde F_b^c(\Theta)$.
For a summed loss, replace $\lambda_{j,b}$ by $N_b\lambda_{j,b}$,
$j=1,2$. Let $\widehat\Theta_b^\star$ be a measurable global minimizer.
The statistical accuracy requirement for a numerical output is
\begin{equation}
 \widetilde F_b(\widehat\Theta_b)\le\inf_\Theta\widetilde F_b(\Theta)+\varepsilon_b,
 \qquad\varepsilon_b\ge0.
 \label{eq:structured_gap}
\end{equation}
For the primary (zero-intercept) model, define the profiled objectives,
with effective domain $\mathcal C_R$,
\begin{equation}
\begin{aligned}
 Q_b(\bm C)&=\ell_b(\bm C)+\lambda_{1,b}\rho_R(\bm C)
                         +\tfrac{\lambda_{2,b}}2\|\bm C\|_F^2,\\
 \widetilde Q_b(\bm C)&=\widetilde\ell_b(\bm C)+\lambda_{1,b}\rho_R(\bm C)
                         +\tfrac{\lambda_{2,b}}2\|\bm C\|_F^2.
\end{aligned}
 \label{eq:profiled_objectives}
\end{equation}
The centered analogues $Q_b^c,\widetilde Q_b^c$ replace
$\ell_b,\widetilde\ell_b$ by $\ell_b^c,\widetilde\ell_b^c$ in
\eqref{eq:profiled_objectives}; the penalty terms are unchanged.

\begin{proposition}[Existence, profiling and partition invariance]
\label{prop:structured_existence}
Define
\begin{equation}
 \underline f_b
 =\frac{s_{yy,b}}{2N_b}
 -\frac12\tr\left(
 \bm M_b^\top\widetilde{\bm\Gamma}_b^\dagger\bm M_b
 \right),
 \qquad
 \bm C_b^{\rm lin}
 =\widetilde{\bm\Gamma}_b^\dagger\bm M_b.
 \label{eq:objective_lower}
\end{equation}
For every finite sample, even when
$\widetilde{\bm\Gamma}_b$ is singular, the penalized
objective admits the representation
\begin{equation}
 \widetilde F_b(\Theta)
 =\underline f_b+\lambda_{1,b}\pen(\Theta)
 +\frac12
 \left\|
 \widetilde{\bm\Gamma}_b^{1/2}
 \{\bm C(\Theta)-\bm C_b^{\rm lin}\}
 \right\|_F^2.
 \label{eq:structured_square_completion}
\end{equation}
Since $\lambda_{1,b}>0$, $\widetilde F_b$ is continuous
and coercive, and its set of global minimizers is
nonempty and compact.

By Proposition~\ref{prop:profile_geometry}, the factor-space
and coefficient-space optimization problems attain the same
minimum value, denoted by
\[
 m_b:=\min_{\Theta}\widetilde F_b(\Theta)
 =\min_{\bm C\in\mathcal C_R}\widetilde Q_b(\bm C).
\]
Their minimizers and objective value gaps satisfy
\begin{equation}
\begin{aligned}
 \left\{
 \bm C(\Theta):
 \Theta\in\arg\min_{\Theta'}
 \widetilde F_b(\Theta')
 \right\}
 &=
 \arg\min_{\bm C\in\mathcal C_R}
 \widetilde Q_b(\bm C),\\
 \widetilde F_b(\Theta)-m_b
 &=
 \widetilde Q_b\{\bm C(\Theta)\}-m_b
 +\lambda_{1,b}
 \left[
 \pen(\Theta)-\rho_R\{\bm C(\Theta)\}
 \right].
\end{aligned}
\label{eq:profile_gap_decomposition}
\end{equation}
For any numerical solution $\widehat\Theta_b$,
the corresponding objective value gaps satisfy
\begin{equation}
\begin{aligned}
 0
 &\le \widetilde Q_b\{\bm C(\widehat\Theta_b)\}-m_b
 \le \widetilde F_b(\widehat\Theta_b)-m_b
 \le \widetilde F_b(\widehat\Theta_b)-\underline f_b.
\end{aligned}
\label{eq:certified_value_gap}
\end{equation}
For a given collection of accumulated observations,
with the feature coordinates, multilinear subspace basis
$\bm W$, rank bound and tuning parameters held fixed,
the objective $\widetilde F_b$ and its set of global
minimizers are invariant to the partition of the
observations into batches.
\end{proposition}

For $\widetilde{\bm\Gamma}_b\ne\bm0$, define
$g_b=\|\widetilde{\bm\Gamma}_b\|_{\op}$ and
$\beta_b=\|(\widetilde{\bm\Gamma}_b^\dagger)^{1/2}\bm M_b\|_F$.
A penalty-aware lower bound is
\begin{equation}
\begin{aligned}
 \underline f_b\le\underline f_b^{\rm pen}
 &:=\frac{s_{yy,b}}{2N_b}+\min_{u\ge0}\left\{
 \frac{u^2}{2}-\beta_bu+\lambda_{1,b}D
             \left(\frac{u}{\sqrt{g_b}}\right)^{1/D}\right\}
 \le m_b.
\end{aligned}
 \label{eq:penalty_aware_lower}
\end{equation}
If $\widetilde{\bm\Gamma}_b=\bm0$, then $m_b=\underline f_b=s_{yy,b}/(2N_b)$.
Either lower bound certifies a value gap if evaluated with certified
numerical accuracy. Exact renewal does not imply $\widetilde Q_b=Q_b$
or partition-invariant finite optimization paths.

\subsection{Matrix-free block proximal estimation and convergence}
\label{sec:algorithm}
Let $\bm a_d=\vecop(\bm F_d)\in\R^{I_dR}$ and stack all
factor entries in $\bm\theta$. With the other factors fixed,
multilinearity gives
\begin{equation}
 \vecop\{\bm C(\Theta)\}=\bm T_d(\Theta_{-d})\bm a_d,\qquad \bm T_d(\Theta_{-d})\in\R^{pJ\times I_dR}.
 \label{eq:block_map}
\end{equation}
If $v(i_1,\ldots,i_D)$ is the entry index in
$\vecop(\bm C)$ under the declared ordering, then
\begin{equation}
 [\bm T_d]_{v(i_1,\ldots,i_D),\,k+(r-1)I_d}
   =\ind\{i_d=k\}\prod_{e\ne d}F_e[i_e,r].
 \label{eq:block_entries}
\end{equation}
Up to constants, the conditional objective is
\begin{equation}
 q_{d,b}(\bm a)=\tfrac12\bm a^\top\bm H_{d,b}\bm a
                   -\bm r_{d,b}^\top\bm a+\lambda_{1,b}\|\bm a\|_1,
 \label{eq:block_objective}
\end{equation}
where
\begin{equation}
\begin{aligned}
 \bm H_{d,b}&=\bm T_d^\top
       (\bm I_J\otimes\bm S_b+\lambda_{2,b}\bm I_{pJ})\bm T_d,
 &\bm r_{d,b}&=\bm T_d^\top\vecop(\bm M_b).
\end{aligned}
 \label{eq:block_quadratic}
\end{equation}
The block Hessian is positive semidefinite, and
\begin{equation}
 \bm T_d^\top\bm T_d
   =\left(\mathop{\ast}_{e\ne d}\bm F_e^\top\bm F_e\right)
                            \otimes\bm I_{I_d},
 \label{eq:block_ridge}
\end{equation}
where $\ast$ denotes the Hadamard product.

Put $h_b(\bm C)=\widetilde\ell_b(\bm C)+\lambda_{2,b}\|\bm C\|_F^2/2$
and $f_b(\bm\theta)=h_b\{\bm C(\Theta)\}$. Then
\begin{equation}
\begin{aligned}
 \nabla_{\bm C}h_b&=\widetilde{\bm\Gamma}_b\bm C-\bm M_b,\\
 \nabla_{\bm a_d} f_b&=\bm T_d^\top\vecop(\nabla_{\bm C}h_b)
                      =\bm H_{d,b}\bm a_d-\bm r_{d,b}.
\end{aligned}
 \label{eq:structured_gradient}
\end{equation}
For a coefficient-shaped $\bm U$ with tensorization $\mathcal U_{\rm ten}$,
\begin{equation}
 [\bm T_d^\top\vecop(\bm U)]_{k+(r-1)I_d}
 =\sum_{i_e:e\ne d}\left.\mathcal U_{\rm ten}[i_1,\ldots,i_D]\right|_{i_d=k}
                      \prod_{e\ne d}F_e[i_e,r].
 \label{eq:block_adjoint}
\end{equation}
Together with \eqref{eq:matrix_free}, this avoids forming $\bm T_d$
and $\bm S_b$ explicitly.

Define $\SOFT_t(z)=\sign(z)(|z|-t)_+$ entrywise.
For a fixed margin $\nu>0$, use a reciprocal step
$\gamma_{d,b}\ge\|\bm H_{d,b}\|_{\op}+\nu$ and update
\begin{equation}
 \bm a_d^+=\SOFT_{\lambda_{1,b}/\gamma_{d,b}}
       \left\{\bm a_d-\frac{
          \bm H_{d,b}\bm a_d-\bm r_{d,b}}{\gamma_{d,b}}\right\}.
 \label{eq:structured_prox}
\end{equation}
Equivalently, $\bm a_d^+$ minimizes the strongly convex majorizer
\begin{equation}
 \langle\nabla_{\bm a_d}f_b,\bm a-\bm a_d\rangle
 +\tfrac{\gamma_{d,b}}2\|\bm a-\bm a_d\|_2^2+\lambda_{1,b}\|\bm a\|_1.
 \label{eq:block_prox_majorizer}
\end{equation}
It need not minimize $q_{d,b}$, whose KKT condition is
$\bm0\in\bm H_{d,b}\bm a-\bm r_{d,b}+\lambda_{1,b}\partial\|\bm a\|_1$.

For a computable matrix-free step bound, define
\begin{equation}
\begin{aligned}
 \overline s_b&=\|\bm K_b\|_{\op}
       +\|\bm V_b\|_{\op}^2
                         \|(\bm W^\top\bm V_b)^\dagger\|_{\op},\\
 \overline L_{d,b}
   &=(\overline s_b+\lambda_{2,b})
        \left\|\mathop{\ast}_{e\ne d}\bm F_e^\top\bm F_e\right\|_{\op}.
\end{aligned}
 \label{eq:step_bound}
\end{equation}
Then $\|\bm H_{d,b}\|_{\op}\le\overline L_{d,b}$, therefore
$\gamma_{d,b}=\overline L_{d,b}+\nu$ is valid.
The bound uses mode norms and small Gram matrices; a power-method
lower estimate alone is not a certified upper bound.

For $t>0$, define the joint proximal residual at a common tuple:
\begin{equation}
 \mathcal R_t(\bm\theta)=t^{-1}\left[\bm\theta-
     \SOFT_{t\lambda_{1,b}}\{\bm\theta-t\nabla f_b(\bm\theta)\}\right].
 \label{eq:stationary_residual}
\end{equation}
With $\mathcal F_b(\bm\theta)=\widetilde F_b(\Theta)$, we have
\begin{equation}
 \mathcal R_t(\bm\theta)=\bm0
 \iff \bm0=\partial\mathcal F_b(\bm\theta)
 =\nabla f_b(\bm\theta)+\lambda_{1,b}\partial\|\bm\theta\|_1.
 \label{eq:joint_stationarity}
\end{equation}

\begin{lemma}[Scale balance at stationary points]
\label{lem:stationary_balance}
Suppose $D\ge2$. Let $\bm C_r$ denote the matricization of the $r$th
CP component and $\bm f_{dr}=\bm F_d[:,r]$. At every stationary tuple,
\begin{equation}
 \langle\nabla_{\bm C}h_b,\bm C_r\rangle_F
 =-\lambda_{1,b}\|\bm f_{dr}\|_1,\qquad d=1,\ldots,D.
 \label{eq:stationary_scale_identity}
\end{equation}
Thus either all factors of component $r$ vanish or
$\|\bm f_{dr}\|_1=a_r>0$ for all $d$, with
\begin{equation}
 a_r\ge\left(\frac{\lambda_{1,b}}{\|\nabla_{\bm C}h_b\|_{\max}}\right)^{1/(D-1)},
 \qquad \|\bm C_r\|_1=a_r^D,
 \label{eq:stationary_component_lower}
\end{equation}
where $\|\cdot\|_{\max}$ denotes the maximum absolute entry. If
$\nabla_{\bm C}h_b=\bm0$, all stationary components vanish.
\end{lemma}

\begin{theorem}[Sufficient descent, whole-sequence convergence and stationarity rate]
\label{thm:optimization}
For a fixed finite batch state, let $\lambda_{1,b}>0$,
$\lambda_{2,b}\ge0$ and $\nu>0$.
Let $\bm\theta^{k,d}$ denote the factor tuple obtained
after updating block $d$ in sweep $k$, with
$\bm\theta^{k,0}=\bm\theta^k$ and
$\bm\theta^{k,D}=\bm\theta^{k+1}$.
Suppose that the block proximal updates in
\eqref{eq:structured_prox} are performed cyclically
without renormalization, and that the reciprocal
step sizes satisfy
\[
 \|\bm H_{d,b}^k\|_{\op}+\nu
 \le\gamma_{d,b}^k
 \le\overline\gamma_b<\infty
\]
for all $k\ge0$ and $d=1,\ldots,D$.
Here $\bm H_{d,b}^k$ denotes the block Hessian
evaluated at $\bm\theta^{k,d-1}$.
Define the block increment by
$\Delta_d^k=\bm a_d^{k+1}-\bm a_d^k$.
Then the iterates satisfy the sufficient descent inequality
\begin{equation}
\begin{aligned}
 &\widetilde F_b(\Theta^k)
 -\widetilde F_b(\Theta^{k+1})
 \ge
 \sum_{d=1}^D
 \left(
 \gamma_{d,b}^k-\frac12\|\bm H_{d,b}^k\|_{\op}
 \right)\|\Delta_d^k\|_2^2
 \ge
 \nu\|\bm\theta^{k+1}-\bm\theta^k\|_2^2.
\end{aligned}
\label{eq:descent}
\end{equation}

The sequence $\{\bm\theta^k\}_{k\ge0}$ is bounded,
has finite length and converges in Euclidean norm
to a stationary point $\bm\theta^\infty$ of
$\mathcal F_b$.
Specifically, for every fixed $t>0$, we have
\begin{equation}
\begin{gathered}
 \sum_{k\ge0}
 \|\bm\theta^{k+1}-\bm\theta^k\|_2<\infty,\\
 \bm\theta^k\longrightarrow\bm\theta^\infty,
 \qquad
 \mathcal R_t(\bm\theta^\infty)=\bm0.
\end{gathered}
\label{eq:finite_length_convergence}
\end{equation}

Let $L_b$ denote a Lipschitz constant of
$\nabla f_b$ on the convex hull of the initial
sublevel set, and define
$c_b=\overline\gamma_b+\sqrt{D}L_b$.
Then, for every $K\ge1$ and any fixed $t>0$,
the following stationarity bound holds:
\begin{equation}
\begin{aligned}
 \min_{1\le j\le K}\|\mathcal R_t(\bm\theta^j)\|_2
 &\le
 \min_{1\le j\le K}
 \operatorname{dist}
 \{\bm0,\partial\mathcal F_b(\bm\theta^j)\}
 \le
 c_b\sqrt{
 \frac{\widetilde F_b(\Theta^0)-\underline f_b}
 {\nu K}
 }.
\end{aligned}
\label{eq:stationarity_rate}
\end{equation}
In particular,
\[
 \min_{1\le j\le K}\|\mathcal R_t(\bm\theta^j)\|_2
 =O(K^{-1/2})
 \qquad\text{as }K\to\infty.
\]

\end{theorem}
The step-size condition in Theorem~\ref{thm:optimization}
can be satisfied by choosing either
\(
 \gamma_{d,b}^k=\|\bm H_{d,b}^k\|_{\op}+\nu
\)
or the computable upper bound in \eqref{eq:step_bound}
plus $\nu$. For both choices, the existence of a finite
uniform upper bound $\overline\gamma_b$ follows from
the compactness of the initial sublevel set.
The proof of Theorem~\ref{thm:optimization} relies on the Kurdyka--{\L}ojasiewicz property.
\citep{bolte2014palm};
see Appendix~\ref{app:optimization}. The $O(K^{-1/2})$ best-iterate
stationarity bound does not control the global value gap in
\eqref{eq:structured_gap}. For $D\ge2$, the all-zero tuple is absorbing;
Algorithm~\ref{alg:estimation} compares nonzero starts and the zero candidate.
If the active trace is zero, the active $\bm S_b$ and $\bm M_b$ vanish,
so the nonnegative penalties are uniquely minimized by $\Theta=\bm0$.

\begin{algorithm}[tbp]
\caption{Renewable sparse estimation with modewise subspace correction}
\label{alg:estimation}
\begin{algorithmic}[1]
\Require Fixed feature map, CP rank bound $R$, orthonormal
         mode bases $\bm W_l$, intercept option, margin $\nu>0$,
         tuning and initialization rules, residual parameter $t>0$,
         tolerance $\tau>0$, and sweep limit $K_{\max}$.
\Ensure Coefficient estimates and optimization diagnostics
        after each batch.
\State Initialize the additive summaries in \eqref{eq:mode_state}
       and \eqref{eq:cross_probe} to zero.
\State If fitting an intercept, initialize the first-moment sums.
\State If requested, generate independent Gaussian validation vectors
       and initialize the summary in \eqref{eq:validation_summary}.
\For{batch $b=1,2,\ldots$}
 \State Update all retained additive summaries using the current batch.
 \State Set $\lambda_{1,b}>0$ and $\lambda_{2,b}\ge0$.
 \State If fitting an intercept, form the globally centered summaries
        in \eqref{eq:centered_mode_summaries}; otherwise use the raw summaries.
 \If{the active trace $s_b$ (or $s_b^c$) is zero}
  \State Set the active corrected operator and $\widehat\Theta_b$ to zero.
  \State Record zero proximal residual and zero global objective value gap.
 \Else
  \State Construct the matrix-free corrected operator
         using \eqref{eq:matrix_free}.
  \State Construct nonzero initializations according to the prescribed
         rule, including the previous fit if nonzero.
  \State Include the zero factor tuple as a candidate.
  \For{each nonzero initialization}
   \State Set the sweep counter $k=0$.
   \Repeat
    \For{$d=1,\ldots,D$}
     \State Compute the block gradient using
            \eqref{eq:structured_gradient} and tensor contractions.
     \State Set $\gamma_{d,b}=L_{d,b}+\nu$ using
            \eqref{eq:step_bound}, or
            $\gamma_{d,b}=\|\bm H_{d,b}\|_{\op}+\nu$.
     \State Update the factor block using \eqref{eq:structured_prox},
            without factor renormalization.
    \EndFor
    \State Set $k\gets k+1$ and evaluate the joint proximal residual
           in \eqref{eq:stationary_residual}.
   \Until{$\|\mathcal R_t(\bm\theta)\|_2\le\tau$
          or $k=K_{\max}$}
   \State Record the objective value, proximal residual,
          sweep count and termination status.
  \EndFor
  \State Select $\widehat\Theta_b$ as the candidate with the smallest
         active penalized objective value among all valid outputs,
         including the zero candidate and sweep-limited outputs.
 \EndIf
 \State Output $\widehat{\cB}_b=\cB(\widehat\Theta_b)$ and,
        if applicable, $\widehat{\bm\alpha}_b$ from
        \eqref{eq:feature_profile_intercept}.
 \State If available, report the certified objective value-gap
        upper bound in \eqref{eq:certified_value_gap}.
 \State If validation summaries are retained, report the probabilistic
        compression error bound in \eqref{eq:certificate}.
 \State Retain the raw additive summaries and fitted factors,
        and discard the current batch when no longer required.
\EndFor
\end{algorithmic}
\end{algorithm}

\section{Statistical theory for renewable estimation and inference}
\label{sec:theory}
\label{sec:statistical_theory}

\subsection{Finite-sample bounds and consistency}

For the primary model \eqref{eq:vectorized_model}, let $\widehat{\bm C}_b=\bm C(\widehat\Theta_b)$ satisfy
\eqref{eq:structured_gap}. Define
\[
 \bm\Delta_b=\widehat{\bm C}_b-\bm C_0,\qquad
 d_b=\|\bm\Delta_b\|_F,\qquad
 \bm T_b^0=N_b^{-1}\bm X_{1:b}^{\top}\bm E_{1:b},\qquad
 \rho_0=\rho_R(\bm C_0),
\]
where $\bm E_{1:b}$ stacks the regression errors. 
Let $\bm E_b$, $\delta_b$, $\bm Q_W$ and $\eta_W$
be as defined in Section \ref{sec:summaries}.
Define the directional compression error as
$\xi_b=\|\bm E_b\bm C_0\|_F$.
By Proposition \ref{prop:summary_loss} and the regression model
\eqref{eq:vectorized_model}, we have
\begin{equation}
 \xi_b\leq\delta_b\eta_W(\bm C_0),
 \qquad
 \bm M_b=\bm G_b\bm C_0+\bm T_b^0.
\end{equation}

\begin{assumption}[Sampling conditions and asymptotic framework]
\label{ass:sampling}
The pairs $\{(\bm x_i,\bm e_i)\}_{i\ge1}$ are independent
and identically distributed, with
\(
 \E(\bm e_i\mid\bm x_i)=\bm0.
\)
The true coefficient matrix satisfies
$\bm C_0\in\mathcal C_R$, and the following moment
conditions hold:
\[
 \E\|\bm x_i\|_2^4
 +\E\|\bm e_i\|_2^2
 +\E(\|\bm x_i\|_2^2\|\bm e_i\|_2^2)<\infty.
\]
The population second-moment matrix
$\bm\Sigma_x=\E(\bm x_i\bm x_i^\top)$ is positive definite.
As $N_b\to\infty$, all mode dimensions, the rank bound
$R$ and the multilinear subspace basis $\bm W$ remain fixed.
\end{assumption}
If the multilinear subspace basis $\bm W$ is constructed
from an independent calibration sample and subsequently
held fixed, the asymptotic analysis is conducted
conditionally on the calibration sample under
Assumption~\ref{ass:sampling}.

\begin{assumption}[Local one-sided Lipschitz condition
for the induced penalty]
\label{ass:penalty}
There exist constants $r_0>0$ and $L_\rho\ge0$
such that
\[
 \rho_R(\bm C)-\rho_R(\bm C_0)
 \geq -L_\rho\|\bm C-\bm C_0\|_F
\]
for every $\bm C\in\mathcal C_R$ satisfying
$\|\bm C-\bm C_0\|_F\leq r_0$.
\end{assumption}
Assumption~\ref{ass:penalty} holds globally for
$\bm C_0=\bm0$ with $L_\rho=0$. For any nonzero
CP-rank-one coefficient $\bm C_0$, it also holds
globally with
\(
 L_\rho=D\sqrt{pJ}\|\bm C_0\|_1^{1/D-1}.
\)
For general higher-rank coefficients, this condition
remains an additional regularity assumption.

Recall the matrix $\widetilde{\bm\Gamma}_b$ defined in
Section~\ref{sec:renewable}. Define
\[
 \widetilde k_b
 =\lambda_{\min}(\widetilde{\bm\Gamma}_b),
 \qquad
 \bm A_b^{\rm sc}
 =\bm T_b^0-\bm E_b\bm C_0-\lambda_{2,b}\bm C_0,
 \qquad
 a_b=\|\bm A_b^{\rm sc}\|_F.
\]
To account for the difference between the factor penalty
and the induced coefficient penalty, define
\[
 \zeta_b
 =\pen(\widehat\Theta_b)-\rho_R(\widehat{\bm C}_b),
 \qquad
 \varepsilon_b^{\rm prof}
 =\varepsilon_b-\lambda_{1,b}\zeta_b.
\]
By \eqref{eq:profile_gap_decomposition} and the assumed
objective value-gap bound, we have
\[
 0
 \leq \widetilde Q_b(\widehat{\bm C}_b)-m_b
 \leq \varepsilon_b^{\rm prof}
 \leq \varepsilon_b.
\]
For subsequent use, define the function
\[
 B(k,a,u)=\frac{a+\sqrt{a^2+2ku}}{k},
 \qquad k>0,\quad a,u\geq0.
\]

\begin{theorem}[Joint coefficient and prediction bounds]
\label{thm:structured_rate}
For every realized sample and any numerical output
$\widehat\Theta_b$ satisfying \eqref{eq:structured_gap},
the following basic inequality holds:
\begin{equation}
\begin{aligned}
 \frac12\tr(
 \bm\Delta_b^\top\widetilde{\bm\Gamma}_b\bm\Delta_b)
 &\leq
 \langle\bm A_b^{\rm sc},\bm\Delta_b\rangle_F
 +
 \lambda_{1,b}\{\rho_0-\rho_R(\widehat{\bm C}_b)\}
 +\varepsilon_b^{\rm prof}.
\end{aligned}
\label{eq:structured_basic}
\end{equation}
If $\widetilde k_b>0$, the following global
coefficient error bound holds:
\begin{equation}
 d_b\leq
 B(\widetilde k_b,a_b,
   \lambda_{1,b}\rho_0+\varepsilon_b^{\rm prof}).
 \label{eq:structured_global_bound}
\end{equation}
If, in addition, Assumption~\ref{ass:penalty} holds
and $d_b\leq r_0$, we obtain the local
coefficient error bound
\begin{equation}
 d_b\leq
 B(\widetilde k_b,a_b+\lambda_{1,b}L_\rho,
   \varepsilon_b^{\rm prof}).
 \label{eq:structured_local_bound}
\end{equation}
Without imposing the positive definiteness of
$\widetilde{\bm\Gamma}_b$, define
\(b=\|\widetilde{\bm\Gamma}_b^{1/2}\bm\Delta_b\|_F\) and \(
 \chi_b=
 \|(\widetilde{\bm\Gamma}_b^\dagger)^{1/2}
 \bm A_b^{\rm sc}\|_F.
\)
Then the curvature-weighted coefficient error and
the empirical prediction error satisfy
\begin{equation}
\begin{aligned}
 v_b
 &\leq
 \chi_b+\sqrt{
 \chi_b^2+2(\lambda_{1,b}\rho_0+
 \varepsilon_b^{\rm prof})},\\
 N_b^{-1}\|\bm X_{1:b}\bm\Delta_b\|_F^2
 &=v_b^2-\lambda_{2,b}d_b^2
 -\tr(\bm\Delta_b^\top\bm E_b\bm\Delta_b)
 \leq v_b^2+\delta_b\eta_W(\bm\Delta_b)^2.
\end{aligned}
\label{eq:structured_prediction}
\end{equation}
Under Assumption~\ref{ass:sampling}, suppose that
\(
 \widetilde k_b^{-1}=O_p(1),~
 \xi_b=O_p(\gamma_b),~
 \varepsilon_b=O_p(e_b),
\)
where $\gamma_b$ and $e_b$ are positive deterministic
sequences satisfying
\[
 \gamma_b,e_b,\lambda_{1,b},\lambda_{2,b}\to0
 \qquad\text{as }N_b\to\infty.
\]
Then $d_b\xrightarrow{\ p \ }0$, and the following
convergence rates hold:
\begin{equation}
\begin{aligned}
 d_b
 &=O_p\left(
 N_b^{-1/2}+\gamma_b+\lambda_{2,b}
 +\sqrt{\lambda_{1,b}}+\sqrt{e_b}
 \right),\\
 d_b
 &=O_p\left(
 N_b^{-1/2}+\gamma_b+\lambda_{1,b}
 +\lambda_{2,b}+\sqrt{e_b}
 \right)
\end{aligned}
\label{eq:structured_rates}
\end{equation}
with the second rate requiring
Assumption~\ref{ass:penalty} in addition.
\end{theorem}

Although $\varepsilon_b^{\rm prof}$ may not be directly
computable, the preceding bounds remain valid with
$\varepsilon_b^{\rm prof}$ replaced by $\varepsilon_b$.
The required objective value-gap conditions cannot be
deduced from stationarity alone.
To characterize the population behaviour of the
corrected Gram operator, define, for any positive
definite matrix $\bm H\in\mathbb R^{p\times p}$,
\begin{equation}
\begin{aligned}
 \mathcal K(\bm H)
 &=\tr(\bm H)^{1-L}
   \bigotimes_{l=L}^{1}\mathcal P_l(\bm H),\\
 \mathcal S_W(\bm H)
 &=\mathcal R_W\{\mathcal K(\bm H)\}
   +\mathcal N_W(\bm H),\\
 \bm S_*&=\mathcal S_W(\bm\Sigma_x),\qquad
 \bm E_*=\bm S_*-\bm\Sigma_x.
\end{aligned}
\label{eq:population_completion_map}
\end{equation}
Here $\mathcal P_l$ denotes the partial trace operator
defined in Section~\ref{sec:summaries}.
The matrices $\bm S_*$ and $\bm E_*$ represent the
population corrected operator and the corresponding
population compression error, respectively.

\begin{theorem}[Population distortion and consistency regimes]
\label{thm:consistency_regimes}
Under Assumption~\ref{ass:sampling}, the population corrected
operator $\bm S_*$ is positive definite, and
\begin{equation}
\begin{aligned}
 \|\bm S_b-\bm S_*\|_{\op}
 +\|\bm E_b-\bm E_*\|_{\op}
 &=O_p(N_b^{-1/2}),\quad
 \xi_b
 =\|\bm E_*\bm C_0\|_F+O_p(N_b^{-1/2}).
\end{aligned}
\label{eq:population_distortion_rate}
\end{equation}
In particular, $\xi_b=O_p(N_b^{-1/2})$ if
$\bm E_*\bm C_0=\bm0$.
The condition $\bm E_*\bm C_0=\bm0$ holds under
either of the following two sufficient conditions:
\begin{align*}
 \textup{(i)}\quad
 &\bm\Sigma_x=\bm\Sigma_L\otimes\cdots\otimes\bm\Sigma_1,
 \quad \bm\Sigma_l\succ0,\quad l=1,\ldots,L,\quad
 \Longrightarrow\quad
 \bm S_*=\bm\Sigma_x,\quad
 \delta_b=O_p(N_b^{-1/2});\\
 \textup{(ii)}\quad
 &\bm C_0=\bm W\bm B_0,\quad
 \bm B_0\in\mathbb R^{q\times J}\quad
\Longrightarrow\quad
 \bm E_b\bm C_0=\bm0\quad\text{for every }b.
\end{align*}
Suppose that $\bm E_*\bm C_0=\bm0$. If
$\lambda_{1,b},\lambda_{2,b}\to0$ and
$\varepsilon_b=o_p(1)$, then
\[
 \widehat{\bm C}_b\xrightarrow{\ p\ }\bm C_0.
\]
If, in addition, Assumption~\ref{ass:penalty} holds,
$\lambda_{1,b},\lambda_{2,b}=O(N_b^{-1/2})$ and
$\varepsilon_b=O_p(N_b^{-1})$, then
\[
 \|\widehat{\bm C}_b-\bm C_0\|_F
 =O_p(N_b^{-1/2}).
\]
\end{theorem}

\begin{proposition}[Population target under nonvanishing distortion]
\label{prop:population_target}
Under Assumption~\ref{ass:sampling}, suppose that
$\lambda_{1,b},\lambda_{2,b}\to0$ and
$\varepsilon_b=o_p(1)$.
Let $\overline{\mathcal C_R}$ denote the closure of
$\mathcal C_R$, and define
\begin{equation}
\begin{aligned}
 \bm C_*^{\rm lin}
 &=\bm S_*^{-1}\bm\Sigma_x\bm C_0,\quad
 \mathcal C_*
 =\arg\min_{\bm C\in\overline{\mathcal C_R}}
 \|\bm S_*^{1/2}(\bm C-\bm C_*^{\rm lin})\|_F^2.
\end{aligned}
\label{eq:population_target}
\end{equation}
Then $\mathcal C_*$ is nonempty and compact, and
\(
 \operatorname{dist}_F
 (\widehat{\bm C}_b,\mathcal C_*)=o_p(1).
\)
\\
Furthermore, $\bm C_0\in\mathcal C_*$ if and only if
\begin{equation}
 \frac12\|\bm S_*^{1/2}(\bm C-\bm C_0)\|_F^2
 +\langle\bm E_*\bm C_0,\bm C-\bm C_0\rangle_F
 \geq0
\label{eq:population_target_condition}
\end{equation}
for every $\bm C\in\overline{\mathcal C_R}$.
Every population minimizer $\bm C_*\in\mathcal C_*$
satisfies
\[
 \|\bm C_*-\bm C_0\|_F
 \leq
 \frac{2\|\bm E_*\bm C_0\|_F}
 {\lambda_{\min}(\bm S_*)}.
\]
If $\mathcal C_*=\{\bm C_0\}$, then
$\widehat{\bm C}_b\xrightarrow{\ p\ }\bm C_0$.
In particular, $\bm E_*\bm C_0=\bm0$ ensures that
$\mathcal C_*=\{\bm C_0\}$.
\end{proposition}
The closure $\overline{\mathcal C_R}$ is used because
the set of coefficients with bounded CP rank need not
be closed. Under the stated conditions,
$\bm E_*\bm C_0=\bm0$ is sufficient but not necessary
for consistency, since the CP-rank constraint may
preserve $\bm C_0$ as the unique population minimizer
even when $\bm E_*\bm C_0\ne\bm0$.
For example, with a $2\times2$ predictor,
$\bm\Sigma_x=\operatorname{diag}(1,2,3,4)$ and
$\bm W=\bm e_1^{[2]}\otimes\bm e_1^{[2]}$,
\[
 \bm K_*=\operatorname{diag}(1.2,1.8,2.8,4.2),\qquad
 \bm S_*=\operatorname{diag}(1,1.8,2.8,4.2).
\]
For scalar response and $R\ge1$, both examples below have rank-one targets:
\[
 \bm C_0=\bm e_1^{[4]}\ \Longrightarrow\ \mathcal C_*=\{\bm e_1^{[4]}\},\qquad
 \bm C_0=\bm e_4^{[4]}\ \Longrightarrow\ \mathcal C_*=\{(20/21)\bm e_4^{[4]}\}.
\]
Conversely, with a $2\times2$ predictor, scalar response and $R=1$,
let $0<\epsilon<1$ and
\[
 \begin{aligned}
 \bm\Sigma_x&=\bm I_4+\epsilon\{\bm e_1^{[4]}(\bm e_4^{[4]})^\top
                       +\bm e_4^{[4]}(\bm e_1^{[4]})^\top\},\\
 \bm W&=\bm e_2^{[4]}=\bm e_1^{[2]}\otimes\bm e_2^{[2]},
 \qquad \bm C_0=\bm e_1^{[4]}.
 \end{aligned}
\]
Then $\bm K_*=\bm S_*=\bm I_4$, and
\begin{equation}
 \bm C_*^{\rm lin}=\bm e_1^{[4]}+\epsilon\bm e_4^{[4]},\qquad
 \mathcal C_*=\{\bm C_0\},\qquad
 \bm E_*\bm C_0=-\epsilon\bm e_4^{[4]}\ne\bm0.
 \label{eq:consistent_nonzero_distortion}
\end{equation}
This is a rank-constrained consistency example with nonzero distortion.

\begin{corollary}[Prediction error and thresholded support recovery]
\label{cor:support}
Suppose that $d_b=O_p(r_b)$ for a positive deterministic
sequence $r_b\to0$.
Under Assumption~\ref{ass:sampling}, let $\bm x$ be an
independent test predictor with second-moment matrix
$\bm\Sigma_x$. The out-of-sample and in-sample squared
prediction errors satisfy
\begin{equation}
\begin{aligned}
 \E_{\bm x}\|\bm\Delta_b^\top\bm x\|_2^2
 &=\tr(\bm\Delta_b^\top\bm\Sigma_x\bm\Delta_b)
 =O_p(r_b^2),\qquad
 N_b^{-1}\|\bm X_{1:b}\bm\Delta_b\|_F^2
 =O_p(r_b^2),
\end{aligned}
\label{eq:prediction_rates}
\end{equation}
where $\E_{\bm x}$ denotes expectation over the test
predictor conditional on the fitted estimator.
For coefficient support recovery, define
\[
 \bm c_0=\vecop(\bm C_0),\qquad
 \widehat{\bm c}_b=\vecop(\widehat{\bm C}_b),
\]
and the thresholded sign estimator
\[
 \widehat s_{bj}
 =\sign(\widehat c_{bj})
  \ind\{|\widehat c_{bj}|>\tau_b\},
 \qquad j=1,\ldots,pJ,
\]
where $\tau_b>0$ is a deterministic threshold.
If $\tau_b\to0$, $r_b/\tau_b\to0$ and
\(
 \min_{j:c_{0j}\ne0}|c_{0j}|\geq2\tau_b
\)
for all sufficiently large $b$, then
\[
 \Prob\{\widehat{\bm s}_b=\sign(\bm c_0)\}
 \longrightarrow1.
\]
The support recovery result requires only the stated
coefficient error rate and threshold conditions,
without Assumption~\ref{ass:sampling}.
\end{corollary}

For the centered estimator in \eqref{eq:centered_structured_objective},
use the following substitution in the deterministic bounds, the population
target and exact-summary comparison:
\begin{equation}
\begin{aligned}
 (\bm G_b,\bm S_b,\bm M_b,\bm E_b,\bm T_b^0,\bm X_{1:b})
  &\mapsto(\bm G_b^c,\bm S_b^c,\bm M_b^c,\bm E_b^c,\bm T_b^c,\bm X_{1:b}^c),\\
 (\bm\Sigma_x,\bm S_*,\bm E_*)&\mapsto
 (\bm\Sigma_{x,c},\bm S_c^*,\bm S_c^*-\bm\Sigma_{x,c}),\\
 (Q_b,\widetilde Q_b,\widetilde F_b,\widetilde{\bm\Gamma}_b)
  &\mapsto(Q_b^c,\widetilde Q_b^c,\widetilde F_b^c,\widetilde{\bm\Gamma}_b^c).
\end{aligned}
\label{eq:centered_statistical_substitution}
\end{equation}
All derived quantities, including $\delta_b,\xi_b,\zeta_b$ and
$\varepsilon_b^{\rm prof}$, are computed for the active criterion, with
$\varepsilon_b$ the gap for that criterion. Proposition~\ref{prop:centered_renewal_rates}
replaces the i.i.d. moment argument for the centered summaries. In particular,
$\|\bm S_b^c-\bm S_c^*\|_{\op}=O_p(N_b^{-1/2})$.
The consistency and population-target arguments then use $\bm\Sigma_{x,c}$;
the Gaussian variance identity in Lemma~\ref{lem:mode_variance} concerns
population-centered, not sample-centered, independent observations.

Under the conditions of Proposition~\ref{prop:centered_renewal_rates}, if
$d_b=O_p(r_b)$ with $r_b\to0$, the full excess prediction risk for an independent
uncentered test predictor $\bm x$ in the fixed feature space satisfies
\begin{equation}
\begin{aligned}
 \mathcal E_b^{\rm pred}
 =\E_{\bm x}\|\widehat{\bm\alpha}_b-\bm\alpha_0+\bm\Delta_b^\top\bm x\|_2^2
 =\|\bar{\bm e}_b-\bm\Delta_b^\top\bm d_{x,b}\|_2^2
    +\tr(\bm\Delta_b^\top\bm\Sigma_{x,c}\bm\Delta_b)
 =O_p(N_b^{-1}+r_b^2),
\end{aligned}
\label{eq:centered_prediction_risk}
\end{equation}
where the first term uses \eqref{eq:intercept_error_identity}. The risk
excludes irreducible response noise.

\subsection{Modewise pooling and exact-summary comparison}

\begin{lemma}[Modewise pooling under an array-normal design]
\label{lem:mode_variance}
Suppose the predictors are i.i.d. centered Gaussian with covariance
$\bm\Sigma_L\otimes\cdots\otimes\bm\Sigma_1$, with positive definite mode
factors. For $\bm\Sigma_{-l}=\bigotimes_{e\ne l}\bm\Sigma_e$ in the
column order of the mode-$l$ unfolding, the moments in \eqref{eq:mode_state}
satisfy
\begin{equation}
\begin{aligned}
 \E(\bm A_{l,b})&=\tr(\bm\Sigma_{-l})\bm\Sigma_l,\\
 \operatorname{Cov}([\bm A_{l,b}]_{aa'},[\bm A_{l,b}]_{cc'})
 &=\frac{\tr(\bm\Sigma_{-l}^2)}{N_b}
    (\Sigma_{l,ac}\Sigma_{l,a'c'}+\Sigma_{l,ac'}\Sigma_{l,a'c}),\\
 \E\|\bm A_{l,b}-\E\bm A_{l,b}\|_F^2
 &=\frac{\tr(\bm\Sigma_{-l}^2)}{N_b}
      \{[\tr(\bm\Sigma_l)]^2+\|\bm\Sigma_l\|_F^2\}.
\end{aligned}
\label{eq:mode_variance}
\end{equation}
Define
\[
 r_{\rm col}(\bm\Sigma_{-l})=
 \frac{[\tr(\bm\Sigma_{-l})]^2}{\tr(\bm\Sigma_{-l}^2)}
 =\prod_{e\ne l}\frac{[\tr(\bm\Sigma_e)]^2}{\tr(\bm\Sigma_e^2)}.
\]
Then the following identity and bounds hold:
\begin{equation}
 \E\left\|\frac{\bm A_{l,b}}{\tr(\bm\Sigma_{-l})}-\bm\Sigma_l\right\|_F^2
 =\frac{[\tr(\bm\Sigma_l)]^2+\|\bm\Sigma_l\|_F^2}
        {N_b r_{\rm col}(\bm\Sigma_{-l})},\qquad
 1\le r_{\rm col}(\bm\Sigma_{-l})\le\prod_{e\ne l}K_e.
 \label{eq:mode_pooling_effective_size}
\end{equation}
\end{lemma}
The oracle normalization above quantifies variance reduction of mode
moments, not a high-dimensional coefficient rate.
Let $Q_b,\widetilde Q_b$ be the profiled objectives in
\eqref{eq:profiled_objectives}. By \eqref{eq:loss_distortion},
\[
 \widetilde Q_b(\bm C)-Q_b(\bm C)=\tfrac12\tr(\bm C^\top\bm E_b\bm C),
 \qquad \bm C\in\mathcal C_R.
\]

\begin{proposition}[Directional optimizer comparison]
\label{prop:optimizer_comparison}
Let $\bm C_b^*=\arg\min Q_b$. Suppose a neighborhood $\mathcal N_b$
and $\mu_b>0$ satisfy
\begin{equation}
 Q_b(\bm C)-Q_b(\bm C_b^*)\ge\frac{\mu_b}{2}\|\bm C-\bm C_b^*\|_F^2,
 \qquad \bm C\in\mathcal N_b\cap\mathcal C_R.
 \label{eq:optimizer_growth}
\end{equation}
For $\widehat{\bm C}_b\in\mathcal N_b$, set
$\bm D_b^*=\widehat{\bm C}_b-\bm C_b^*$,
$b_b=\|\bm E_b\bm C_b^*\|_F$ and
$\delta_b^-=\max\{0,-\lambda_{\min}(\bm E_b)\}\le\delta_b$.
Then
\begin{equation}
 \frac{\mu_b}{2}\|\bm D_b^*\|_F^2
 \le b_b\eta_W(\bm D_b^*)+\frac{\delta_b^-}{2}\eta_W(\bm D_b^*)^2
                  +\varepsilon_b^{\rm prof},
 \qquad b_b\le\delta_b\eta_W(\bm C_b^*).
 \label{eq:optimizer_directional_refined}
\end{equation}
If $\mu_b>\delta_b^-$, then
\begin{equation}
 \|\widehat{\bm C}_b-\bm C_b^*\|_F
 \le B(\mu_b-\delta_b^-,b_b,\varepsilon_b^{\rm prof}).
 \label{eq:optimizer_distance}
\end{equation}
If $\widehat{\bm C}_b^{(o)}\in\mathcal N_b\cap\mathcal C_R$ is an
exact-summary output with objective gap $\varepsilon_b^{(o)}$, then
\[
 \|\widehat{\bm C}_b^{(o)}-\bm C_b^*\|_F
                   \le\sqrt{2\varepsilon_b^{(o)}/\mu_b}.
\]
If the neighborhood and curvature conditions hold with probability
tending to one, $(\mu_b-\delta_b^-)^{-1}=O_p(1)$,
$b_b=o_p(N_b^{-1/2})$ and $\varepsilon_b,\varepsilon_b^{(o)}=o_p(N_b^{-1})$,
then
\begin{equation}
 \|\widehat{\bm C}_b-\widehat{\bm C}_b^{(o)}\|_F=o_p(N_b^{-1/2}).
 \label{eq:optimizer_first_order}
\end{equation}
\end{proposition}
In addition to the neighbourhood and objective value-gap
requirements, the stochastic conditions are satisfied
under separability of the predictor second moments,
coefficient--subspace alignment $\bm C_0=\bm W\bm B_0$,
and
\(
 \bm C_b^*\xrightarrow{\ p\ }\bm C_0,\)~
 \(
 \mu_b^{-1}=O_p(1).
\)
Under these conditions,
\(
 b_b\leq\delta_b\|\bm C_b^*-\bm C_0\|_F
 =o_p(N_b^{-1/2}).
\)
It should be noted that the quadratic growth condition
\eqref{eq:optimizer_growth} is an additional regularity
requirement for the profiled objective $Q_b$ and does
not follow solely from positive definiteness of the
quadratic loss curvature matrix.
The proofs are given in Appendix~\ref{app:statistics}.

\subsection{Renewable one-step inference via tangent-space summaries}
\label{sec:inference}

Building on classical one-step estimation and renewable
inference \citep{lecam1956,luo2020renewable}, we develop
an unpenalized one-step estimator within a prespecified
regular local coefficient model. The asymptotic
distribution and covariance established below pertain
to this estimator rather than to the penalized
estimator $\widehat{\bm C}_b$.

\begin{assumption}[Regular local coefficient model]
\label{ass:chart}
Let $\mathcal U\subset\R^d$ be an open set containing
$\bm u_0$. The prespecified local coefficient model
is represented by a one-to-one, twice continuously
differentiable map
\(
 \bm c(\bm u)=\vecop\{\bm C(\bm u)\},
 ~ \bm u\in\mathcal U,
\)
from $\mathcal U$ to $\R^{pJ}$, with
$\bm c(\bm u_0)=\vecop(\bm C_0)$.
Define
\[
 \bm J(\bm u)
 =\frac{\partial\bm c(\bm u)}{\partial\bm u^\top},
 \qquad
 \bm J_0=\bm J(\bm u_0).
\]
Assume that the population curvature matrix
\(
 \bm H
 =\bm J_0^\top
 (\bm I_J\otimes\bm\Sigma_x)\bm J_0
\)
is positive definite.
The local parameterization and dimensions remain
fixed throughout the asymptotic analysis.
\end{assumption}
The positive definiteness of $\bm H$ ensures
$\operatorname{rank}(\bm J_0)=d$, excluding redundant
local parameter directions.
The construction of regular local coordinates for
CP-structured coefficients is discussed in
Appendix~\ref{app:tangent_inference}.

\begin{assumption}[Independent calibration and sample size conditions]
\label{ass:pilot}
The production observations follow the model
$\bm y_i=\bm C_0^\top\bm x_i+\bm e_i$
under Assumption~\ref{ass:sampling}.
Let
$\{(\bm x_i^{\rm cal},\bm y_i^{\rm cal})\}_{i=1}^{n_0}$
be an i.i.d. calibration sample drawn from the same
population, independently of the production observations.
Let $\mathcal U_{\rm cal}\subset\mathcal U$ be a
prespecified compact parameter set containing
$\bm u_0$ in its interior. As $N\to\infty$, the
calibration sample size $n_0$ satisfies
\(
 \frac{n_0}{N}\longrightarrow0\)
 and \(
 \frac{N}{n_0^2}\longrightarrow0.
\)
Here $N$ denotes the cumulative production sample
size at a deterministic analysis time, excluding
the calibration observations.
\end{assumption}

Define the calibration estimator $\widetilde{\bm u}$
as a measurable global minimizer of the calibration
least-squares criterion:
\begin{equation}
 \widetilde{\bm u}
 =\arg\min_{\bm u\in\mathcal U_{\rm cal}}
 \frac{1}{2n_0}\sum_{i=1}^{n_0}
 \left\|
 \bm y_i^{\rm cal}
 -\bm C(\bm u)^\top\bm x_i^{\rm cal}
 \right\|_2^2.
 \label{eq:calibration_estimator}
\end{equation}
The calibration estimator and its Jacobian are held
fixed within each production stream.

\begin{lemma}[Calibration estimator accuracy]
\label{lem:calibration_accuracy}
Under Assumptions~\ref{ass:chart} and~\ref{ass:pilot},
the calibration estimator defined in
\eqref{eq:calibration_estimator} satisfies
\[
 \|\widetilde{\bm u}-\bm u_0\|_2
 =O_p(n_0^{-1/2}).
\]
In particular, the sample size conditions in
Assumption~\ref{ass:pilot} yield
\begin{equation}
 \|\widetilde{\bm u}-\bm u_0\|_2
 =o_p(N^{-1/4}).
 \label{eq:tangent_pilot_accuracy}
\end{equation}
\end{lemma}

Let $\widetilde{\bm C}=\bm C(\widetilde{\bm u})$ and
$\widetilde{\bm J}=\bm J(\widetilde{\bm u})$. For each
production observation, define the tangent design matrix,
residual vector and score vector by
\[
 \bm Z_i=(\bm I_J\otimes\bm x_i^\top)\widetilde{\bm J},
 \qquad
 \bm r_i=\bm y_i-\widetilde{\bm C}^\top\bm x_i,
 \qquad
 \bm g_i=\bm Z_i^\top\bm r_i.
\]
Since the initial estimator and its Jacobian are held
fixed throughout the production stream, the following
tangent-space summaries are additive:
\begin{equation}
\begin{aligned}
 \bm H_N
 &=\sum_{i=1}^N\bm Z_i^\top\bm Z_i,\qquad
 \bm g_N^{\rm tan}
 =\sum_{i=1}^N\bm g_i,\qquad
 \bm V_N^{\rm tan}
 =\sum_{i=1}^N\bm g_i\bm g_i^\top.
\end{aligned}
\label{eq:tangent_summaries}
\end{equation}
The retained tangent-space summaries, together with
the sample size, constitute the renewable state
\[
 \mathcal S_N^{\rm tan}
 =(\bm H_N,\bm g_N^{\rm tan},\bm V_N^{\rm tan},N).
\]
Define the normalized summaries
\(
 \overline{\bm H}_N=\frac{\bm H_N}{N}\) and 
 \(
 \overline{\bm g}_N=\frac{\bm g_N^{\rm tan}}{N}.
\)
When $\overline{\bm H}_N$ is positive definite, the
renewable one-step estimator is given by
\begin{equation}
 \check{\bm u}_N
 =\widetilde{\bm u}
 +\overline{\bm H}_N^{-1}\overline{\bm g}_N,
 \qquad
 \check{\bm C}_N=\bm C(\check{\bm u}_N),
 \label{eq:tangent_onestep}
\end{equation}
where the coefficient reconstruction is well defined
provided that $\check{\bm u}_N\in\mathcal U$.

The empirical score covariance matrix and the
corresponding robust sandwich covariance estimator
are defined as
\begin{equation}
\begin{aligned}
 \widehat{\bm V}_N
 &=\frac{1}{N}\bm V_N^{\rm tan}
 -\overline{\bm g}_N\overline{\bm g}_N^\top,\qquad
 \widehat{\bm\Omega}_N
 =\overline{\bm H}_N^{-1}
   \widehat{\bm V}_N
   \overline{\bm H}_N^{-1}.
\end{aligned}
\label{eq:tangent_sandwich}
\end{equation}

\begin{theorem}[One-step inference and local least-squares equivalence]
\label{thm:tangent_inference}
Under Assumptions~\ref{ass:chart} and~\ref{ass:pilot},
the one-step estimator is well defined with probability
tending to one, in the sense that
$\overline{\bm H}_N\succ0$ and
$\check{\bm u}_N\in\mathcal U$.
Define
\[
\begin{aligned}
 \bm V
 &=\bm J_0^\top
 \E\{(\bm e_i\bm e_i^\top)\otimes
      (\bm x_i\bm x_i^\top)\}\bm J_0,\qquad
 \bm\Omega
 =\bm H^{-1}\bm V\bm H^{-1},\qquad
 \bm t_N=\frac{1}{N}\sum_{i=1}^N
 \vecop(\bm x_i\bm e_i^\top).
\end{aligned}
\]
Let $a_N=\|\widetilde{\bm u}-\bm u_0\|_2$.
The one-step estimator satisfies
\begin{equation}
 \check{\bm u}_N-\bm u_0
 =\bm H^{-1}\bm J_0^\top\bm t_N
 +O_p(a_N^2+a_NN^{-1/2}+N^{-1}).
 \label{eq:tangent_remainder}
\end{equation}
In particular, the following asymptotic linear
representation and asymptotic normality hold:
\begin{equation}
\begin{aligned}
 \sqrt N(\check{\bm u}_N-\bm u_0)
 &=
 \bm H^{-1}\bm J_0^\top
 \frac{1}{\sqrt N}\sum_{i=1}^{N}
 \vecop(\bm x_i\bm e_i^\top)+o_p(1),\\[4pt]
 \sqrt N(\check{\bm u}_N-\bm u_0)
 &\xrightarrow{\ d\ }
 \mathcal N(\bm0,\bm\Omega).
\end{aligned}
\label{eq:tangent_clt}
\end{equation}
With probability tending to one, there exists a local
full-data least-squares minimizer
$\widehat{\bm u}_N^{\rm LS}$ in the same regular local
model. Such a minimizer can be chosen to satisfy
$\widehat{\bm u}_N^{\rm LS}
\xrightarrow{\ p\ }\bm u_0$,
and any consistent local minimizer satisfies
\begin{equation}
 \sqrt N(\check{\bm u}_N-\widehat{\bm u}_N^{\rm LS})
 =o_p(1).
 \label{eq:tangent_ls_equivalence}
\end{equation}
The covariance estimators are consistent:
\[
 \widehat{\bm V}_N\xrightarrow{\ p }\bm V,
 \qquad
 \widehat{\bm\Omega}_N\xrightarrow{\ p\ }\bm\Omega.
\]
Let $\check{\bm J}_N=\bm J(\check{\bm u}_N)$ and define
\(
 \bm\Xi=\bm J_0\bm\Omega\bm J_0^\top\), ~\(
 \widehat{\bm\Xi}_N
 =\check{\bm J}_N\widehat{\bm\Omega}_N
  \check{\bm J}_N^\top.
\)
Then
\begin{equation}
\begin{aligned}
 \sqrt N\{\vecop(\check{\bm C}_N)-\vecop(\bm C_0)\}
 &\xrightarrow{\  d\ }
 \mathcal N(\bm0,\bm\Xi),\\
 \widehat{\bm\Xi}_N
 &\xrightarrow{\ p\ }\bm\Xi.
\end{aligned}
\label{eq:tangent_coefficient_clt}
\end{equation}
For any fixed contrast $\bm a\in\R^{pJ}$ satisfying
$\bm a^\top\bm\Xi\bm a>0$ and any $0<\alpha<1$,
the confidence interval
\[
 \bm a^\top\vecop(\check{\bm C}_N)
 \ \pm\ z_{1-\alpha/2}
 \sqrt{\frac{\bm a^\top\widehat{\bm\Xi}_N\bm a}{N}}
\]
has asymptotic coverage probability $1-\alpha$.
\end{theorem}

\begin{algorithm}[tbp]
\caption{Renewable one-step inference via tangent-space summaries}
\label{alg:inference}
\begin{algorithmic}[1]
\Require Prespecified regular local coefficient model,
         compact calibration parameter set $\mathcal U_{\rm cal}$,
         independent calibration sample of size $n_0$,
         production batches, and deterministic analysis times.
\Ensure One-step coefficient estimates, robust covariance
        estimates and confidence intervals for specified contrasts.
\State Compute the calibration estimator $\widetilde{\bm u}$
       using \eqref{eq:calibration_estimator}.
\State Set $\widetilde{\bm C}=\bm C(\widetilde{\bm u})$ and
       $\widetilde{\bm J}=\bm J(\widetilde{\bm u})$;
       hold both fixed throughout the production stream.
\State Initialize
       $N=0$, $\bm H_0=\bm0$,
       $\bm g_0^{\rm tan}=\bm0$, and
       $\bm V_0^{\rm tan}=\bm0$.
\For{each production batch}
 \For{each observation $(\bm x_i,\bm y_i)$}
  \State Compute
         $\bm Z_i=(\bm I_J\otimes\bm x_i^\top)
         \widetilde{\bm J}$,
         $\bm r_i=\bm y_i-\widetilde{\bm C}^\top\bm x_i$,
         and $\bm g_i=\bm Z_i^\top\bm r_i$.
  \State Set $N\gets N+1$ and update
         \[
          \begin{aligned}
           \bm H_N&=\bm H_{N-1}+\bm Z_i^\top\bm Z_i,\\
           \bm g_N^{\rm tan}
           &=\bm g_{N-1}^{\rm tan}+\bm g_i,\\
           \bm V_N^{\rm tan}
           &=\bm V_{N-1}^{\rm tan}+\bm g_i\bm g_i^\top.
          \end{aligned}
         \]
 \EndFor
 \If{a prescribed analysis time is reached}
  \State Compute $\overline{\bm H}_N=\bm H_N/N$
         and $\overline{\bm g}_N=\bm g_N^{\rm tan}/N$.
  \If{$\overline{\bm H}_N\succ0$}
   \State Compute $\check{\bm u}_N$ using
          \eqref{eq:tangent_onestep}.
   \If{$\check{\bm u}_N\in\mathcal U$}
    \State Reconstruct $\check{\bm C}_N=\bm C(\check{\bm u}_N)$.
    \State Compute $\widehat{\bm V}_N$ and
           $\widehat{\bm\Omega}_N$ using
           \eqref{eq:tangent_sandwich}.
    \State Evaluate $\check{\bm J}_N=\bm J(\check{\bm u}_N)$
           and compute the variance estimates for
           the specified contrasts.
    \State Report the coefficient estimates,
           covariance estimates and confidence intervals.
   \Else
    \State Report failure of the local chart condition.
   \EndIf
  \Else
   \State Report failure of the positive definiteness condition.
  \EndIf
 \EndIf
 \State Retain the tangent-space summaries
        $\mathcal S_N^{\rm tan}$ and discard the current
        batch when no longer required.
\EndFor
\end{algorithmic}
\end{algorithm}

For the regular CP chart, retained storage is
$O(d^2+R\sum_{d'=1}^D I_{d'})$ and
\[
 \bm a^\top\widehat{\bm\Xi}_N\bm a
 = (\check{\bm J}_N^\top\bm a)^\top\widehat{\bm\Omega}_N
                       (\check{\bm J}_N^\top\bm a).
\]
Thus neither the full Gram nor the ambient covariance matrix is required.

For the model \eqref{eq:feature_intercept_model}, augment the chart with
$\bm v=(\bm\alpha^\top,\bm u^\top)^\top$, and replace
\[
 \bm Z_i\ \mapsto\ [\bm I_J,\bm Z_i],\qquad
 \bm r_i\ \mapsto\ \bm y_i-\widetilde{\bm\alpha}
                            -\widetilde{\bm C}^\top\bm x_i.
\]
With a jointly accurate independent pilot and positive definite augmented
curvature, Theorem~\ref{thm:tangent_inference} holds in the augmented
coordinates, including the intercept--slope covariance; summary storage is
$O((J+d)^2)$. In particular, the population Schur complement of the
intercept block is $\bm J_0^\top(\bm I_J\otimes\bm\Sigma_{x,c})\bm J_0$.
The results are pointwise at deterministic times; same-data model selection,
dependent production observations and arbitrary pilot refreshes or stopping
rules are not covered. Proofs and CP tangent contractions are in
Appendix~\ref{app:tangent_inference}.

\section{Simulation studies}
\label{sec:numerical}

\subsection{Simulation design and competing methods}
\label{subsec:sim_design}

We assess the proposed modewise renewable tensor regression with
subspace correction (MRT-SC) defined by
\eqref{eq:corrected_gram} and \eqref{eq:structured_objective}. The main
questions are whether MRT-SC (i) preserves full-data estimation and
prediction accuracy, (ii) controls directional compression error, and
(iii) reduces cumulative wall time and historical storage. All comparisons
use the same CP model and penalty; the separate frozen-tangent inference
procedure is evaluated in Section~\ref{subsec:sim_inference}.

Let $\bm e_j^{[k]}$ be the $j$th canonical basis vector in $\mathbb R^k$ and
$\mathsf n(\bm a)=\bm a/\|\bm a\|_2$.

\begin{equation}
\begin{aligned}
 \bm x_i&=\bm\mu_x+\bm L_x\bm\zeta_i,
 &\bm L_x\bm L_x^\top&=\bm\Sigma,\\
 \bm y_i&=\bm\alpha_0+\bm C_0^\top\bm x_i+\bm e_i,
 &\bm\zeta_i&\sim\mathcal N(\bm0,\bm I_p),\\
 \bm L_e\bm L_e^\top&=\bm\Sigma_e,
 &\bm\Sigma_e&=\begin{pmatrix}1&0.3\\0.3&1\end{pmatrix}.
\end{aligned}
\label{eq:sim_dgp}
\end{equation}
The vectors $\bm\zeta_i\sim\mathcal N(\bm0,\bm I_p)$, $\bm\epsilon_i\sim\mathcal N(\bm0,\bm I_2)$
and $H_i\sim\chi^2_6$ are mutually independent across observations
and types. Designs A--C use $\bm\mu_x=\bm0$, $\bm\alpha_0=\bm0$ and
$\bm e_i=\bm L_e\bm\epsilon_i$. Design D and the inference experiment use
\begin{equation}
 \bm e_i=\{0.65+0.5|x_{i1}-\mu_{x,1}|\}
          \sqrt{4/H_i}\,\bm L_e\bm\epsilon_i,
 \qquad
 \bm\mu_x=0.3(\sin 1,\ldots,\sin p)^\top,
 \qquad \bm\alpha_0=(0.8,-0.6)^\top.
\label{eq:sim_heteroskedastic}
\end{equation}
Thus $\E(\bm e_i\mid\bm x_i)=\bm0$ and the conditional covariance in
\eqref{eq:sim_heteroskedastic} is
$\{0.65+0.5|x_{i1}-\mu_{x,1}|\}^2\bm\Sigma_e$.
Here $\bm\Sigma=\bm\Sigma_x$ for Designs A--C and
$\bm\Sigma=\bm\Sigma_{x,c}$ for Design D. For the inference design below, $\bm\Sigma=\bm\Sigma_{x,c}$ as well.

Let $L=2$, $(K_1,K_2)=(8,8)$, $J=2$, $R=1$, and define
\begin{align*}
 \bm a&=\mathsf n((1,-0.7,0,\ldots,0)^\top),\qquad
 \bm b=\mathsf n((0.8,1,0,\ldots,0)^\top),\\
 \bm c_y&=(1.6,-1.2)^\top,\qquad
 \bm a_+=\mathsf n(\bm a+0.6\bm e_4^{[8]}),\quad
 \bm b_+=\mathsf n(\bm b+0.6\bm e_4^{[8]}),\\
 \bm u&=\bm b\otimes\bm a,\qquad
 \bm u_+=\bm b_+\otimes\bm a_+,\qquad
 \bm v=2^{-1/2}(\bm u+\bm e_4^{[8]}\otimes\bm e_4^{[8]}).
\end{align*}
With $[\bm\Sigma_1]_{jk}=0.5^{|j-k|}$ and
$[\bm\Sigma_2]_{jk}=0.4^{|j-k|}$, set
\begin{equation}
\begin{array}{c|cc}
 &\bm\Sigma&\bm C_0\\ \hline
 \mathrm{A}&\bm\Sigma_2\otimes\bm\Sigma_1&\bm u_+\bm c_y^\top\\
 \mathrm{B}&\bm I_{64}+3\bm v\bm v^\top&\bm u\bm c_y^\top\\
 \mathrm{C}&\bm I_{64}+3\bm v\bm v^\top&\bm u_+\bm c_y^\top
\end{array}
\label{eq:sim_rank_one}
\end{equation}
The same predictor distribution in B and C separates the alignment
mechanism from covariance structure (Theorem~\ref{thm:consistency_regimes}).

Set $(K_1,K_2,K_3)=(6,6,5)$, $J=2$, $R=2$. The columns of the
following array denote unnormalized predictor factors:
\[
\begin{array}{c|cc}
 &r=1&r=2\\ \hline
 l=1 &(1,-0.7,0,0.45,0,0)^\top &(0,0,1,-0.5,0,0)^\top\\
 l=2 &(0.8,1,0,0.4,0,0)^\top &(0,0,1,0.6,0,0)^\top\\
 l=3 &(1,0,0.4,0,0)^\top &(0,1,0,0.5,0)^\top
\end{array}
\]
Let $\bm p_{lr}$ be their unit-$\ell_2$ versions,
$\bm u_r=\bm p_{3r}\otimes\bm p_{2r}\otimes\bm p_{1r}$, and
\begin{align*}
 \bm z_1^\perp&=\bm e_5^{[5]}\otimes\bm e_5^{[6]}\otimes\bm e_5^{[6]},&
 \bm z_2^\perp&=\bm e_5^{[5]}\otimes\bm e_6^{[6]}\otimes\bm e_6^{[6]},\\
 \bm v_r&=(\bm u_r+\bm z_r^\perp)/\sqrt2,&
 \bm\Sigma&=\bm I_{180}+2\bm v_1\bm v_1^\top+1.5\bm v_2\bm v_2^\top,\\
 \bm C_{\mathrm{raw}}&=\bm u_1(1.4,-0.9)+\bm u_2(0.55,1.3),&
 \bm C_0&=2\bm C_{\mathrm{raw}}/\|\bm C_{\mathrm{raw}}\|_F.
\end{align*}
The two response vectors are linearly independent and
$\bm u_1^\top\bm u_2=0$, so the coefficient has CP rank exactly two.
The first globally centered empirical Gram has rank at most $79<180$.
In all four designs $\|\bm C_0\|_F=2$.

\begin{table}[tbp]
\centering
\caption{Estimation design and probe dimensions. For MRT-SC, the large probe contains the true predictor-side coefficient space in all designs; the small probe does so only in B.}
\label{tab:sim_design}
\small
\setlength{\tabcolsep}{4pt}
\begin{tabular}{clcrrccr}
\toprule
Design & Covariance & Predictor shape & $R$ & $p$ & $q$ (small/large) & $N_b$ & Reps.\\
\midrule
A & Separable & $8\times8$ & 1 & 64 & 4/16 & 200,600,1800 & 40\\
B & Nonsep., aligned & $8\times8$ & 1 & 64 & 4/16 & 200,600,1800 & 40\\
C & Nonsep., misaligned & $8\times8$ & 1 & 64 & 4/16 & 200,600,1800 & 40\\
D & Nonsep., centered & $6\times6\times5$ & 2 & 180 & 8/64 & 80,320,960 & 20\\
\bottomrule
\end{tabular}
\end{table}

For fixed $b$, each method uses the criterion
\begin{equation}
 \begin{aligned}
 F_b(\Theta;\bm H_b^{\rm fit})={}&\frac{s_{yy,b}}{2N_b}
 -\langle\bm M_b,\bm C(\Theta)\rangle_F
 +\tfrac12\tr\{\bm C(\Theta)^\top\bm H_b^{\rm fit}\bm C(\Theta)\}\\
 &+\lambda_{1,b}\pen(\Theta)+\tfrac{\lambda_{2,b}}2\|\bm C(\Theta)\|_F^2,
 \qquad \lambda_{1,b}=\lambda_{2,b}=0.05N_b^{-1/2}.
 \end{aligned}
 \label{eq:sim_tuning}
\end{equation}
The statistical experiment compares the following Gram choices:
\[
\begin{array}{l|l}
\text{Method}&\bm H_b^{\rm fit}\\ \hline
\text{Full data (exact Gram)}&\bm G_b\\
\text{Mode only (uncorrected ablation)}&\bm K_b\\
\textbf{MRT-SC (small)}&\bm S_b,\quad q_l=2\\
\textbf{MRT-SC (large)}&\bm S_b,\quad q_l=4
\end{array}
\]
MRT-SC (small) and MRT-SC (large) differ only in the dimension of
$\bm W=\bm W_L\otimes\cdots\otimes\bm W_1$, with $\bm W_l$ the first
$q_l$ columns of $\bm I_{K_l}$. The two settings are not distinct
estimators. Unqualified MRT-SC in the timing experiment denotes the
matrix-free implementation of the same corrected objective. The exact
Gram benchmark uses all observations through batch $b$; the Mode-only
ablation suppresses the empirical action correction. In Design D the
criterion uses the centered analogues of all summaries in
\eqref{eq:centered_mode_summaries}, with the intercept in
\eqref{eq:feature_profile_intercept}.

For each fit we compare two starts (greedy rank-one cross-moment
fibers with sequential deflation and a seeded random factor tuple),
the previous fit when nonzero, and the zero candidate. Each nonzero
start is prepared by at most 25 alternating minimization sweeps of
$h_b\{\bm C(\Theta)\}$, i.e., retaining the quadratic penalty but omitting
the factor penalty. Factor balancing is performed only in preparation;
the smooth preparation terminates at relative objective change
$10^{-9}$ using $1+|h_b|$ as denominator (the response constant is
omitted). The penalized sweeps use \eqref{eq:structured_prox} with
\[
 \gamma_{d,b}^k=\lambda_{\max}(\bm H_{d,b}^k)+10^{-8},\qquad
 K_{\max}=1500,\qquad \|\mathcal R_1(\bm\theta^k)\|_2\le10^{-5}.
\]
Symmetric pseudoinverses use a relative eigenvalue threshold $10^{-11}$.
No balancing occurs in the penalized trajectory. The candidate with
lowest objective is retained, including cap-limited candidates.
For the small benchmark dimensions, dense Gram arrays and block designs
are formed for direct comparisons; matrix-free actions are checked
against them. Reported storage is analytical, not measured peak memory.

The statistical experiments use a portable MRG32k3a recurrence,
Box--Muller draws, column-major ordering and base seed 20261123.
The working ranks and probe spaces are prescribed to isolate the
mechanisms in Theorem~\ref{thm:consistency_regimes}; this is not a
rank-selection or data-adaptive probe study. The numerical results are
from the archived Python run. The supplied base-R implementation of the
statistical experiment was not executed in the reference environment.

\subsection{Estimation and prediction accuracy}
\label{subsec:sim_estimation}
\label{subsec:sim_compression}

For $\bm\Delta_b=\widehat{\bm C}_b-\bm C_0$, define
\begin{equation}
\begin{aligned}
 \mathrm{CE}_b&=\|\bm\Delta_b\|_F/\|\bm C_0\|_F,\\
 \mathrm{PR}_b&=\left\{\tr(\bm\Delta_b^\top\bm\Sigma\bm\Delta_b)
 +\|\widehat{\bm\alpha}_b-\bm\alpha_0+\bm\Delta_b^\top\bm\mu_x\|_2^2\right\}^{1/2}.
\end{aligned}
\label{eq:sim_metrics}
\end{equation}
The intercept term is zero for A--C. For $B$ replications, the
Monte Carlo standard error (MCSE) of $\bar m=B^{-1}\sum_r m_r$ is
$\{\sum_r(m_r-\bar m)^2/[B(B-1)]\}^{1/2}$.
The simulations are paired within each design, and no cap-limited fit is
excluded.

\begin{table}[tbp]
\centering
\caption{Final-batch relative coefficient error (CE) and excess prediction RMSE (PR), means (Monte Carlo standard errors). MRT-SC (small) and MRT-SC (large) are two probe sizes of the proposed estimator, not distinct methods. Smaller errors are preferable.}
\label{tab:coef}
\label{tab:prediction}
\small
\setlength{\tabcolsep}{4pt}
\begin{tabular}{lrlcccc}
\toprule
Design & $N_b$ & Metric & Full data & Mode only & \textbf{MRT-SC (s)} & \textbf{MRT-SC (l)} \\
\midrule
A & 1,800 & CE & 0.051 (0.001) & 0.115 (0.003) & 0.082 (0.003) & 0.051 (0.001) \\
 &  & PR & 0.080 (0.002) & 0.184 (0.005) & 0.130 (0.004) & 0.080 (0.002) \\
\addlinespace
B & 1,800 & CE & 0.038 (0.001) & 0.866 (0.006) & 0.034 (0.001) & 0.036 (0.001) \\
 &  & PR & 0.082 (0.002) & 2.724 (0.018) & 0.074 (0.002) & 0.078 (0.002) \\
\addlinespace
C & 1,800 & CE & 0.037 (0.001) & 0.854 (0.006) & 0.105 (0.004) & 0.035 (0.001) \\
 &  & PR & 0.078 (0.002) & 2.687 (0.019) & 0.236 (0.007) & 0.074 (0.002) \\
\addlinespace
D & 960 & CE & 0.098 (0.003) & 0.839 (0.022) & 0.459 (0.013) & 0.095 (0.003) \\
 &  & PR & 0.210 (0.006) & 2.326 (0.086) & 1.186 (0.036) & 0.205 (0.006) \\
\bottomrule
\end{tabular}
\end{table}

\begin{figure}[tbp]
\centering
\includegraphics[width=\linewidth]{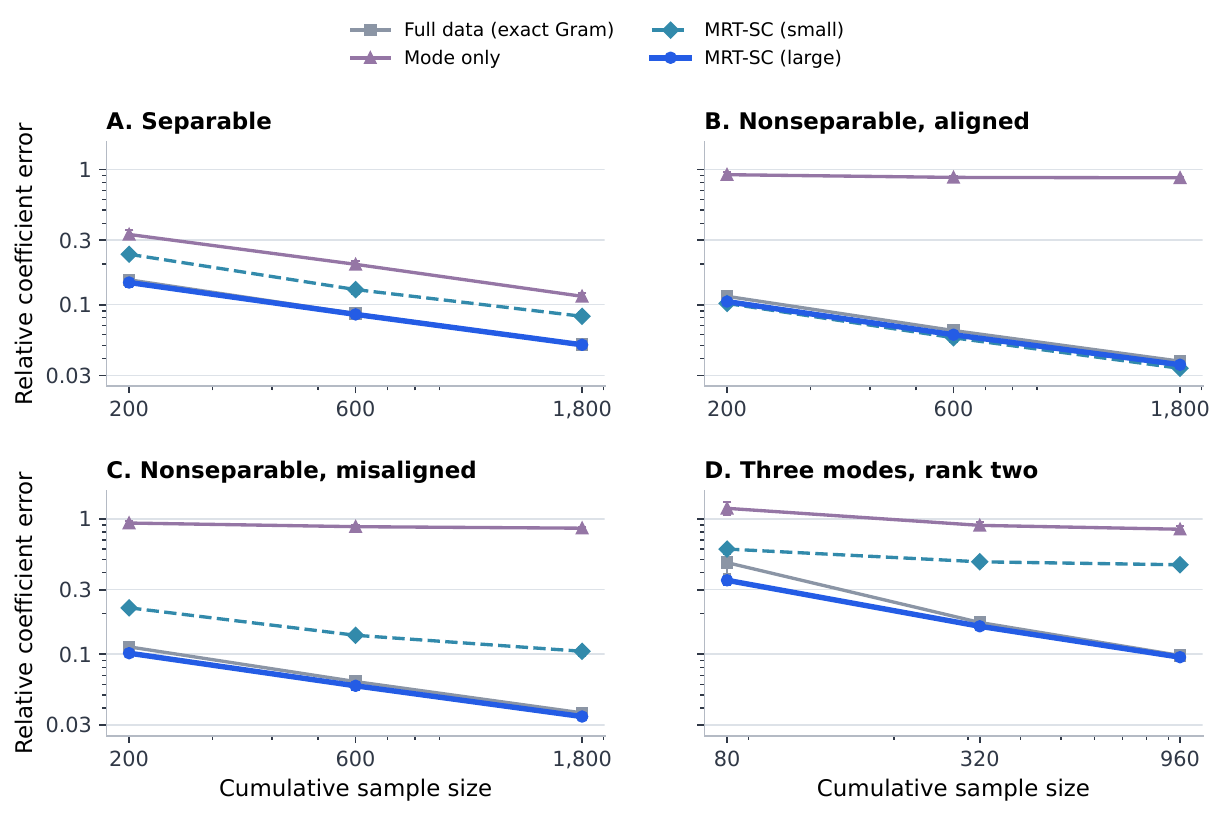}
\caption{Relative coefficient error versus cumulative sample size (log scales). Points are means; bars are $\pm1.96$ MCSEs. The two blue-family curves identify the proposed MRT-SC estimator at different probe sizes.}
\label{fig:sim_coef}
\end{figure}

Table~\ref{tab:coef} and Figure~\ref{fig:sim_coef} show comparable
accuracy of MRT-SC (large) and the full-data benchmark in all four
designs. In A, their final mean CE is $0.051$ for both, consistent with
separability. In B, MRT-SC (small) is already aligned: its CE is $0.034$
versus $0.866$ for Mode only. In C, increasing $q$ from $4$ to $16$ reduces
CE from $0.105$ to $0.035$. In D, with a singular first-batch centered
Gram, MRT-SC (large) attains final CE $0.095$ and PR $0.205$ versus
$0.098$ and $0.210$ for Full data and $0.839$ and $2.326$ for Mode only.
These differences illustrate compression-error control, not uniform
statistical superiority over exact estimation.

\begin{figure}[tbp]
\centering
\includegraphics[width=\linewidth]{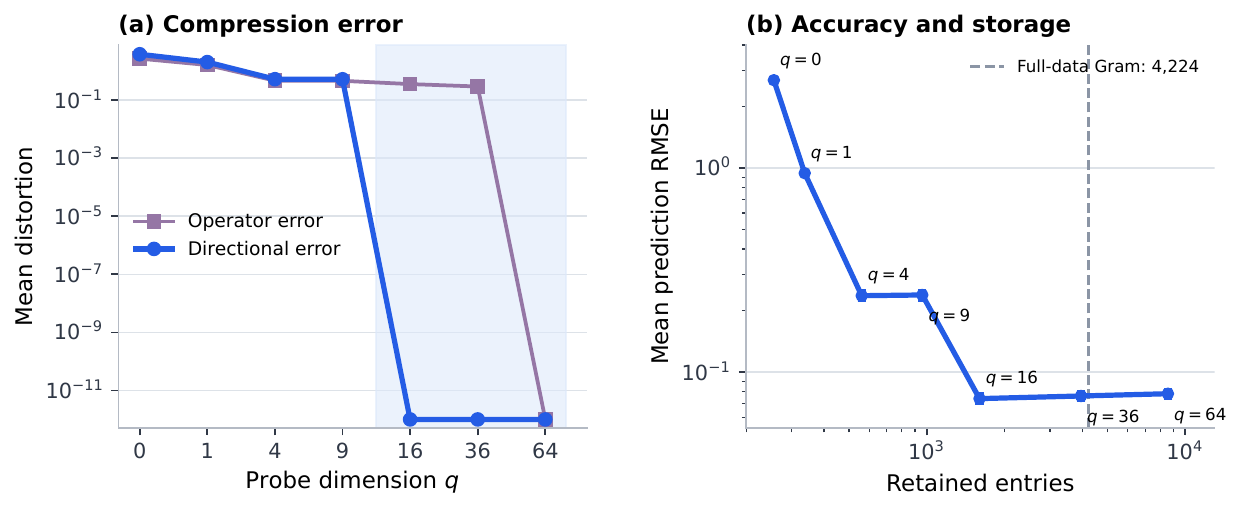}
\caption{Probe sensitivity in Design C: mean operator and directional distortions (left) and mean prediction RMSE with $\pm1.96$ MCSEs against retained entries (right). Shading denotes $q\ge16$, when the truth is contained in the probe. Distortions below $10^{-12}$ are plotted at that floor. Labels give $q$; $q=0$ is the Mode-only ablation.}
\label{fig:sim_probe}
\end{figure}

For the operators in Section~\ref{sec:summaries}, the exact identity
$\bm E_b\bm W=\bm0$ yields
\[
 \xi_b=\|\bm E_b\bm C_0\|_F\le\delta_b\eta_W(\bm C_0),\qquad
 \eta_W(\bm C_0)=0\ \Longrightarrow\ \xi_b=0.
\]
For D we use the centered analogues. All large-probe directional errors,
and the small-probe directional errors in B, are below $10^{-12}$ in the
archived runs. Figure~\ref{fig:sim_probe} uses the 40 Design C samples at
$N_b=1800$, refitted with common fiber and random starts without warm
starts, varying $q_l\in\{1,2,3,4,6,8\}$ and taking $q=0$ for Mode only.
At $q=9$, mean PR is $0.238$; at the alignment threshold $q=16$, mean PR
falls to $0.074$, although mean operator distortion is $0.358$.
Increasing $q$ to $36$ or $64$ does not further improve this mean.
The full-probe case $q=p$ is algebraically exact but can require more
storage than a direct exact Gram.

Of the 1,680 selected statistical fits, 1,673 attain the prescribed
stationary tolerance; all 280 probe-sensitivity fits attain it.
The remaining fits are retained. All 1,260 nontrivial independent-probe
certificates ($r_v=8$, pointwise $\alpha=0.05$) cover the computed operator
error, although the bounds are conservative and the coverage events are
dependent across methods and times. This is not simultaneous coverage
and does not certify a small global objective gap. Detailed support,
optimization, certificate and probe-size results are retained in the
accompanying supplementary tables and replicate-level files.

\subsection{Computational efficiency and scalability}
\label{subsec:sim_computational}

The timed experiment compares five implementations of the preceding
criterion. For a coefficient-shaped matrix $\bm A$,
\begin{equation}
\begin{array}{l|l}
\text{Implementation}&\text{Gram action on }\bm A\\\hline
\text{Full raw data}&N_b^{-1}\bm X_{1:b}^\top(\bm X_{1:b}\bm A)\\
\text{Full Gram refit}&\bm G_b\bm A\ \text{(recomputed from history)}\\
\text{Exact streaming}&\bm G_b\bm A\ \text{(incrementally renewed)}\\
\text{Mode only}&\bm K_b\bm A\\
\textbf{MRT-SC (proposed)}&\bm S_b\bm A\ \text{(matrix-free)}
\end{array}
\label{eq:runtime_methods}
\end{equation}
The first three implementations optimize the same exact empirical
criterion. The Full raw data method contracts the entire historical
sample without forming a Gram, Full Gram refit recomputes the Gram at
each analysis, and Exact streaming updates it additively. Mode only and
MRT-SC require no historical raw observations after summary formation;
MRT-SC never forms a dense $p\times p$ Gram or an ambient block design.
The timing harness provides the same data to all five implementations.

For predictor mode $l$, let $\bm U_l\in\R^{p\times K_lR}$ have block $r$
$\bm p_{Lr}\otimes\cdots\otimes\bm I_{K_l}\otimes\cdots\otimes\bm p_{1r}$.
For $\bm H=\bigotimes_{e=L}^{1}\bm H_e$, define
$\bm D_{-l}(\bm H)=\mathop{\ast}_{e\ne l}(\bm P_e^\top\bm H_e\bm P_e)$.
Then
\begin{equation}
\bm U_l^\top\bm H\bm U_l=\bm D_{-l}(\bm H)\otimes\bm H_l.
\label{eq:runtime_kron_block}
\end{equation}
For MRT-SC, the predictor-side conditional Gram is obtained as
\begin{equation}
\begin{aligned}
\bm U_l^\top\bm S_b\bm U_l={}&s_b\left\{
\bm D_{-l}(\bigotimes_{e=L}^{1}\bm B_{e,b})\otimes\bm B_{l,b}
-\bm D_{-l}(\bigotimes_{e=L}^{1}\bm C_{e,b})\otimes\bm C_{l,b}\right\}\\
&+\bm L_{l,b}(\bm W^\top\bm V_b)^\dagger\bm L_{l,b}^\top,
\quad \bm L_{l,b}=\bm U_l^\top\bm V_b.
\end{aligned}
\label{eq:runtime_matrixfree_block}
\end{equation}
The contractions for $\bm L_{l,b}$ do not materialize $\bm U_l$.
The predictor block Hessian in \eqref{eq:block_quadratic} follows by
adding $\lambda_{2,b}\bm U_l^\top\bm U_l$ and taking the Hadamard product
with $(\bm Q_1^\top\bm Q_1)\otimes(\bm1_{K_l}\bm1_{K_l}^\top)$
(the simulated response has one mode). For the response block,
$\bm H_{L+1,b}=\{\bm P^\top(\bm S_b+\lambda_{2,b}\bm I_p)\bm P\}\otimes\bm I_J$,
where $\bm P=\bm P_L\odot\cdots\odot\bm P_1$. Equations
\eqref{eq:runtime_kron_block}--\eqref{eq:runtime_matrixfree_block}
are direct consequences of the Kronecker mixed-product identity and
\eqref{eq:matrix_free}. Numerical checks compare block Hessians, right-hand
sides, proximal residuals and operator actions with the original dense
implementation to relative and absolute tolerances $10^{-10}$.

The expanded scaling study uses 20 paired independent replications at each of the four predictor dimensions, including $p=1,728$. The earlier five-pair A--D refits and separate kernel timings remain archived in the supplement; their timings are not pooled with this study.
For the scaling experiment, let $L=3$, $K_l=k$, $J=2$, $R=1$, $k\in\{6,8,10,12\}$,
$q_l=3$ and $n_b\in\{160,320,640\}$ (successive batches in that order).
With zero padding to length $k$, set
\begin{align*}
\bm p_1&=\mathsf n((1,-0.65,0.4,0,\ldots,0)^\top), &
\bm p_2&=\mathsf n((0.8,1,-0.45,0,\ldots,0)^\top),\\
\bm p_3&=\mathsf n((1,0.5,-0.6,0,\ldots,0)^\top),&
\bm u&=\bm p_3\otimes\bm p_2\otimes\bm p_1,\\
\bm v&=2^{-1/2}\{\bm u+(\bm e_k^{[k]})^{\otimes3}\},&
\bm C_0&=\bm u(1.6,-1.2).
\end{align*}
Generate $\bm x_i=\bm\zeta_i+\sqrt3\,w_i\bm v$ with independent
$\bm\zeta_i\sim N(\bm0,\bm I_p)$, $w_i\sim N(0,1)$, and responses as in
\eqref{eq:sim_dgp} with zero intercept and homoskedastic errors.
Thus $\bm\Sigma_x=\bm I_p+3\bm v\bm v^\top$ and the prescribed
$q=27$ probe contains the truth. The design allows $p>N_b$ without
requiring a dense population covariance in the generator.

Unlike the multi-start accuracy experiment, the timing runs use one common
initialization rule: a cross-moment fiber start after projection onto the
fixed large probe at the first batch, followed by the preceding fit (or the
same fiber rule if it is zero). All methods, including FR and FG, use this
initialization and compare the zero candidate. Twelve smooth ALS preparation
sweeps are allowed; the penalized cap is 1500 with absolute residual
$10^{-5}$. Projection is for initialization only; the fitted factors are
unrestricted. The common probe is prescribed, not estimated from the truth
during fitting. This experiment measures a matched numerical protocol rather
than reproducing the multi-start iteration counts above. All cap-limited
fits remain in the analysis.

Using Python/NumPy/SciPy on AMD EPYC 9V74 80-Core Processor, each paired replicate runs the five methods serially, with one BLAS thread per process and rotated method order. The expanded reference run uses 4 concurrent independent replicate processes; measured wall times can include shared-cache, memory-bandwidth and scheduler contention. The ratios describe this execution environment, not isolated single-job performance. Numerical paths are warmed before timing; data generation and JIT compilation are excluded.
For the rank-one scaling fits, the exact Gram implementations also exploit
within-mode symmetry. With $\pi(i,j)=(\min(i,j),\max(i,j))$ and
$\mathcal G_{abc}$ the sums of entries of $\bm G_b$ having the corresponding
three unordered mode-index pairs,
\[
 (\bm p_3\otimes\bm p_2\otimes\bm p_1)^\top
 \bm G_b(\bm p_3\otimes\bm p_2\otimes\bm p_1)
 =\sum_{a,b,c}\mathcal G_{abc} w_{1,a}w_{2,b}w_{3,c},
 \quad w_{l,\pi(i,j)}=p_{li}p_{lj}.
\]
Conditional Gram entries are obtained by contraction over the other two
pair indices, dividing off-diagonal entries by two. The full-raw baseline
uses mode-unfolded data in its block contractions. These are exact algebraic
accelerations of the same rank-one criterion; their preparation is timed.
The compressed MRT-SC operator still uses only its retained summaries and
never forms a dense predictor Gram. Temporary packed arrays and unfoldings
are not counted as historical retained state.
For batch $b$, define
\begin{equation}
\begin{aligned}
T_b^{\rm tot}&=T_b^{\rm update}+T_b^{\rm op}
               +T_b^{\rm init}+T_b^{\rm prox},\
T_{1:b}^{\rm tot}&=\sum_{h\le b}T_h^{\rm tot},\
\mathrm{Speedup}_{m,b}^{(r)}&=
T_{1:b,m}^{\rm tot,(r)}/T_{1:b,\mathrm{MRT\text{-}SC}}^{\rm tot,(r)}.
\end{aligned}
\label{eq:runtime_metrics}
\end{equation}
Initialization includes smooth ALS preparation; update includes the common
cross-moment and response norm, and operator preparation includes centering
where required. Optional validation, I/O, JIT compilation, data generation
and diagnostic computation are excluded. Timing statistics are medians and
interquartile ranges across paired replicates, not hardware-independent
complexity bounds. Memory entries are analytical, not measured process RSS.

\begin{table}[tbp]
\centering
\caption{Paired scalability experiment. CE and PR are final means (MCSEs). Cumulative time is median [Q1, Q3] in seconds; ratio is median paired baseline/MRT-SC time. Pass counts include all three batches. 20 paired replications at each dimension. Full-Gram refitting and Mode only are in the supplementary tables.}
\label{tab:runtime_scale}
\label{tab:runtime_speedup}
\small
\setlength{\tabcolsep}{3pt}
\begin{tabular}{rlcccrr}
\toprule
$p$ & Method & CE & PR & Time (s) [Q1, Q3] & Ratio & Pass \\
\midrule
216 & Full raw & 0.050 (0.002) & 0.107 (0.005) & 0.356 [0.334, 0.458] & 0.91 & 59/60 \\
 & Exact stream & 0.050 (0.002) & 0.107 (0.005) & 0.342 [0.304, 0.385] & 0.81 & 59/60 \\
 & \textbf{MRT-SC} & 0.048 (0.002) & 0.103 (0.005) & 0.432 [0.370, 0.476] & 1.00 & 60/60 \\
\addlinespace
512 & Full raw & 0.059 (0.002) & 0.123 (0.006) & 1.070 [0.959, 1.156] & 1.16 & 57/60 \\
 & Exact stream & 0.059 (0.002) & 0.123 (0.006) & 0.735 [0.716, 0.764] & 0.80 & 57/60 \\
 & \textbf{MRT-SC} & 0.056 (0.002) & 0.119 (0.006) & 0.906 [0.844, 0.981] & 1.00 & 60/60 \\
\addlinespace
1,000 & Full raw & 0.069 (0.002) & 0.142 (0.004) & 2.316 [2.101, 2.729] & 1.42 & 45/60 \\
 & Exact stream & 0.069 (0.002) & 0.142 (0.004) & 1.531 [1.322, 1.600] & 0.92 & 45/60 \\
 & \textbf{MRT-SC} & 0.066 (0.002) & 0.137 (0.004) & 1.642 [1.501, 1.693] & 1.00 & 54/60 \\
\addlinespace
1,728 & Full raw & 0.073 (0.002) & 0.151 (0.005) & 5.671 [4.867, 6.219] & 2.08 & 32/60 \\
 & Exact stream & 0.073 (0.002) & 0.151 (0.005) & 2.678 [2.598, 2.797] & 1.03 & 32/60 \\
 & \textbf{MRT-SC} & 0.071 (0.002) & 0.146 (0.005) & 2.605 [2.340, 2.730] & 1.00 & 48/60 \\
\bottomrule
\end{tabular}
\end{table}

\begin{figure}[tbp]
\centering
\includegraphics[width=0.94\linewidth]{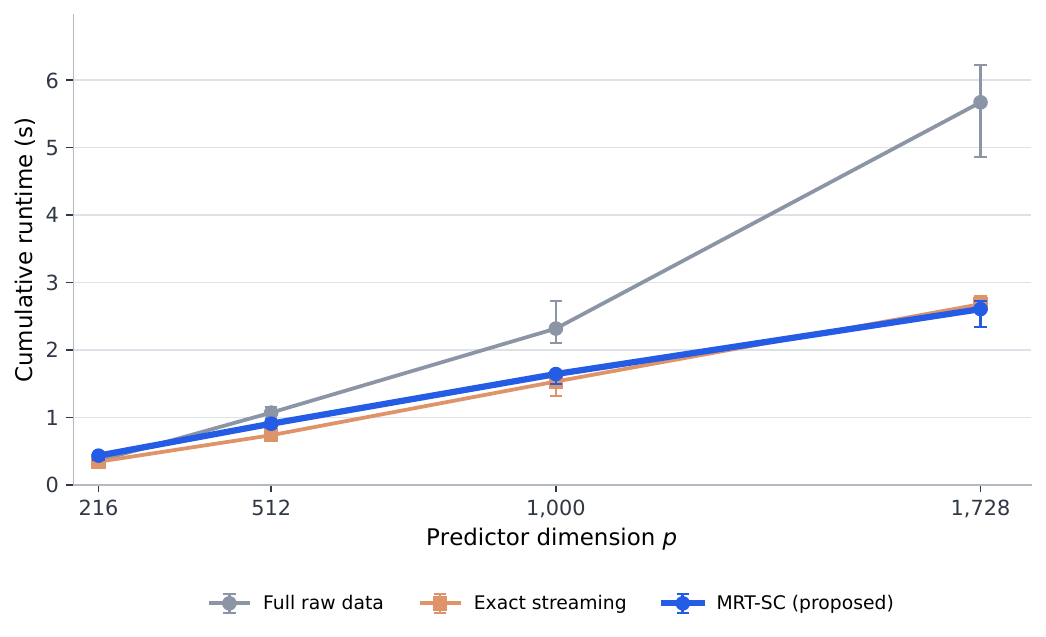}
\caption{Cumulative measured runtime against predictor dimension on linear axes. Points are medians of three-batch total time; bars span the 25th--75th percentiles. Blue is MRT-SC. 20 paired replications at each dimension.}
\label{fig:runtime_scaling}
\end{figure}

The expanded scaling runs yield 1041/1200 fitted outputs satisfying the stationary tolerance (MRT-SC: 222/240). All capped fits are retained. Table~\ref{tab:runtime_scale} and Figure~\ref{fig:runtime_scaling} report paired comparisons. At $p=216$ the median times [Q1, Q3] are 0.356 [0.334, 0.458], 0.342 [0.304, 0.385] and 0.432 [0.370, 0.476] seconds for Full raw data, Exact streaming and MRT-SC, respectively. The paired median ratios [Q1, Q3] are 0.91 [0.85, 1.01] and 0.81 [0.71, 0.87]. At $p=1,728$ the median times [Q1, Q3] are 5.671 [4.867, 6.219], 2.678 [2.598, 2.797] and 2.605 [2.340, 2.730] seconds for Full raw data, Exact streaming and MRT-SC, respectively. The paired median ratios [Q1, Q3] are 2.08 [2.02, 2.50] and 1.03 [0.96, 1.10]. At $p=1,728$ MRT-SC and the exact streaming baseline attain the stationary tolerance in 48/60 and 32/60 fits. The mean CE and PR are 0.071 and 0.146 for MRT-SC versus 0.073 and 0.151 for Full raw data. The empirical paired differences (MRT-SC minus Full raw) in CE and PR are -0.0024 (0.0004) and -0.0046 (0.0009), respectively, where parentheses contain MCSEs. They describe accuracy in this aligned-probe experiment, not a general superiority or noninferiority test. At the largest dimension, the interquartile interval of the Exact streaming/MRT-SC ratio includes one; the speed difference relative to this optimized exact baseline is modest.

\begin{figure}[tbp]
\centering
\includegraphics[width=\linewidth]{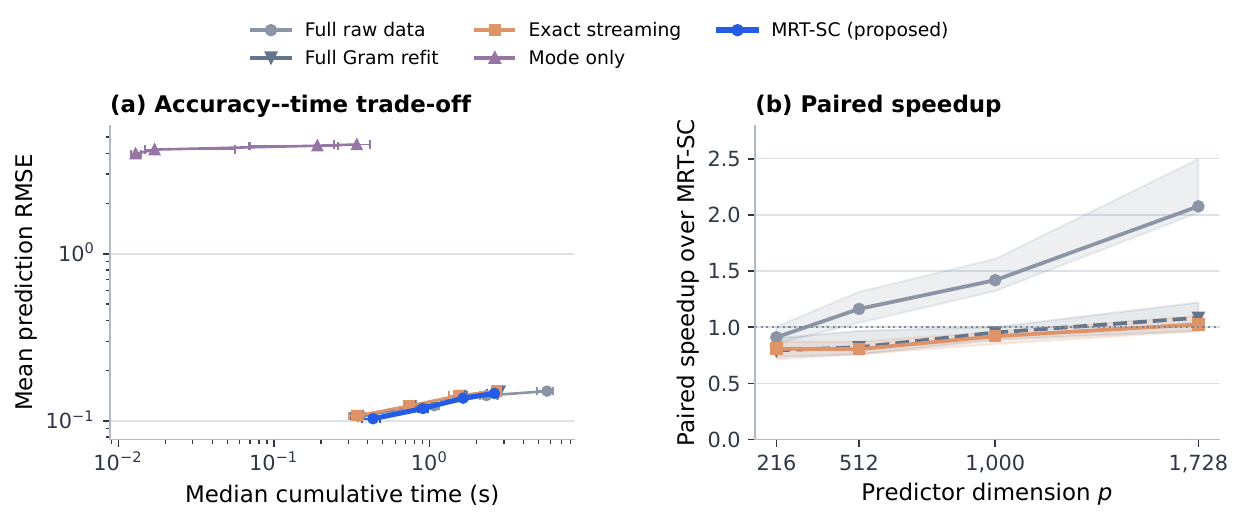}
\caption{Accuracy--runtime trade-off across all five implementations (left), and paired median runtime ratios (baseline/MRT-SC) with interquartile bands for the three exact implementations (right). Ratios above one favor MRT-SC. Mode only is retained to expose its speed--bias trade-off.}
\label{fig:runtime_tradeoff}
\end{figure}

Figure~\ref{fig:runtime_tradeoff} includes all five implementations and the variability of the paired speedups. Mode only has final mean PR 4.509 at $p=1,728$, compared with 0.146 for MRT-SC. The exact baselines also use rank-one-specific accelerations; the relative advantage depends on dimension, implementation and optimization effort. The plotted timings compare a common stopping rule and iteration cap, not a certified common global value gap. Interquartile intervals are descriptive, not confidence intervals.

Let $\iota=1$ for an unknown intercept and $0$ otherwise. In the dense
array convention, the retained state counts are
\begin{equation}
\begin{aligned}
 m_{\rm raw}&=N_b(p+J),\\
 m_{\rm exact}&=p^2+pJ+\iota(p+J),\\
 m_{\rm mode}&=\sum_lK_l^2+pJ+\iota(p+J),\\
 m_{\rm MRT\text{-}SC}&=m_{\rm mode}+pq+q^2+\sum_lK_lq_l.
\end{aligned}
\label{eq:sim_storage_counts}
\end{equation}
For Full Gram refit, the raw state count excludes the temporary Gram;
for MRT-SC the derived core is included. Optional validation adds
$2pr_v$ entries. Table~\ref{tab:memory} reports analytical counts, not
measured peak process memory. 
\begin{table}[tbp]
\centering
\caption{Analytical retained numerical entries at the final scaling batch ($N_b=1,120$, $q=27$, $J=2$). The last column is the reduction relative to Full raw data. Factor entries, temporary workspace and optional validation are excluded.}
\label{tab:memory}
\small
\setlength{\tabcolsep}{4pt}
\begin{tabular}{rrrrrr}
\toprule
$p$ & Full raw & Exact stream & Mode only & \textbf{MRT-SC} & Reduction \\
\midrule
216 & 244,160 & 47,088 & 540 & 7,155 & 97.07\% \\
512 & 575,680 & 263,168 & 1,216 & 15,841 & 97.25\% \\
1,000 & 1,122,240 & 1,002,000 & 2,300 & 30,119 & 97.32\% \\
1,728 & 1,937,600 & 2,989,440 & 3,888 & 51,381 & 97.35\% \\
\bottomrule
\end{tabular}
\end{table}
The proposed MRT-SC method achieves estimation and prediction
accuracy comparable to exact-Gram renewable estimation,
with similar computational time but substantially reduced
historical storage. In particular, at $p=1728$, MRT-SC
requires only
\[
 \frac{m_{\rm MRT\text{-}SC}}{m_{\rm exact}}\times100\%
 =\frac{51{,}381}{2{,}989{,}440}\times100\%
 \approx 1.72\%
\]
of the retained numerical entries of the exact streaming
benchmark, while maintaining comparable statistical accuracy
and computational efficiency.

A separate, previously archived kernel experiment ($N=512$, $n_b=128$, $q=27$) measures updates,
operator preparation and the two-column Gram action for
$p\in\{1728,4096,8000\}$. At $p=8000$, the measured median update and action
times are $32.78$ and $0.463$ ms for MRT-SC, versus $412.91$ and $68.821$ ms
for Exact streaming; for Full raw data they are $5.20$ and $9.639$ ms.
The supplementary tables distinguish the expanded full-fit timing runs from
previously archived A--D and kernel timing runs. These are operation-level measurements, not full-fit
speedups. The reduced retained state and the observed runtime gains
apply to the tested dimensions and prescribed aligned probes.

\subsection{Statistical inference}
\label{subsec:sim_inference}

The separate frozen-tangent one-step estimator in Section~\ref{sec:inference}, not the penalized MRT-SC estimator, is evaluated using a regular rank-one chart with intercept, $L=2$,
$K_1=K_2=4$, $J=2$, and fixed first factor entries $a_1=b_1=1$:
\begin{equation}
\begin{aligned}
 \bm C(\bm u)&=(\bm b\otimes\bm a)\bm c_y^\top,\\
 \bm u&=(a_2,a_3,a_4,b_2,b_3,b_4,c_{y,1},c_{y,2})^\top,\\
 \bm v_0&=(0.8,-0.6,-0.65,0,0.25,0.7,0,-0.35,1.3,-0.9)^\top.
\end{aligned}
\label{eq:sim_chart}
\end{equation}
Here $\bm v=(\bm\alpha^\top,\bm u^\top)^\top$ is the augmented
coordinate, of dimension 10. With the true predictor factors in
\eqref{eq:sim_chart}, put
$\bm w=\mathsf n\{\mathsf n(\bm b)\otimes\mathsf n(\bm a)+\bm e_{11}^{[16]}\}$
and use $\bm\Sigma=\bm I_{16}+2\bm w\bm w^\top$ in
\eqref{eq:sim_dgp}--\eqref{eq:sim_heteroskedastic}.
In each of 200 replications, an independent calibration sample of
size 480 supplies two nested calibration samples, $n_0=160,480$.
Production batch sizes are $(400,800,2400)$, giving $N=400,1200,3600$.
Pilots are fitted by Gauss--Newton least squares in the fixed chart;
initially the six free predictor-factor entries are zero, the response
factor is obtained by centered regression on the first predictor
coordinate, and the intercept is profiled at that start. We use at
most 80 iterations with step halving and gradient tolerance $10^{-9}$.
For comparison, the local full-data least-squares fit is initialized
at the larger pilot and then at the preceding refit. Pilots are not
refreshed during production; only the tangent summaries in
\eqref{eq:tangent_summaries} are renewed. Both the pilot and the
reference local least-squares stationarity residuals are below
$10^{-9}$ in this run.

For $\bm v=(\bm\alpha^\top,\bm u^\top)^\top$, let
\[
 \bm\vartheta(\bm v)=(\alpha_1,C_{1,1}(\bm u),C_{2,1}(\bm u),C_{3,1}(\bm u))^\top,
 \qquad
 \bm\vartheta(\bm v_0)=(0.8,1.3,-0.845,0)^\top.
\]
The last contrast is a true zero with nondegenerate tangent variance.
For each component $j$, with $\widehat{\bm\Omega}_N^{\rm aug}$ denoting
the augmented sandwich from \eqref{eq:tangent_sandwich}, define
\begin{align*}
 \widehat\vartheta_{N,j}&=\vartheta_j(\check{\bm v}_N),\qquad
 \widehat{\mathrm{SE}}_{N,j}^2=N^{-1}\nabla\vartheta_j(\check{\bm v}_N)^\top
                 \widehat{\bm\Omega}_N^{\rm aug}\nabla\vartheta_j(\check{\bm v}_N),\\
 \widehat{\mathrm{CP}}_j&=\frac1{200}\sum_{r=1}^{200}
 \ind\{|\widehat\vartheta_{N,j}^{(r)}-\vartheta_j(\bm v_0)|
          \le z_{0.975}\widehat{\mathrm{SE}}_{N,j}^{(r)}\},\\
 D_N^{\rm LS}&=\sqrt N\|\check{\bm v}_N-\widehat{\bm v}_N^{\rm LS}\|_2.
\end{align*}

\begin{table}[tbp]
\centering
\caption{Final-time inference ($N=3600$): Monte Carlo bias, standard deviation (SD), mean robust standard error (SE), and empirical coverage (\%).}
\label{tab:sim_inference_final}
\small
\setlength{\tabcolsep}{4pt}
\begin{tabular}{rlrrrr}
\toprule
$n_0$ & Contrast & Bias & SD & Mean SE & Coverage \\
\midrule
160 & $\alpha_{0,1}$ & -0.0007 & 0.0193 & 0.0203 & 95.0 \\
160 & $C_{0,1,1}$ & +0.0021 & 0.0155 & 0.0173 & 96.5 \\
160 & $C_{0,2,1}$ & +0.0023 & 0.0127 & 0.0127 & 96.0 \\
160 & $C_{0,3,1}$ & -0.0008 & 0.0113 & 0.0112 & 94.0 \\
\addlinespace
480 & $\alpha_{0,1}$ & -0.0008 & 0.0192 & 0.0201 & 95.0 \\
480 & $C_{0,1,1}$ & +0.0021 & 0.0158 & 0.0172 & 96.0 \\
480 & $C_{0,2,1}$ & +0.0006 & 0.0119 & 0.0124 & 98.0 \\
480 & $C_{0,3,1}$ & -0.0008 & 0.0110 & 0.0109 & 95.0 \\
\bottomrule
\end{tabular}

\end{table}

\begin{figure}[tbp]
\centering
\includegraphics[width=\linewidth]{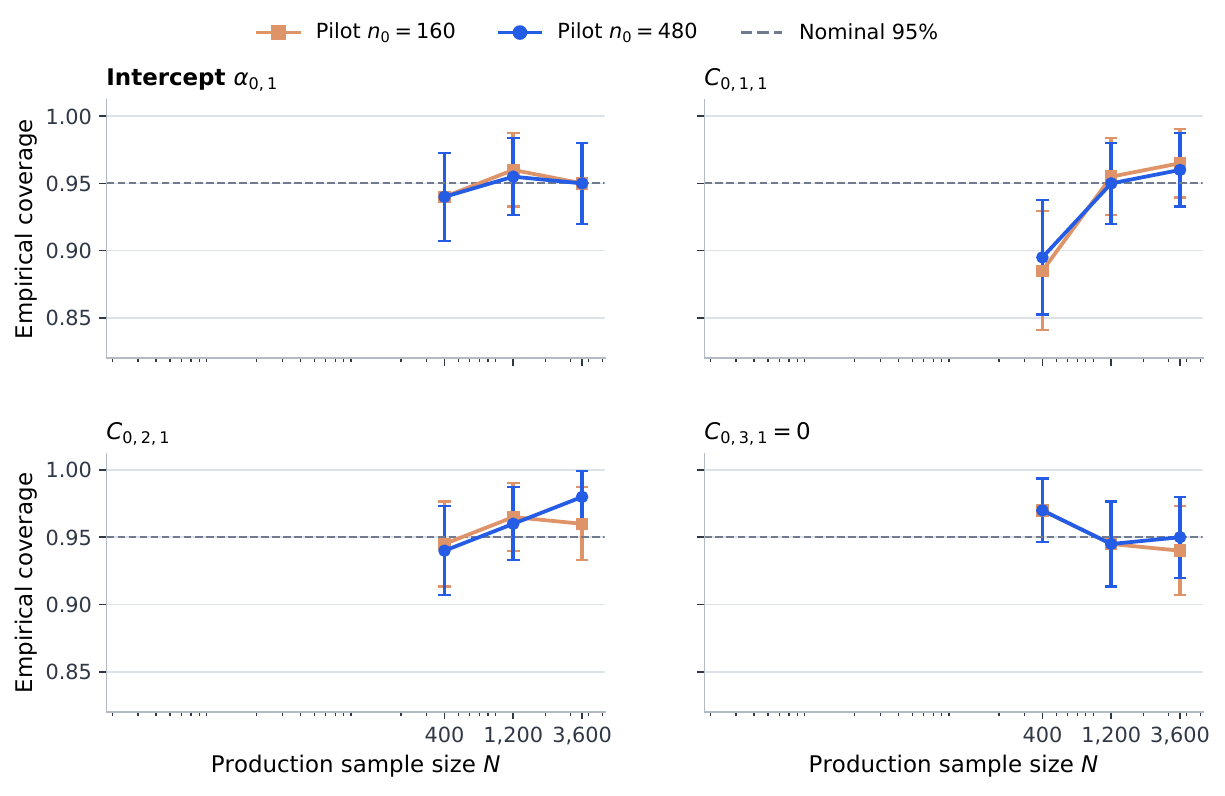}
\caption{Empirical coverage of the nominal 95\% robust intervals for the four contrasts. Bars represent $\pm1.96$ binomial MCSEs truncated to $[0,1]$. Each point uses 200 replications.}
\label{fig:sim_coverage}
\end{figure}

Table~\ref{tab:sim_inference_final} and Figure~\ref{fig:sim_coverage}
show coverage between $94\%$ and $98\%$ at $N=3600$, but only $88.5\%$
and $89.5\%$ for $C_{0,1,1}$ at $N=400$. Increasing the calibration size
from $160$ to $480$ reduces the median pilot error from $0.185$ to $0.110$
and the final median $D_N^{\rm LS}$ from $0.297$ to $0.128$.
The fixed pilots do not constitute an asymptotic sequence satisfying
\eqref{eq:tangent_pilot_accuracy}; the results illustrate finite-sample
performance, not indefinitely valid inference with a fixed pilot.

Overall, MRT-SC achieves estimation and prediction accuracy
comparable to full-data and exact-Gram renewable estimation
when the relevant coefficient directions are adequately
retained. The method reduces computational time relative
to full-raw refitting in larger dimensions and substantially
reduces historical storage relative to exact streaming.
These results demonstrate the statistical--computational
trade-off of MRT-SC, without implying uniform dominance
in accuracy or runtime. 

\subsection{Third-order tensor-on-tensor regression}
\label{subsec:sim_tensor_on_tensor}

To assess the response-side CP structure in \eqref{eq:cp}, we set
$L=M=3$, $(K_1,K_2,K_3)=(8,8,8)$, $(J_1,J_2,J_3)=(3,3,2)$,
and $R=2$. In particular,
\[
 \mathcal X_i\in\mathbb R^{8\times8\times8},\qquad
 \mathcal Y_i\in\mathbb R^{3\times3\times2},\qquad
 \mathcal B_0\in\mathbb R^{8\times8\times8\times3\times3\times2}.
\]
Here $p=512$, $J=18$, $D=6$, and $pJ=9216$.
The batch sizes are $(160,320,640)$, giving
$(N_1,N_2,N_3)=(160,480,1120)$. Independently across observations,
\begin{equation}
\begin{aligned}
 \bm x_i&\sim\mathcal N(\bm0,\bm\Sigma_x),\qquad
 \bm y_i=\bm C_0^\top\bm x_i+\bm e_i,\\
 \bm e_i&\sim\mathcal N(\bm0,\bm\Sigma_e),\qquad
 \bm e_i\perp\bm x_i,\\
 \bm\Sigma_e&=0.25\bigotimes_{m=M}^{1}\bm\Psi_m,
 \qquad [\bm\Psi_m]_{jk}=0.35^{|j-k|}.
\end{aligned}
\label{eq:tot_dgp}
\end{equation}
The response tensor is reconstructed using the first-index-fastest ordering
of Section~\ref{sec:general_model}. Define
\[
 \begin{aligned}
 \bm u_r&=\bm p_{Lr}\otimes\cdots\otimes\bm p_{1r},\qquad
 \bm v_r=\bm q_{Mr}\otimes\cdots\otimes\bm q_{1r},\\
 \bm C_{\rm raw}&=1.6\bm u_1\bm v_1^\top+1.2\bm u_2\bm v_2^\top,
 \quad \bm C_0=\frac{2\bm C_{\rm raw}}{\|\bm C_{\rm raw}\|_F}.
\end{aligned}
\]
Each factor in the array below is zero-padded to its mode dimension
and normalized to unit Euclidean norm. Amplitudes are absorbed into the
final response factor; the fitted factors are unrestricted.

\paragraph{Coefficient and predictor covariance.}
\[
\begin{array}{c|cc}
 &r=1&r=2\\ \hline
 \bm p_{1r}&(1,-0.65,0)^\top&(0,0,1)^\top\\
 \bm p_{2r}&(0.8,1,0)^\top&(0,0,1)^\top\\
 \bm p_{3r}&(1,0.5,-0.6)^\top&(0,1,0.5)^\top\\
 \bm q_{1r}&(1,-0.5,0)^\top&(0,0,1)^\top\\
 \bm q_{2r}&(0.8,1,0)^\top&(0,0,1)^\top\\
 \bm q_{3r}&(1,-0.6)^\top&(0.4,1)^\top
\end{array}
\]
Put
\[
 \begin{aligned}
 \bm w_1&=2^{-1/2}\{\bm u_1+(\bm e_8^{[8]})^{\otimes3}\},\qquad
 \bm w_2=2^{-1/2}\{\bm u_2+(\bm e_7^{[8]})^{\otimes3}\},\\
 \bm\Sigma_x&=\bm I_{512}+3\bm w_1\bm w_1^\top+2\bm w_2\bm w_2^\top.
\end{aligned}
\]
Take $\bm W_l$ as the first three columns of $\bm I_8$, so that
$q=27$. Both predictor columns and both response columns are orthogonal
by construction; consequently $\operatorname{rank}(\bm C_0)=2$,
the CP rank is exactly two, and $\|\bm C_{\rm raw}\|_F=2$.
The prescribed probe contains the true predictor factors, hence
\[
 \eta_W(\bm C_0)=0,\qquad
 \bm E_b\bm C_0=\bm0,\qquad
 \operatorname{rank}(\bm G_1)\le160<512.
\]
The predictor covariance is positive definite and nonseparable: for
example, the covariance between predictor coordinates $(1,1,1)$ and
$(8,8,8)$ is nonzero, whereas that between $(1,1,1)$ and $(8,1,1)$
is zero. A Kronecker product of positive definite mode factors cannot
have this pattern. Thus the alignment regime of
Theorem~\ref{thm:consistency_regimes} applies at the population level,
and the required sampling moments hold. The separate local penalty
regularity and numerical value-gap conditions are not asserted.

Write $\bm P_\otimes=\bm P_L\odot\cdots\odot\bm P_1$ and
$\bm Q_\otimes=\bm Q_M\odot\cdots\odot\bm Q_1$.
For each active Gram $\bm H_b^{\rm fit}\in\{\bm G_b,\bm K_b,\bm S_b\}$,
put $\bm\Gamma_b^{\rm fit}=\bm H_b^{\rm fit}+\lambda_{2,b}\bm I_p$.
The predictor and response block Hessians in \eqref{eq:block_quadratic} become
\begin{equation}
\begin{aligned}
 \bm H_{l,b}&=(\bm U_l^\top\bm\Gamma_b^{\rm fit}\bm U_l)
 \ast\{(\bm Q_\otimes^\top\bm Q_\otimes)\otimes
                       (\bm1_{K_l}\bm1_{K_l}^\top)\},\\
 \bm H_{L+m,b}&=\left\{(\bm P_\otimes^\top\bm\Gamma_b^{\rm fit}\bm P_\otimes)
       \ast\mathop{\ast}_{a\ne m}(\bm Q_a^\top\bm Q_a)\right\}
                        \otimes\bm I_{J_m}.
\end{aligned}
\label{eq:tot_block_hessian}
\end{equation}
Here $\bm U_l$ is the block map of \eqref{eq:runtime_kron_block}.
Equation~\eqref{eq:runtime_matrixfree_block} gives the MRT-SC Hessians
without forming $\bm S_b$ or the ambient design. The response factors
$\bm Q_1,\bm Q_2,\bm Q_3$ are updated separately.

We compare Full raw data, Exact streaming, Mode only and MRT-SC on the
same samples, with the penalties in \eqref{eq:sim_tuning} and the common
stopping rule $\|\mathcal R_1\|_2\le 1.00\times10^{-5}$ or 1500 sweeps.
The reciprocal step is $\lambda_{\max}(\bm H_{d,b})+10^{-8}$;
symmetric pseudoinverses use relative eigenvalue threshold $10^{-11}$.
The common initialization policy uses a fiber start from $\bm M_b$,
a spectral start from $\bm W\bm W^\top\bm M_b$ (rank-two SVD followed
by leading mode singular vectors), and the previous nonzero fit. After
12 smooth ridge-ALS sweeps with balancing per candidate, select the
smallest smooth objective, run the proximal trajectory without normalization,
and compare with zero. All cap-limited fits are retained; true coefficients
are not used in fitting. Explicit block-design checks for a separate
rank-two multiway example agree to tolerances $10^{-10}$.

There are 20 paired independent replications (NumPy PCG64, base seed 20261129, design seed index 1). On AMD EPYC 9V74 80-Core Processor, 4 concurrent replicate processes use single-thread BLAS and rotated serial method order within pairs. Timing excludes data generation, JIT compilation, diagnostics and file I/O. Full raw recomputes historical cross-moments; streaming updates use only the new batch. Wall times may include shared-resource contention; retained-state counts are analytical, not measured process memory.

\begin{figure}[tbp]
\centering
\includegraphics[width=\linewidth]{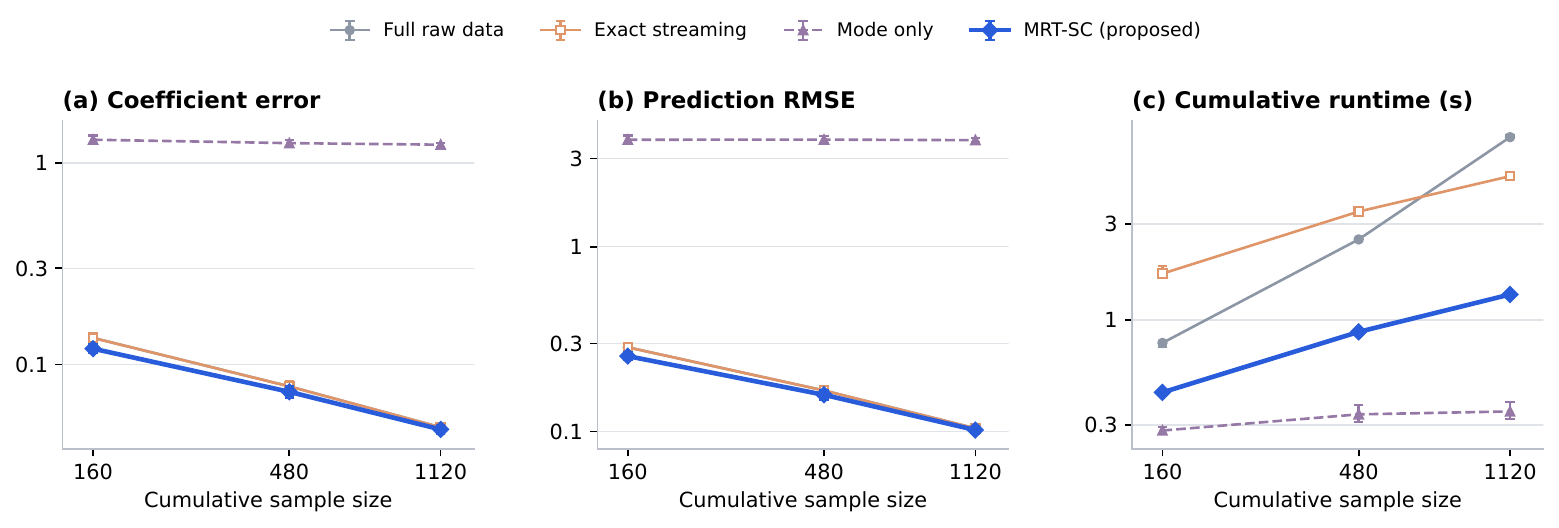}
\caption{Third-order tensor-on-tensor regression. CE and PR are means with
bars denoting $\pm1.96$ MCSEs; cumulative runtime is median with bars
spanning the interquartile interval. Blue denotes MRT-SC. Both axes are logarithmic; the Full raw and Exact
streaming error curves coincide to numerical precision. 20 paired
replications.}
\label{fig:tot_results}
\end{figure}

Table~\ref{tab:tot_results} reports final-batch CE and PR as defined in
\eqref{eq:sim_metrics} (zero intercept), three-batch cumulative time
as in \eqref{eq:runtime_metrics}, and analytical retained state as in
\eqref{eq:sim_storage_counts}. Figure~\ref{fig:tot_results} gives the
error and timing trajectories. All 240 selected fits enter the summaries; 40/240 meet the stationary tolerance. The final CE and PR are 0.048 and 0.102 for MRT-SC versus 0.049 and 0.104 for Exact streaming. Mode only gives 1.230 and 3.771. The maximum MRT-SC directional error is $1.72\times10^{-14}$, consistent with exact interpolation up to roundoff. Full raw data, Exact streaming and MRT-SC all exhaust the 1500-sweep cap at every batch. The final median proximal residuals for Exact streaming and MRT-SC are $1.33\times10^{-5}$ and $1.27\times10^{-5}$, respectively. The timings therefore compare finite-budget outputs, not common certified global optimization accuracy.

The median three-batch runtime is 1.339 s for MRT-SC, 8.120 s for Full raw data and 5.192 s for Exact streaming. The paired baseline/MRT-SC time ratios (median [Q1, Q3]) are 6.10 [6.02, 6.32] and 3.93 [3.86, 4.05], respectively. The analytical MRT-SC state requires 24,033 entries, only 8.86\% of the exact-streaming state. The full response-side CP model is retained throughout. These results illustrate comparable estimation accuracy and lower finite-budget computation and storage in this aligned six-mode design. They do not verify Assumption~\ref{ass:penalty} at rank two, the global value-gap condition, a high-dimensional rate or uniform dominance. The exact cross-moment of size $pJ$ remains a storage cost.

\begin{table}[tbp]
\centering
\caption{Third-order tensor-on-tensor regression. Final CE and PR are Monte Carlo means (MCSEs); cumulative runtime (s) is median [Q1, Q3]. Pass counts include all three batches. Entries are analytical retained numerical entries at $N_b=1120$, excluding factors, temporary arrays and optional validation.}
\label{tab:tot_results}
\small
\setlength{\tabcolsep}{2.8pt}
\begin{tabular}{lcccrr}
\toprule
Method & CE & PR & Time (s) [Q1,Q3] & Pass & Entries\\
\midrule
Full raw & 0.049 (0.001) & 0.104 (0.003) & 8.120 [8.048, 8.274] & 0/60 & 593,600 \\
Exact streaming & 0.049 (0.001) & 0.104 (0.003) & 5.192 [5.097, 5.413] & 0/60 & 271,360 \\
Mode only & 1.230 (0.015) & 3.771 (0.049) & 0.350 [0.323, 0.391] & 40/60 & 9,408 \\
\textbf{MRT-SC} & 0.048 (0.001) & 0.102 (0.003) & 1.339 [1.304, 1.348] & 0/60 & 24,033 \\
\bottomrule
\end{tabular}
\end{table}

To distinguish factor regularization from Gram compression, we use the
complete $2\times4$ factorial design
\begin{equation}
\begin{aligned}
 \bm H_b^{\rm fit}&\in\{\bm G_b,\bm S_b\},\qquad
 \mathcal L_c=\{0,0.05,0.5,1.5\},\\
 \lambda_{1,b}&=cN_b^{-1/2},\quad c\in\mathcal L_c,\qquad
 \lambda_{2,b}=0.05N_b^{-1/2}.
\end{aligned}
\label{eq:tot_sparse_ablation}
\end{equation}
All configurations use identical production samples, rank, probe and
initialization policy, and the preceding proximal update and stopping
rule. Warm starts are specific to each method and penalty path.
The two larger constants were introduced after the original weak-penalty
experiment, so the grid is exploratory. The case $c=0$ removes only the
factor-entry penalty; the factor-coercivity and whole-sequence convergence
results requiring $\lambda_{1,b}>0$ are not invoked for this comparator.
The complete grid consists of 480 outputs from 20 paired
replications and three analysis times. All cap-limited fits are retained.
The new reference run uses Python, 4 concurrent replicate processes and serial arms within each replicate. The complete grid is recomputed; its wall times are not pooled with the original benchmark. Generation, diagnostic calculations and compilation are excluded from candidate-fit times. The recorded processor is INTEL(R) XEON(R) PLATINUM 8573C. The historical retained-state comparison in the preceding paragraph concerns a single fitted path, not the extra validation sample or the multi-candidate tuning harness.

Let $\bm c_0=\vecop(\bm C_0)$ and
$\widehat{\bm c}_b=\vecop(\widehat{\bm C}_b)$, with true support
$\mathcal A_0=\{j:c_{0j}\ne0\}$, $|\mathcal A_0|=100$ and $pJ=9216$.
For $\widehat{\mathcal A}_b(\tau)=\{j:|\widehat c_{bj}|>\tau\}$, write
$\mathrm{TP}=|\mathcal A_0\cap\widehat{\mathcal A}_b(\tau)|$,
$\mathrm{FP}=|\widehat{\mathcal A}_b(\tau)\setminus\mathcal A_0|$,
$\mathrm{FN}=|\mathcal A_0|-\mathrm{TP}$, and
$\mathrm{TN}=pJ-|\mathcal A_0|-\mathrm{FP}$. Define
\begin{equation}
\begin{aligned}
 \mathrm{TPR}&=\frac{\mathrm{TP}}{\mathrm{TP}+\mathrm{FN}},\qquad
 \mathrm{FPR}=\frac{\mathrm{FP}}{\mathrm{FP}+\mathrm{TN}},\\
 F_1&=\frac{2\mathrm{TP}}{2\mathrm{TP}+\mathrm{FP}+\mathrm{FN}},\qquad
 Z_b(\tau)=1-\frac{|\widehat{\mathcal A}_b(\tau)|}{pJ}.
\end{aligned}
\label{eq:tot_sparse_metrics}
\end{equation}
Raw support uses $\tau=0$, and common-threshold support uses
$\tau_b=0.25N_b^{-1/4}$. The true zero fraction is $1-100/9216$.
CE and PR use the unthresholded CP reconstruction. These are coefficient
support measures, not identification of latent factor supports.

In addition to the production sample, generate $n_v=400$ independent
observations $(\bm x_i^{\rm val},\bm y_i^{\rm val})$ from the same design
in each replicate. The same validation sample is used for both methods
and all analysis times, without entering the production summaries.
For $a\in\{\mathrm{exact},\mathrm{MRT\text{-}SC}\}$, choose
\begin{equation}
 \widehat c_{a,b}=\arg\min_{c\in\mathcal L_c}
 \frac1{2n_v}\sum_{i=1}^{n_v}
 \big\|\bm y_i^{\rm val}
   -\widehat{\bm C}_{a,b}(c)^\top\bm x_i^{\rm val}\big\|_2^2,
 \label{eq:tot_validation_tuning}
\end{equation}
with ties resolved by the smaller $c$. The true coefficient, CE, PR and
true support are not used for selection. The four candidate paths are
maintained separately, so choosing a reported fit does not alter their
subsequent warm starts. This is a common finite-grid validation rule,
not a claim of optimal tuning or a data-driven basis-selection result.
The tuning-time total sums the four candidate-fit times and validation
loss evaluations through each batch; it is not a single-fit runtime.
The validation data and extra candidate states are excluded from the
single-path storage count above.

\begin{figure}[tbp]
\centering
\includegraphics[width=\linewidth]{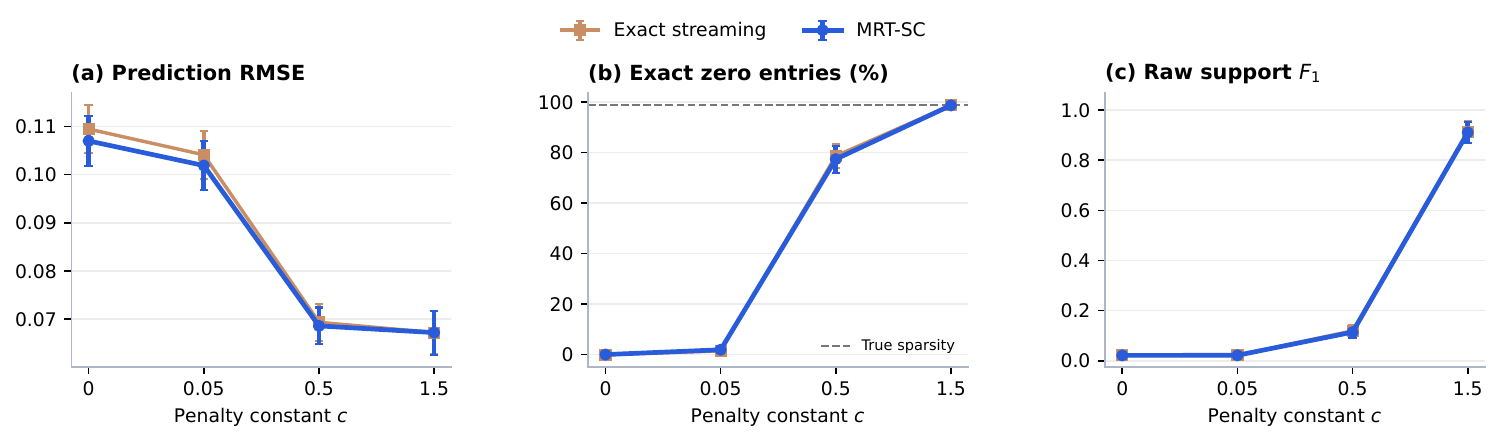}
\caption{Matched penalty grid for Exact streaming and MRT-SC at the
final batch. Points are means; bars denote $\pm1.96$ MCSEs. The dashed
horizontal line denotes the true zero fraction. All penalty levels are
shown for both methods.}
\label{fig:tot_sparse_path}
\end{figure}

Table~\ref{tab:tot_sparse_path} and Figure~\ref{fig:tot_sparse_path}
compare the two methods at each common penalty. For MRT-SC, CE and PR
change from 0.0502 and 0.1070 at $c=0$ to 0.0260 and 0.0672 at
$c=1.5$. At the latter level, the exact-streaming CE and PR are
0.0260 and 0.0672; the mean zero fractions are 98.68\% (Exact
streaming) and 98.67\% (MRT-SC), with raw $F_1$ scores 0.912 and
0.911. The paired differences (MRT-SC minus Exact streaming, MCSEs
in parentheses) in CE and PR are $-4.91\times10^{-6}$ ($3.59\times10^{-6}$) and $-7.50\times10^{-6}$ ($5.34\times10^{-6}$).
The median paired runtime ratio at this common penalty is 1.14 [1.07, 1.27].
These comparisons isolate the effect of changing the Gram approximation
at a fixed penalty and the effect of sparsity within each method.
The pass counts describe attained stationarity, not certified global
optimality.

\begin{table}[tbp]
\centering
\caption{Matched factor-penalty grid at $N_b=1120$. CE and PR are means
(MCSEs); other support entries are means. Zero is the exact coefficient
zero percentage. Pass counts span the three batches. Times are cumulative
medians [Q1, Q3] in seconds.}
\label{tab:tot_sparse_ablation}\label{tab:tot_sparse_path}
\small\setlength{\tabcolsep}{3pt}
\begin{tabular}{rlccrrr}
\toprule
\multicolumn{7}{l}{\textit{Panel A: Accuracy and coefficient support}}\\
$c$ & Method & CE & PR & Zero (\%) & Raw $F_1$ & Thr. $F_1$\\
\midrule
0 & Exact streaming & 0.0515 (0.0012) & 0.1095 (0.0025) & 0.00 & 0.021 & 0.980 \\
0 & \textbf{MRT-SC} & 0.0502 (0.0013) & 0.1070 (0.0026) & 0.00 & 0.021 & 0.980 \\
0.05 & Exact streaming & 0.0488 (0.0012) & 0.1041 (0.0025) & 1.44 & 0.022 & 0.979 \\
0.05 & \textbf{MRT-SC} & 0.0476 (0.0013) & 0.1019 (0.0026) & 1.90 & 0.022 & 0.979 \\
0.5 & Exact streaming & 0.0307 (0.0010) & 0.0693 (0.0020) & 78.65 & 0.119 & 0.979 \\
0.5 & \textbf{MRT-SC} & 0.0303 (0.0010) & 0.0686 (0.0019) & 77.37 & 0.114 & 0.979 \\
1.5 & Exact streaming & 0.0260 (0.0011) & 0.0672 (0.0023) & 98.68 & 0.912 & 0.978 \\
1.5 & \textbf{MRT-SC} & 0.0260 (0.0011) & 0.0672 (0.0023) & 98.67 & 0.911 & 0.978 \\
\bottomrule
\end{tabular}
\medskip
\begin{tabular}{rlrrcr}
\toprule
\multicolumn{6}{l}{\textit{Panel B: Raw support and computation}}\\
$c$ & Method & TPR & FPR & Time (s) [Q1,Q3] & Pass\\
\midrule
0 & Exact streaming & 1.000 & 1.0000 & 0.209 [0.152, 0.252] & 60/60 \\
0 & \textbf{MRT-SC} & 1.000 & 1.0000 & 0.051 [0.045, 0.075] & 60/60 \\
0.05 & Exact streaming & 1.000 & 0.9855 & 7.812 [6.285, 10.356] & 0/60 \\
0.05 & \textbf{MRT-SC} & 1.000 & 0.9807 & 2.540 [1.894, 3.569] & 0/60 \\
0.5 & Exact streaming & 1.000 & 0.2048 & 5.262 [4.367, 7.299] & 21/60 \\
0.5 & \textbf{MRT-SC} & 1.000 & 0.2179 & 1.854 [1.675, 2.678] & 21/60 \\
1.5 & Exact streaming & 1.000 & 0.0024 & 1.066 [0.907, 1.566] & 60/60 \\
1.5 & \textbf{MRT-SC} & 1.000 & 0.0024 & 0.951 [0.838, 1.344] & 60/60 \\
\bottomrule
\end{tabular}
\end{table}

\begin{figure}[tbp]
\centering
\includegraphics[width=\linewidth]{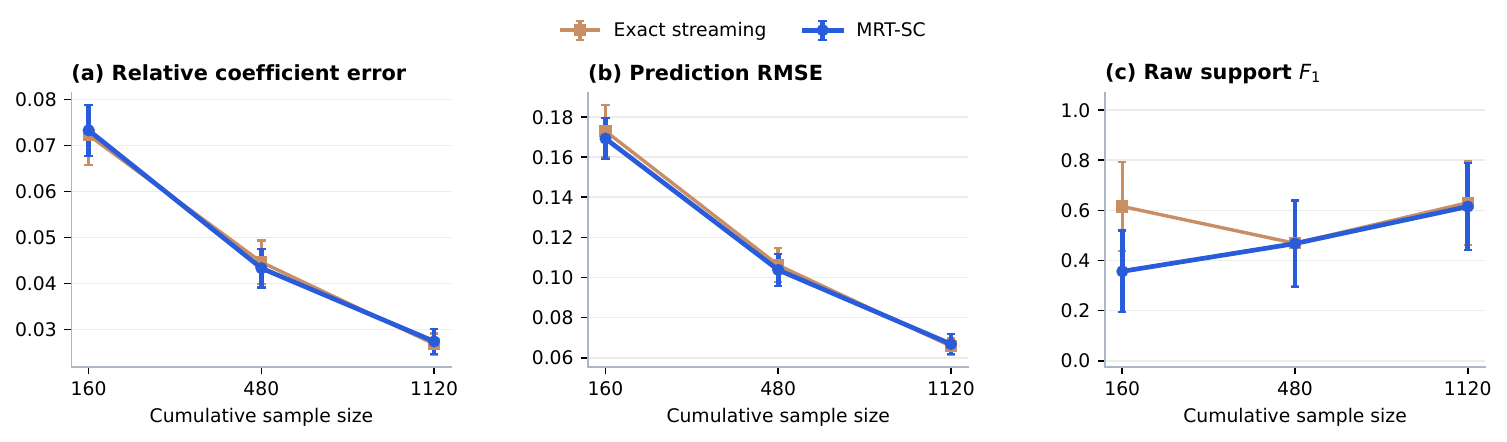}
\caption{Validation-selected CE, PR and raw support $F_1$ at successive
production analysis times. Both methods use the same candidate grid and
validation criterion. Points are means; bars denote $\pm1.96$ MCSEs.}
\label{fig:tot_sparse_ablation}
\end{figure}

For the common validation rule, final CE and PR are 0.0268 and
0.0658 for Exact streaming, versus 0.0274 and 0.0668
for MRT-SC (Table~\ref{tab:tot_validation_selection}). Their raw
$F_1$ scores are 0.630 and 0.615. The paired PR difference
(MRT-SC minus Exact streaming) is +0.00105 (0.00142). The cumulative tuning
costs, including all four candidate paths and validation evaluations,
are 13.840 [12.272, 19.378] and 5.696 [4.668, 7.299] seconds (median [Q1,Q3]), respectively,
with paired median ratio 2.78 [2.38, 3.01]. These totals include separate
summary updates for each candidate; sharing a state could reduce the
tuning cost.
Figure~\ref{fig:tot_sparse_ablation} reports the validation-selected
outputs across the three batches. The results compare the two procedures
under a shared selection rule rather than comparing a strongly penalized
MRT-SC fit against a weakly penalized exact baseline. The experiment uses
a deliberately aligned probe and a prescribed rank; neither uniform
statistical superiority nor optimality over untested penalties follows.
The grid was motivated by earlier results on these same production samples,
so the validation study is not an independent confirmatory experiment.

\begin{table}[tbp]
\centering
\caption{Validation-selected outputs at $N_b=1120$.
Selection counts correspond to $c=0,0.05,0.5,1.5$ in that order.
CE and PR are means (MCSEs); Zero and raw $F_1$ are means.
Pass counts span all three selected analysis times.}
\label{tab:tot_validation_selection}
\small\setlength{\tabcolsep}{3pt}
\begin{tabular}{lcccccr}
\toprule
Method & Counts & CE & PR & Zero (\%) & Raw $F_1$ & Pass\\
\midrule
Exact streaming & 0/0/7/13 & 0.0268 (0.0012) & 0.0658 (0.0021) & 92.95 & 0.630 & 42/60 \\
\textbf{MRT-SC} & 0/1/6/13 & 0.0274 (0.0014) & 0.0668 (0.0024) & 88.40 & 0.615 & 42/60 \\
\bottomrule
\end{tabular}
\end{table}

\section{International portfolio risk forecasting}
\label{sec:empirical}

\subsection{Financial data and tensor construction}
\label{subsec:emp_data}

We consider one-week-ahead risk prediction for characteristic-sorted
international equity portfolios. The data source is the Kenneth R. French
Data Library,\footnote{\url{https://mba.tuck.dartmouth.edu/pages/faculty/ken.french/data_library.html}. Portfolio definitions: \url{https://mba.tuck.dartmouth.edu/pages/faculty/ken.french/Data_Library/tw_5_ports_developed.html}.}
which provides daily returns on regional portfolios formed jointly on
market equity (size) and book-to-market equity. We use the value-weighted
$5\times5$ portfolios for North America, Europe, Japan and Asia Pacific
excluding Japan. The corresponding daily series begin in July 1990.
Returns are expressed in US dollars and incorporate dividends and capital
gains. We fix the data cutoff at 31 December 2025 and retain the downloaded
archives and their checksums to identify the data vintage.

Let $r_{d,g,s,v}$ be the simple daily return, expressed as a decimal, for
region $g\in\{1,\ldots,4\}$, size group $s\in\{1,\ldots,5\}$ and
book-to-market group $v\in\{1,\ldots,5\}$. The region order is North
America, Europe, Japan and Asia Pacific excluding Japan. Size and
book-to-market indices are ordered from low to high. Missing-return codes
are removed before aggregation. Let $\mathcal D_t$ denote the intersection
of complete return dates in all 100 portfolios in calendar week $t$,
ending on Friday. Retain weeks with $|\mathcal D_t|\ge3$ and Friday no later
than 31 December 2025. For these weeks define
\begin{equation}
 \mathcal V_t[g,s,v]=
 \log\left(\epsilon+\sum_{d\in\mathcal D_t}r_{d,g,s,v}^{\,2}\right),
 \qquad \epsilon=10^{-8}.
 \label{eq:emp_weekly_risk}
\end{equation}
This is a common-day, daily-return-based log realized-variance proxy,
not an intraday measure of integrated variance. Holiday weeks may have
fewer contributing days; no missing return is imputed as zero. The
analysis is a retrospective forecast exercise using a fixed-vintage
archive, not a reconstruction of the date on which each data file was
publicly released.

Set $H=10$ and $j=s+5(v-1)$. At the end of week $t$, define
\begin{equation}
 \begin{aligned}
  \mathcal X_t[g,j,h]&=\mathcal V_{t-h+1}[g,s,v],
       &&h=1,\ldots,H,\\
  \mathcal Y_t[g',s',v']&=\mathcal V_{t+1}[g',s',v'].
 \end{aligned}
 \label{eq:emp_tensor_construction}
\end{equation}
Only pairs with $H+1$ consecutive eligible calendar weeks are used.
Consequently,
\[
 \mathcal X_t\in\mathbb R^{4\times25\times10},\qquad
 \mathcal Y_t\in\mathbb R^{4\times5\times5},\qquad
 (p,J)=(1000,100).
\]
The predictor modes represent region, portfolio type and lag, and the
response modes represent region, size and book-to-market group. The
coefficient tensor has dimension
$4\times25\times10\times4\times5\times5$ and contains $10^5$ entries.
All vectorizations use the first-index-fastest convention of
Section~\ref{sec:general_model}.

To fix the penalty scale, let $\mu_{\rm cal}$ and $\sigma_{\rm cal}>0$
be the pooled mean and population standard deviation of the log-risk
entries in the 1991--2000 calibration weeks. Use the common affine map
$f_{\rm cal}(z)=(z-\mu_{\rm cal})/\sigma_{\rm cal}$ for both predictors
and responses throughout the analysis. This scalar transformation
preserves the slope tensor's CP rank and support; it changes the intercept.
We use the centered criterion of Section~\ref{sec:renewable}, with
an unpenalized intercept, and the CP reconstruction in \eqref{eq:cp}:
\begin{equation}
 \bm y_t^{\rm sc}=\bm\alpha+\bm C(\Theta)^\top\bm x_t^{\rm sc}
      +\bm e_t,
 \qquad
 \mathcal B(\Theta)=\sum_{r=1}^R
 \bm p_{1r}\circ\bm p_{2r}\circ\bm p_{3r}\circ
 \bm q_{1r}\circ\bm q_{2r}\circ\bm q_{3r},
 \quad R=5.
 \label{eq:emp_cp_model}
\end{equation}
The working rank $R=5$ is selected by chronological validation below;
its factor tuple contains $R(4+25+10+4+5+5)=265$ raw entries, in addition
to $J=100$ intercept coordinates. This is a predictive working model,
not an assertion that the financial process has an exactly rank-five
coefficient.

\begin{figure}[tbp]
 \centering
 \includegraphics[width=\linewidth]{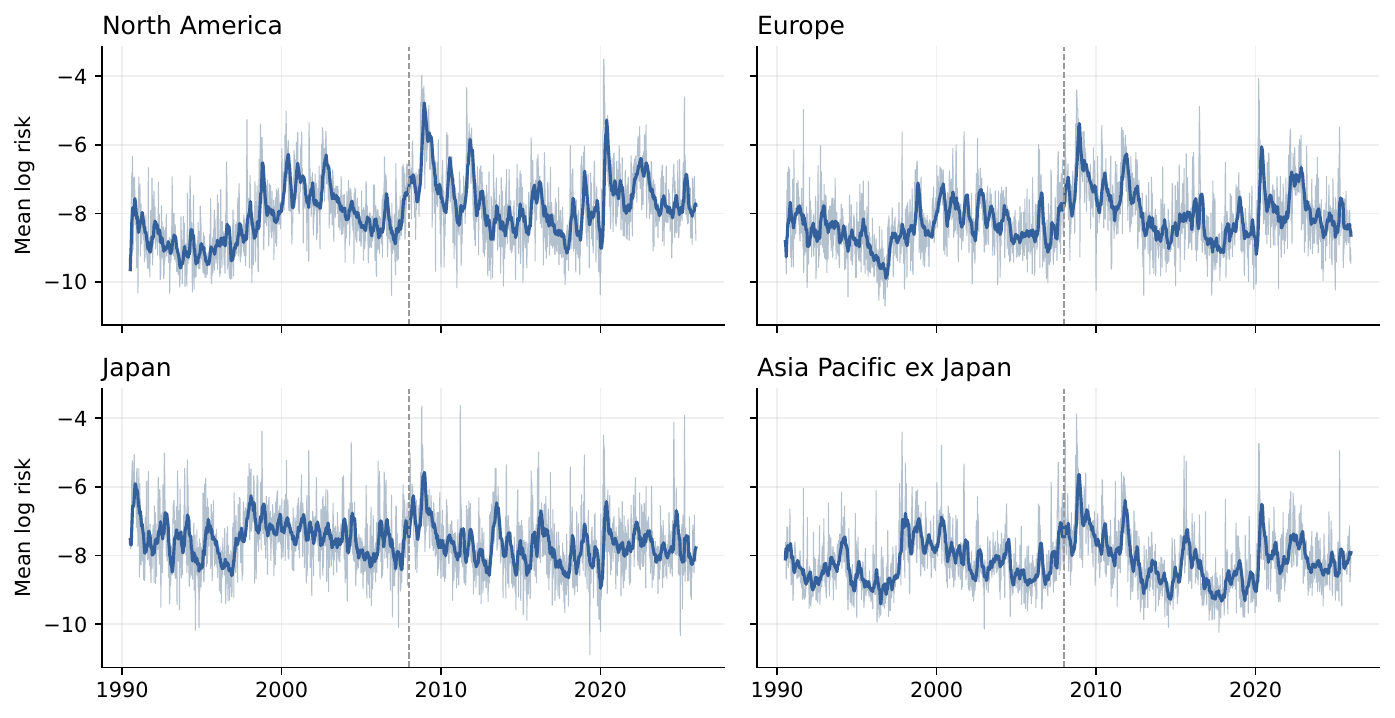}
 \caption{Mean log-risk over the 25 portfolios in each region, 1990--2025. Thin lines are weekly observations; darker lines are trailing 13-week means. The dashed line marks the start of the test period.}
 \label{fig:emp_risk_history}
\end{figure}

The four supplied October 2026 Bloomberg-vintage archives contain 9,263
common dated observations through 31 December 2025, with no missing portfolio returns
in this interval. There are 1,852 eligible weeks from 6 July 1990 to
26 December 2025 and 1,842 complete lagged pairs. Sixteen pre-1991
pairs are not used in the declared splits. The pooled calibration location and scale are
$\mu_{\rm cal}=-8.1664$ and $\sigma_{\rm cal}=1.1887$.
Figure~\ref{fig:emp_risk_history} displays the observed regional risk series.

\subsection{Renewable estimation and forecasting protocol}
\label{subsec:emp_protocol}

The target-week splits in Table~\ref{tab:emp_periods} are unchanged from
our initial application. The present analysis is an exploratory
retuning exercise: the 2008--2025 period was examined in the original
analysis. All numerical choices in the new search use calibration and
validation observations only; the reused test period is not an independent
confirmatory evaluation.
\begin{table}[tbp]
\centering\small
\caption{Chronological periods for the empirical application.}
\label{tab:emp_periods}
\begin{tabular}{llrp{5.8cm}}
\toprule
Period & Role & Pairs & Use of observations\\
\midrule
1991--2000 & Calibration & 522 & Freeze the feature map and learn probe bases.\\
2001--2005 & Initial training & 261 & Initialize production summaries.\\
2006--2007 & Validation & 104 & Select rank and penalty/probe settings by rolling forecasts.\\
2008--2025 & Evaluation & 939 & Weekly forecasts; quarterly expanding-window renewal.\\
\bottomrule
\end{tabular}
\end{table}

Fit three exact-Gram CP pilots of rank five on 1991--2000, 1991--1995
and 1996--2000, respectively, with $(c_1,c_2)=(1.5,5)$ and at most
180 proximal sweeps. For pilot $a$, let $\widetilde{\bm B}_{(l)}^{(a)}$
be the predictor-mode-$l$ unfolding of the reconstructed coefficient.
Let $\bm D_{l,\rm cal}$ be the calibration predictor mode moment
numerator. Form
\[
 \bm L_l=\sum_{a=1}^{3}
 \frac{\widetilde{\bm B}_{(l)}^{(a)}(\widetilde{\bm B}_{(l)}^{(a)})^\top}
 {\max\{\|\widetilde{\bm B}_{(l)}^{(a)}\|_F^2,10^{-20}\}}
 +0.05\frac{\bm D_{l,\rm cal}}{\tr(\bm D_{l,\rm cal})}.
\]
One pilot yields a zero coefficient and contributes zero to the sum.
The remaining two contribute estimated directions; the mode-moment
term supplies complementary information. Let $\bm U_l$ contain the
orthonormal eigenvectors of $\bm L_l$ in decreasing eigenvalue order. Set
\begin{equation}
 \bm W_l=\bm U_l[:,1:q_l],\qquad
 \bm W=\bm W_3\otimes\bm W_2\otimes\bm W_1,
 \qquad q=\prod_{l=1}^3q_l.
 \label{eq:emp_probe}
\end{equation}
The candidate probe tuples are $(2,5,4)$, $(4,5,4)$, $(4,8,5)$ and
$(4,10,6)$, giving $q=40,80,160,240$. The bases are frozen before
production. Neither exact alignment nor independence between
chronologically separated samples is assumed. Factors are not constrained
to the retained probe space.

All CP methods use the centered penalized criterion
\begin{equation}
\begin{aligned}
 F_{a,b}(\Theta;c_1,c_2)={}&\frac{s_{yy,b}^c}{2N_b}
 -\langle\bm M_b^c,\bm C(\Theta)\rangle_F
 +\frac12\tr\{\bm C(\Theta)^\top\bm H_{a,b}^{\rm fit,c}\bm C(\Theta)\}\\
 &+\frac{c_1}{\sqrt{N_b}}\pen(\Theta)
 +\frac{c_2}{2\sqrt{N_b}}\|\bm C(\Theta)\|_F^2,\\
 \bm H_{a,b}^{\rm fit,c}&\in\{\bm G_b^c,\bm K_b^c,\bm S_b^c\}.
\end{aligned}
\label{eq:emp_objective}
\end{equation}
The main matched comparison uses Exact streaming (incrementally retained
$\bm G_b^c$) and MRT-SC (matrix-free $\bm S_b^c$). Persistence,
$\widehat{\mathcal Y}_t=\mathcal V_t$, provides a simple financial
benchmark. The original Full raw, Mode only, and zero-$\ell_1$ ablations
are retained in Table~\ref{tab:emp_forecast} as historical reference
results, not as retuned competitors. Full raw uses the exact objective;
Mode only substitutes $\bm K_b^c$. The $c_1=0$ ablations are numerical
comparisons outside the positive-factor-penalty coercivity assumption.

The finite search uses the chronological validation loss
\begin{equation}
 \mathcal L_{\rm val}(a,R,c_1,c_2,\bm W)
 =\frac{1}{J|\mathcal I_{\rm val}|}
 \sum_{t\in\mathcal I_{\rm val}}
 \|\mathcal Y_t-\widehat{\mathcal Y}_{a,t}\|_F^2.
 \label{eq:emp_tuning}
\end{equation}
Nine exact-Gram configurations are screened with 100 proximal sweeps;
four probe tuples are screened at the best exact-Gram configuration.
The two best exact configurations are then fitted by both methods with
a 220-sweep cap, using the screen-selected $q=240$ for MRT-SC.
Table~\ref{tab:emp_validation} reports the complete search and a secondary
$q=40$ check at the larger budget. Both methods select the common setting
\[
 R=5,\qquad c_1=1.5,\qquad c_2=5.
\]
The primary compressed path follows the screen-selected probe. The
$q=40$ path is an additional sensitivity comparison because of its
nearly tied screening loss, and is not selected using test errors.
\begin{table}[tbp]
\centering\small
\caption{Chronological validation: RMSE for the finite screening and refinement search. The secondary $q=40$ path uses the common refined rank and penalties.}
\label{tab:emp_validation}
\begin{tabular}{llrrrrr}
\toprule
Stage & Method & $R$ & $c_1$ & $c_2$ & $q$ & RMSE\\
\midrule
Screen (100) & Exact streaming & 5 & 1.5 & 5 & -- & 0.9272 \\
 & Exact streaming & 3 & 1.5 & 20 & -- & 0.9311 \\
 & Exact streaming & 5 & 1.5 & 20 & -- & 0.9326 \\
 & Exact streaming & 3 & 1.5 & 5 & -- & 0.9342 \\
 & Exact streaming & 3 & 0.5 & 5 & -- & 0.9472 \\
 & Exact streaming & 3 & 3 & 5 & -- & 0.9477 \\
 & Exact streaming & 1 & 1.5 & 5 & -- & 0.9611 \\
 & Exact streaming & 3 & 1.5 & 1.5 & -- & 0.9638 \\
 & Exact streaming & 3 & 1.5 & 0.05 & -- & 1.1947 \\
\addlinespace
Screen (100) & MRT-SC & 5 & 1.5 & 5 & 240 & 0.9240 \\
 & MRT-SC & 5 & 1.5 & 5 & 40 & 0.9244 \\
 & MRT-SC & 5 & 1.5 & 5 & 160 & 0.9251 \\
 & MRT-SC & 5 & 1.5 & 5 & 80 & 0.9304 \\
\addlinespace
Refine (220) & Exact streaming & 5 & 1.5 & 5 & -- & 0.9273 \\
 & Exact streaming & 3 & 1.5 & 20 & -- & 0.9310 \\
 & MRT-SC & 5 & 1.5 & 5 & 240 & 0.9262 \\
 & MRT-SC & 3 & 1.5 & 20 & 240 & 0.9308 \\
\addlinespace
Secondary (220) & MRT-SC & 5 & 1.5 & 5 & 40 & 0.9244 \\
\bottomrule
\end{tabular}
\end{table}

At the first forecast origin of each target quarter, add only newly
completed pairs since the preceding update. The training sample starts
in 2001, includes previously observed validation targets, and expands
from 365 to 1,291 pairs over the 72 evaluation quarters. Retain the
first moments and apply the exact global centering identities in
\eqref{eq:centered_mode_summaries}. The intercept in scaled coordinates is
\[
 \widehat{\bm\alpha}_{a,b}=\overline{\bm y}_b^{\rm sc}
 -\widehat{\bm C}_{a,b}^\top\overline{\bm x}_b^{\rm sc}.
\]
Both retuned methods use the same cyclic proximal updates in
\eqref{eq:structured_prox}, with
$\gamma_{d,b}=\lambda_{\max}(\bm H_{d,b})+10^{-8}$,
$K_{\max}=220$ and tolerance $\|\mathcal R_1\|_2\le10^{-5}$.
Unprojected cross-moment fiber and spectral starts, and the previous
fit when nonzero, receive 12 smooth preparation sweeps with balancing.
The unprepared warm start and zero tuple are also compared. Select the
lowest penalized objective among these initial candidates, then apply
one proximal trajectory without renormalization. All cap-limited fits
are retained. The exact implementation uses algebraically equivalent
packed mode contractions for its conditional Hessians. No change to
the estimator or correction in Sections~\ref{sec:summaries}--\ref{sec:renewable}
is required.

For each target week, the forecast in original log-risk units is
\begin{equation}
 \widehat{\bm y}_{a,t}=\mu_{\rm cal}\bm 1_J+\sigma_{\rm cal}
 \{\widehat{\bm\alpha}_{a,b}+\widehat{\bm C}_{a,b}^\top\bm x_t^{\rm sc}\}.
 \label{eq:emp_forecast}
\end{equation}
Coefficients remain fixed within each target quarter and lagged predictors
are updated weekly. No response dated after a forecast origin enters
its model or predictors.

\subsection{Predictive accuracy and computational efficiency}
\label{subsec:emp_accuracy}
Let $\mathcal I_{\rm test}$ be the common set of eligible forecast origins
with target weeks in 2008--2025 and $N_{\rm test}=|\mathcal I_{\rm test}|$.
For the error $\bm d_{a,t}=\bm y_t-\widehat{\bm y}_{a,t}$ in unscaled
log-risk units, report
\begin{equation}
 \begin{aligned}
 \mathrm{RMSE}_a&=\left\{\frac{1}{JN_{\rm test}}
           \sum_{t\in\mathcal I_{\rm test}}\|\bm d_{a,t}\|_2^2\right\}^{1/2},\\
 \mathrm{MAE}_a&=\frac{1}{JN_{\rm test}}
           \sum_{t\in\mathcal I_{\rm test}}\|\bm d_{a,t}\|_1,\\
 \mathrm{QLIKE}_a&=\frac{1}{JN_{\rm test}}
           \sum_{t\in\mathcal I_{\rm test}}\sum_{j=1}^J
           \{\exp(d_{a,t,j})-d_{a,t,j}-1\}.
 \end{aligned}
 \label{eq:emp_losses}
\end{equation}
QLIKE evaluates the positive variance-proxy forecast obtained by
exponentiating the predicted log risk, without claiming that this
exponentiation estimates the conditional mean of the variance. Lower
RMSE, MAE and QLIKE are preferable. The replication files also report region-specific losses and results for the prespecified subperiods 2008--2009, 2010--2019, 2020 and 2021--2025.

For the retuned CP paths, let $T_{a,b}$ denote measured elapsed time from
summary renewal through operator preparation, initialization, optimization,
forecasting and quarterly diagnostics. The cumulative wall time and
speed ratio at probe dimension $q$ are
\begin{equation}
 T_a^{\rm test}=\sum_b T_{a,b},\qquad
 \mathrm{Speedup}_{\rm exact}(q)=
 \frac{T_{\rm exact}^{\rm test}}{T_{\rm MRT\text{-}SC(q)}^{\rm test}}.
 \label{eq:emp_runtime}
\end{equation}
The retuning experiment uses one BLAS thread per fitting path, warmed
numerical kernels, and overlapping independent processes. Data loading,
calibration, validation and report generation are excluded from these
production timings. The original timings use the original protocol
and are not pooled with the retuned paths. The measured ratios describe
the implementations and fixed numerical budgets in this environment;
concurrent resource contention and differing residuals preclude an
interpretation as a time-to-equal-optimization-accuracy comparison.

Under the dense-array convention, the centered retained-state counts are
\begin{equation}
\begin{aligned}
 m_{\rm exact}&=p^2+pJ+p+J,\\
 m_{\rm MRT\text{-}SC}&=\sum_l K_l^2+pJ+p+J+pq+q^2+\sum_l K_lq_l .
\end{aligned}
\label{eq:emp_storage}
\end{equation}
These counts include the cached projected core but exclude scalar counters,
CP factors, validation probes and temporary work arrays. They are analytical
retained-state counts, not measured process peak memory.

\begin{table}[tbp]
\centering\small
\caption{Forecast accuracy over 939 common target weeks (93,900 portfolio-week predictions). Original results and retuned results are reported separately because the numerical protocols differ.}
\label{tab:emp_forecast}
\begin{tabular}{lrrr}
\toprule
Method & RMSE & MAE & QLIKE\\
\midrule
\multicolumn{4}{l}{\textit{Original protocol: CP fits, rank 3, 150 sweeps}}\\
Persistence & 1.0958 & 0.8550 & 0.9141\\
Full raw & 0.9925 & 0.7708 & 0.7168 \\
Exact streaming & 0.9925 & 0.7708 & 0.7168\\
Mode only & 2.0149 & 1.5249 & 1.8383 \\
Exact streaming ($c_1=0$) & 1.0093 & 0.7825 & 0.7898\\
MRT-SC ($c_1=0$) & 1.2840 & 1.0124 & 1.3099\\
MRT-SC ($q=40$) & 1.2585 & 0.9918 & 1.2154\\
\midrule
\multicolumn{4}{l}{\textit{Retuned protocol: rank 5, 220 sweeps}}\\
Exact streaming & 0.9161 & 0.7085 & 0.5119\\
MRT-SC ($q=40$) & 0.9201 & 0.7123 & 0.5181\\
MRT-SC ($q=240$) & 0.9141 & 0.7078 & 0.5136\\
\bottomrule
\end{tabular}
\end{table}

Under the original protocol, MRT-SC has RMSE 1.2585 versus 0.9925
for Exact streaming and 2.0149 for Mode only. The retuned comparison
substantially reduces this prediction gap: the respective RMSEs are
0.9161, 0.9201 and 0.9141 for Exact streaming, MRT-SC ($q=40$) and
MRT-SC ($q=240$). Relative to the retuned exact benchmark, the small
probe increases RMSE by only $0.44\%$, and the larger probe gives a
slightly lower RMSE. These are descriptive differences, not a formal
noninferiority or superiority test. Both compressed configurations
improve on the persistence forecast. The sensitivity comparison suggests
that improved calibration and regularization can be important even
without increasing the original probe dimension; their separate effects
are not identified by this combined retuning.

\begin{table}[tbp]
\centering\small
\setlength{\tabcolsep}{4pt}
\caption{Matched retuned computational comparison. Pass counts use the absolute $10^{-5}$ proximal-residual tolerance; retained entries are analytical.}
\label{tab:emp_storage}
\begin{tabular}{lrrrrr}
\toprule
Method & Wall (s) & CPU (s) & Entries & Passes & Med. residual\\
\midrule
Exact streaming & 369.36 & 368.82 & 1,101,100 & 0/72 & 0.0664 \\
MRT-SC ($q=40$) & 57.22 & 57.13 & 143,614 & 0/72 & 0.0637 \\
MRT-SC ($q=240$) & 117.12 & 117.02 & 399,767 & 0/72 & 0.0345 \\
\bottomrule
\end{tabular}
\end{table}

\begin{figure}[tbp]
\centering
\includegraphics[width=\linewidth]{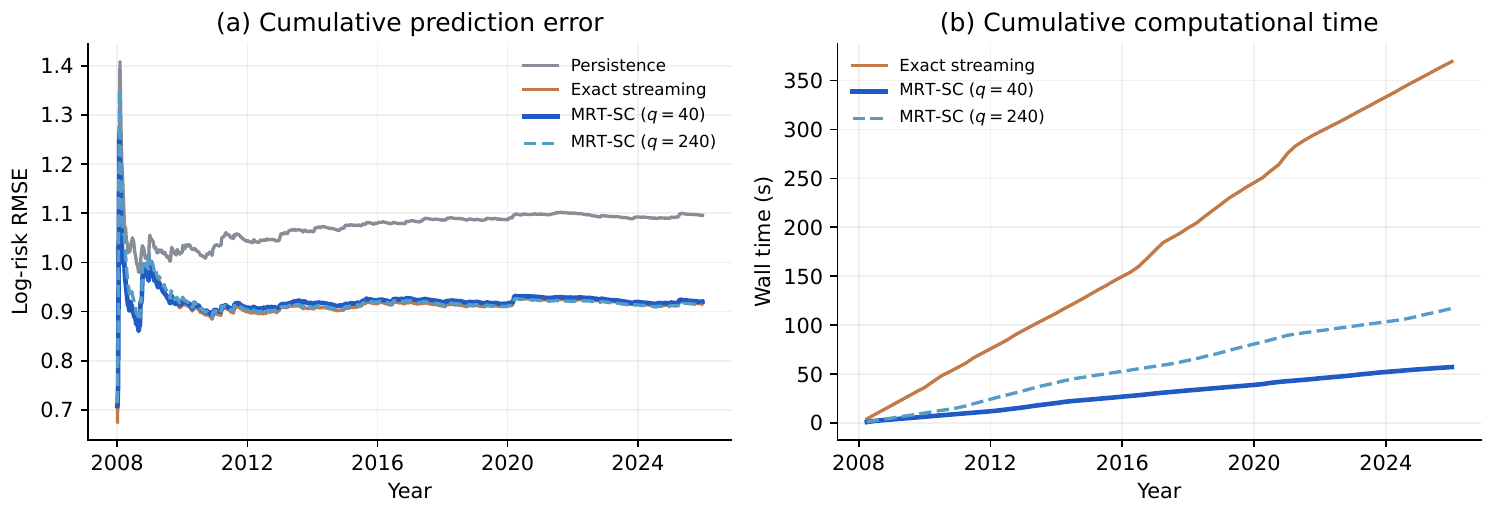}
\caption{Cumulative log-risk RMSE (left) and cumulative measured wall time for the matched CP fits (right). Blue curves identify MRT-SC.}
\label{fig:emp_accuracy}
\end{figure}

\begin{figure}[tbp]
\centering
\includegraphics[width=\linewidth]{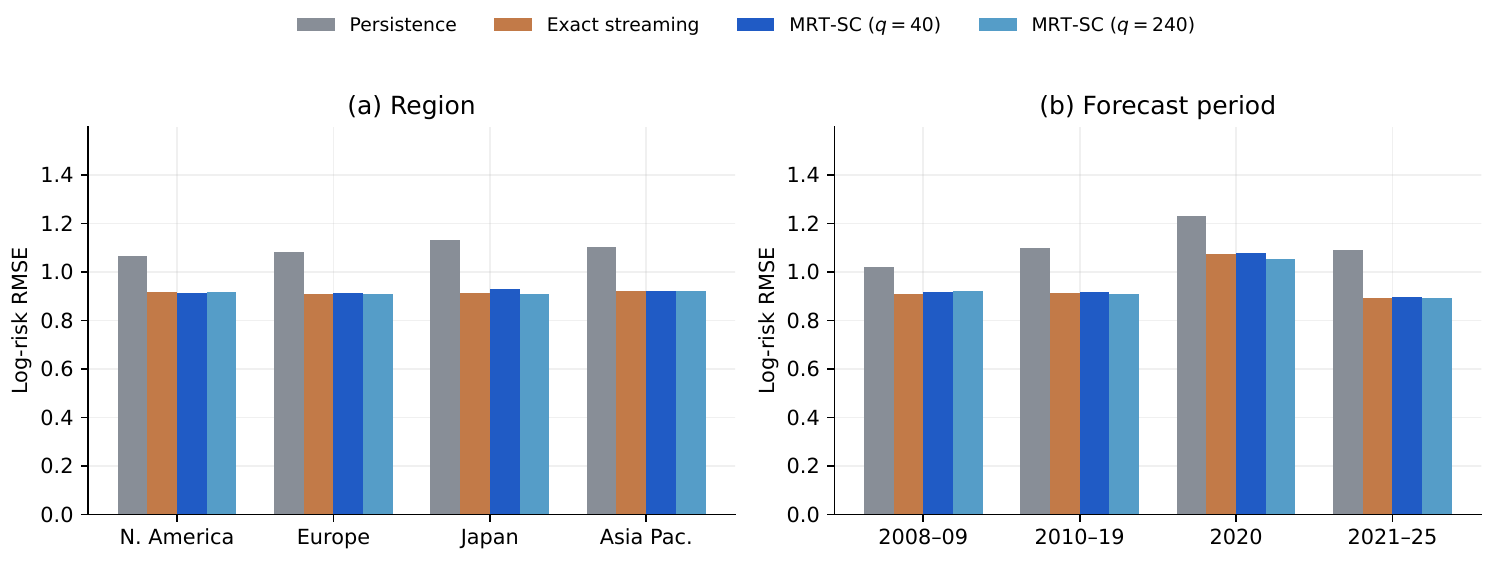}
\caption{RMSE by region and forecast subperiod for persistence and the three retuned configurations.}
\label{fig:emp_regional}
\end{figure}

The measured wall times for the matched comparison are 369.36, 57.22
and 117.12 seconds. At $q=40$, MRT-SC has a cumulative wall-time ratio
of 6.45 relative to Exact streaming. The reduction in retained state is
\[
 1-\frac{143{,}614}{1{,}101{,}100}=0.8696,
\]
while the $q=240$ configuration retains 399,767 entries. Thus the small
probe offers a useful descriptive accuracy--storage trade-off without
requiring a new estimation framework. None of the 72 quarterly fits in each retuned path attains
the strict stationarity tolerance; the residuals
are nevertheless smaller than those of the original positive-penalty
fits. The timings are therefore fixed-budget comparisons, not certified
common-gap results. Figures~\ref{fig:emp_accuracy} and~\ref{fig:emp_regional}
show cumulative performance and the disaggregated errors for the retuned
paths and persistence.


\subsection{Sparse coefficient structure and financial interpretation}
\label{subsec:emp_sparse}
Unlike the simulation, the true coefficient and its support are unknown.
We assess the reconstructed coefficient's empirical sparsity rather than
report a true-support $F_1$ score. Let $\widehat{\mathcal B}_{a,b}$ be the
coefficient tensor and $\widehat\Theta_{a,b}$ its fitted factors. Define
\begin{equation}
 \begin{aligned}
 Z_{a,b}&=1-\frac{\#\{j:\widehat c_{a,b,j}\ne0\}}{pJ},\\
 Z^{\rm fac}_{a,b}&=1-\frac{\sum_{d=1}^D\#\{(k,r):\widehat F_{d,a,b}[k,r]\ne0\}}
                             {R\sum_{d=1}^D I_d},\qquad
 \widehat{\bm c}_{a,b}=\vecop(\widehat{\bm C}_{a,b}).
 \end{aligned}
 \label{eq:emp_sparse_metrics}
\end{equation}
The zero fraction of the coefficient is invariant to factor permutations
and compensating rescalings; the factor zero fraction is descriptive of
the fitted representation, not an identifiable factor support. Forecasts
use the fitted CP coefficient without post-estimation thresholding.
The original zero-penalty variants illustrate the effect of the factor penalty under the initial protocol. The retuned paths do not constitute a matched zero-penalty ablation.

For economic interpretation, write the final MRT-SC ($q=40$) coefficient in the
original lag order as
$\widehat{\mathcal B}[g,j,h,g',s',v']$. The common scalar transformation
applied to predictors and responses cancels from the original-unit slope.
For a nonzero coefficient define normalized cross-market and lag energies
\begin{equation}
 \begin{aligned}
 A_{gg'}&=\frac{\|\widehat{\mathcal B}[g,:,:,g',:,:]\|_F^2}
                    {\|\widehat{\mathcal B}\|_F^2},\\
 L_h&=\frac{\|\widehat{\mathcal B}[:,:,h,:,:,:]\|_F^2}
                    {\|\widehat{\mathcal B}\|_F^2},\\
 \sum_{g=1}^4\sum_{g'=1}^4 A_{gg'}&=1,
 \qquad \sum_{h=1}^{10}L_h=1.
 \end{aligned}
 \label{eq:emp_energy}
\end{equation}
If the coefficient is zero, set both energy displays to zero. The
off-diagonal entries of $A$ describe relative cross-region coefficient
magnitudes; $L_h$ measures the allocation of squared coefficient norm
across historical weeks. These summaries are invariant to equivalent
factor representations and do not require CP factor identification.
Because predictor correlations are not accounted for by these norms,
they are not variance decompositions or causal spillover measures.

\begin{table}[tbp]
\centering\small
\caption{Retuned fitted sparsity at the final update. Near zero denotes $|\widehat c_j|\le10^{-3}\|\widehat{\bm C}\|_{\max}$. Mean coefficient zeros averages over 72 updates.}
\label{tab:emp_sparse}
\begin{tabular}{lrrrr}
\toprule
Method & Coeff. zeros (\%) & Factor zeros (\%) & Near zero (\%) & Mean zeros (\%)\\
\midrule
Exact streaming & 25.20 & 69.06 & 30.89 & 18.52 \\
MRT-SC ($q=40$) & 19.60 & 67.92 & 33.20 & 11.21 \\
MRT-SC ($q=240$) & 13.60 & 66.42 & 20.70 & 14.19 \\
\bottomrule
\end{tabular}
\end{table}
The final exact-zero coefficient fractions for the three retuned paths
are $25.2\%$, $19.6\%$ and $13.6\%$. The reconstructed tensors are
therefore appreciably sparser than in the initial protocol, which had
only $0.2\%$ exact zeros for MRT-SC. This contrast reflects joint
retuning and changed initialization, not an isolated causal effect of
the factor penalty. True support recovery cannot be evaluated on the
financial data.
For the final small-probe fit, the within-region share is 44.26\% and the off-diagonal share is 55.74\%. The largest region pair is within Asia Pacific excluding Japan (27.59\%); lag 1 has the largest lag share (68.49\%). These are fitted coefficient-energy summaries and not causal effects.
\begin{figure}[tbp]
\centering
\includegraphics[width=\linewidth]{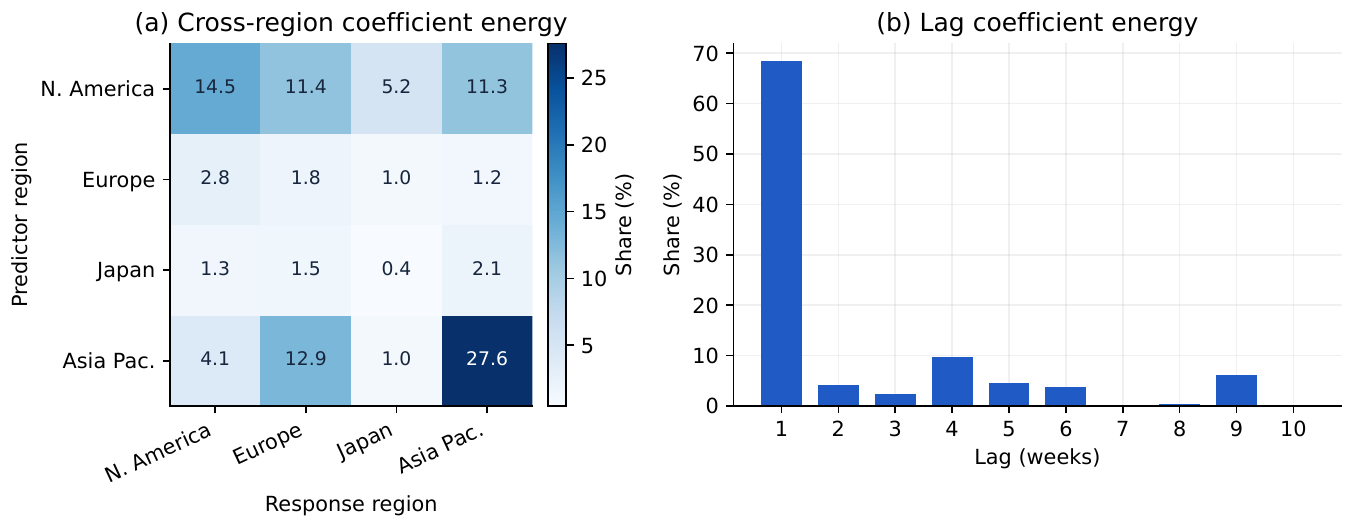}
\caption{Final MRT-SC ($q=40$) reconstructed coefficient structure: squared-norm shares by predictor and response region (left) and by lag (right). Values describe fitted associations, not causal effects.}
\label{fig:emp_structure}
\end{figure}

Overall, the results demonstrate the statistical–computational benefits of the proposed MRT-SC method in international portfolio risk forecasting. Under the matched rank, regularization and numerical budget, MRT-SC with \(q=40\) incurs only a 0.44\% increase in out-of-sample RMSE relative to exact-Gram renewable estimation, while reducing cumulative computational time and historical storage by 84.51\% and 86.96\%, respectively. With a larger probe dimension of \(q=240\), MRT-SC achieves a slightly lower RMSE while retaining substantial computational and storage savings. These findings illustrate that modewise compression combined with subspace correction can substantially reduce the computational burden of renewable tensor regression without materially sacrificing predictive accuracy in the present application.

\clearpage
\appendix

\section{Proofs for the modewise summaries and subspace correction}
\label{app:summary}

\paragraph{Proof of Proposition~\ref{prop:mode_population}.}
For $a,a'\in\{1,\ldots,K_l\}$ and complementary multi-index $i_{-l}$,
\[
 [\mathcal P_l(\bm G_b)]_{a,a'}
 =\frac1{N_b}\sum_{i\le N_b}\sum_{i_{-l}}
    \cX_i[a,i_{-l}]\cX_i[a',i_{-l}]
 =[\bm A_{l,b}]_{a,a'}.
\]
Thus $\bm A_{l,b}\succeq0$ and $\tr(\bm A_{l,b})=s_b$.
For $s_b=0$, $\bm G_b=\bm K_b=\bm0$. Otherwise,
\[
 \mathcal P_l(\bm K_b)=s_b^{1-L}\bm A_{l,b}
               \prod_{e\ne l}\tr(\bm A_{e,b})=\bm A_{l,b},\qquad
 \tr(\bm K_b)=s_b^{1-L}s_b^L=s_b.
\]
To prove uniqueness, suppose $\bm H=\bigotimes_{l=L}^{1}\bm H_l$,
$\bm H_l\succeq0$, has the same partial traces. If $s_b=0$,
$\tr(\bm H)=0$ implies $\bm H=\bm0$. If $s_b>0$, write
$h_l=\tr(\bm H_l)>0$. Then $\prod_lh_l=s_b$ and
\[
 \bm A_{l,b}=\mathcal P_l(\bm H)=\frac{s_b}{h_l}\bm H_l
 \quad\Longrightarrow\quad
 \bm H=\left(\prod_l\frac{h_l}{s_b}\right)
            \bigotimes_{l=L}^{1}\bm A_{l,b}=\bm K_b.
\]
This establishes \eqref{eq:mode_preservation} and uniqueness of the
product, not of its individual factors.

The law of large numbers gives
$\bm A_{l,b}\xrightarrow{\ p \ }\bm A_l^0$ and $s_b\xrightarrow{\ p \ } s_0>0$.
The map
\[
 \mathcal K_{\rm mom}(\bm A_1,\ldots,\bm A_L,s)
 =s^{1-L}\bigotimes_{l=L}^{1}\bm A_l
\]
is continuous for $s>0$, yielding \eqref{eq:mode_population_limit}.
For separable $\bm\Sigma_x$, partial tracing gives
\[
 \bm A_l^0=\bm\Sigma_l\prod_{e\ne l}\tr(\bm\Sigma_e),\qquad
 s_0=\prod_{e=1}^L\tr(\bm\Sigma_e),
\]
so $\bm K_*=\bm\Sigma_x$ by substitution (or uniqueness).
Finally,
\[
 \|\bm X_{i(l)}\bm X_{i(l)}^\top\|_F\le\|\bm x_i\|_2^2,
\]
and finite fourth moments yield
\[
 \sum_l\|\bm A_{l,b}-\bm A_l^0\|_F+|s_b-s_0|
 =O_p(N_b^{-1/2}).
\]
The map $\mathcal K_{\rm mom}$ is continuously differentiable near the population
arguments; its derivative is locally bounded because $s_0>0$ and the
mode dimensions are fixed. Hence
$\|\bm K_b-\bm K_*\|_{\op}=O_p(N_b^{-1/2})$.
\hfill$\square$

\paragraph{Proof of Lemma~\ref{lem:mode_information_loss}.}
Since $\bm D^2=\bm I_2$ and $\tr(\bm D)=0$,
$\bm D\otimes\bm D$ has eigenvalues $\pm1$, and
\[
 \bm G_\pm\succ0,\qquad
 \mathcal P_1(\bm G_\pm)=\mathcal P_2(\bm G_\pm)=2\bm I_2,
 \qquad \tr(\bm G_\pm)=4.
\]
Both are realized by a four-observation design matrix
$\bm X_\pm=2\bm G_\pm^{1/2}$, whose empirical Gram is
$\bm X_\pm^\top\bm X_\pm/4=\bm G_\pm$.
Any deterministic moment reconstruction is therefore the same for
both designs. The triangle inequality gives
\[
 2\epsilon=\|\bm G_+-\bm G_-\|_{\op}
 \le\|\bm G_+-\widehat{\bm G}\|_{\op}
      +\|\widehat{\bm G}-\bm G_-\|_{\op},
\]
which proves the lower bound. For instance, the quadratic forms
at the first coordinate vector differ by $2\epsilon$.
\hfill$\square$

\paragraph{Proof of Theorem~\ref{thm:summary_geometry}.}
First prove the mode-support relation. Let $\bm\Pi_{l,b}$ be the orthogonal
projector onto $\operatorname{range}(\bm A_{l,b})$. For
$\bm u\in\ker(\bm A_{l,b})$,
\[
 0=\bm u^\top\bm A_{l,b}\bm u
   =\frac1{N_b}\sum_{i\le N_b}\|\bm X_{i(l)}^\top\bm u\|_2^2
 \quad\Longrightarrow\quad
 \bm\Pi_{l,b}\bm X_{i(l)}=\bm X_{i(l)}\quad\text{for all }i.
\]
By successive mode products,
\[
 \bm x_i=(\bm\Pi_{L,b}\otimes\cdots\otimes\bm\Pi_{1,b})\bm x_i.
\]
When $s_b>0$, the product projector has range
$\operatorname{range}(\bm K_b)$; for $s_b=0$ all predictors vanish.
In either case,
\begin{equation}
 \operatorname{range}(\bm G_b)=\operatorname{span}\{\bm x_i:i\le N_b\}
     \subseteq\operatorname{range}(\bm K_b).
\label{eq:appendix_mode_support}
\end{equation}

Suppress $b$ and write $\bm G,\bm K,\bm S$ for the three operators.
For arbitrary $\bm H\succeq0$, let
$\bm Z_H=\bm H^{1/2}\bm W$ and
$\bm P_H=\bm Z_H(\bm Z_H^\top\bm Z_H)^\dagger\bm Z_H^\top$,
the orthogonal projector onto $\operatorname{range}(\bm Z_H)$. Then
\begin{equation}
 \mathcal N_W(\bm H)=\bm H^{1/2}\bm P_H\bm H^{1/2},\qquad
 \mathcal R_W(\bm H)=\bm H^{1/2}(\bm I_p-\bm P_H)\bm H^{1/2}.
\label{eq:appendix_projector_residual}
\end{equation}
In particular,
\[
 0\preceq\mathcal N_W(\bm H),\mathcal R_W(\bm H)\preceq\bm H,
 \qquad
 \mathcal N_W(\bm H)\bm W=\bm H\bm W,\quad
 \mathcal R_W(\bm H)\bm W=\bm0.
\]
It follows that $\bm S\succeq0$, $\bm S\bm W=\bm G\bm W$, and,
using \eqref{eq:appendix_mode_support},
\[
 \operatorname{range}(\bm S)\subseteq\operatorname{range}(\bm K).
\]
Moreover, the identity
$\ker(\bm W^\top\bm H\bm W)=\ker(\bm H\bm W)$ follows from
$\bm a^\top\bm W^\top\bm H\bm W\bm a=\|\bm Z_H\bm a\|_2^2$.
The projector form gives
\begin{equation}
\begin{aligned}
 \ker\mathcal R_W(\bm H)&=\ker(\bm H)+\operatorname{range}(\bm W),\\
 \ker\mathcal N_W(\bm H)&=\ker(\bm W^\top\bm H).
\end{aligned}
\label{eq:appendix_residual_kernels}
\end{equation}
Indeed, the first kernel consists of $\bm v$ such that
$\bm H^{1/2}\bm v=\bm H^{1/2}\bm W\bm a$ for some $\bm a$;
the second consists of $\bm v$ such that
$\bm H^{1/2}\bm v\perp\operatorname{range}(\bm Z_H)$.

As both summands of $\bm S$ are positive semidefinite,
$\ker(\bm S)=\ker\mathcal R_W(\bm K)\cap\ker\mathcal N_W(\bm G)$.
Using $\ker(\bm K)\subseteq\ker(\bm G)$, this becomes
\begin{align*}
 \ker(\bm S)
 &=\{\bm r+\bm W\bm a:\bm r\in\ker(\bm K),\
               \bm W^\top\bm G(\bm r+\bm W\bm a)=\bm0\}\\
 &=\ker(\bm K)+\bm W\ker(\bm B)
 \subseteq\ker(\bm G),
 \qquad \bm B=\bm W^\top\bm G\bm W.
\end{align*}
Taking orthogonal complements proves the remaining range inclusion.
Let $\bm A=\bm W^\top\bm K\bm W$. Since $\bm W$ is injective,
$\ker(\bm A)\subseteq\ker(\bm B)$ and
\[
 \ker(\bm K)\cap\bm W\ker(\bm B)=\bm W\ker(\bm A).
\]
The dimension formula yields
\begin{align*}
 \dim\ker(\bm S)
 &=(p-\operatorname{rank}\bm K)+(q-\operatorname{rank}\bm B)
     -(q-\operatorname{rank}\bm A)\\
 &=p-\operatorname{rank}\bm K+\operatorname{rank}\bm A
                      -\operatorname{rank}\bm B.
\end{align*}
This gives \eqref{eq:completion_kernel_rank}. Every column of
$\bm M_b=N_b^{-1}\sum_i\bm x_i\bm y_i^\top$ lies in
$\operatorname{range}(\bm G_b)$. If $\bm K\succ0$, then
$\ker(\bm S)=\bm W\ker(\bm B)$, proving the positive-definiteness criterion.
If $\bm K=\bm G$, the two terms sum to $\bm G$; if $q=p$,
$\bm S\bm W=\bm G\bm W$ and invertibility of $\bm W$ imply
$\bm S=\bm G$.
\hfill$\square$

\paragraph{Variational and generalized Schur-complement identities.}
By orthogonal projection in Euclidean space,
\begin{align*}
 \min_{\bm a}(\bm v-\bm W\bm a)^\top\bm H(\bm v-\bm W\bm a)
 &=\min_{\bm a}\|\bm H^{1/2}\bm v-\bm Z_H\bm a\|_2^2
 =\|(\bm I_p-\bm P_H)\bm H^{1/2}\bm v\|_2^2
 =\bm v^\top\mathcal R_W(\bm H)\bm v.
\end{align*}
One minimizer is $\bm a=(\bm W^\top\bm H\bm W)^\dagger\bm W^\top\bm H\bm v$;
this establishes \eqref{eq:residual_variational} without an inverse
or full-rank assumption. In the orthogonal basis $\bm O$,
\[
 \bm O^\top\mathcal N_W(\bm H)\bm O
 =\begin{pmatrix}\bm H_{11}\\\bm H_{21}\end{pmatrix}
      \bm H_{11}^\dagger
      \begin{pmatrix}\bm H_{11}&\bm H_{12}\end{pmatrix}.
\]
If $\bm H_{11}\bm a=\bm0$, positive semidefiniteness implies
$\bm H\bm W\bm a=\bm0$, and hence $\bm H_{21}\bm a=\bm0$.
Hence
\[
 \bm H_{21}\bm H_{11}^\dagger\bm H_{11}=\bm H_{21},\qquad
 \bm H_{11}\bm H_{11}^\dagger\bm H_{12}=\bm H_{12}.
\]
Consequently,
\[
 \bm O^\top\mathcal R_W(\bm H)\bm O
 =\begin{pmatrix}\bm0&\bm0\\\bm0&\bm R_H\end{pmatrix},
 \qquad \bm R_H\succeq0.
\]
Adding $\mathcal R_W(\bm K_b)$ and $\mathcal N_W(\bm G_b)$ proves
\eqref{eq:completion_schur}. Subtraction of $\bm G_b$ gives
\eqref{eq:residual_distortion}; orthogonal conjugation preserves
operator norm.
\hfill$\square$

\paragraph{Proof of Proposition~\ref{prop:mode_operator}.}
For $s_b>0$, $\bm K_b=s_b\bigotimes_{l=L}^{1}\bm B_{l,b}$, so
\[
 \bm W^\top\bm K_b\bm W
 =s_b\bigotimes_{l=L}^{1}(\bm W_l^\top\bm B_{l,b}\bm W_l).
\]
For arbitrary finite matrices, the SVD gives
$(\bm H_1\otimes\bm H_2)^\dagger=\bm H_1^\dagger\otimes\bm H_2^\dagger$.
Applying the identity repeatedly and using the mixed-product rule,
\begin{align*}
 \mathcal N_W(\bm K_b)
 &=s_b\bigotimes_{l=L}^{1}
 \{\bm B_{l,b}\bm W_l(\bm W_l^\top\bm B_{l,b}\bm W_l)^\dagger
                  \bm W_l^\top\bm B_{l,b}\}
 =s_b\bigotimes_{l=L}^{1}\bm C_{l,b}.
\end{align*}
Equation~\eqref{eq:matrix_free} follows from the definition of $\bm S_b$.
The mode-product action follows entrywise under the declared
vectorization order. For $s_b=0$, the separately defined zero operator
requires no normalization. No full-rank condition is used.
\hfill$\square$

\paragraph{Proof of Proposition~\ref{prop:summary_loss}.}
By Theorem~\ref{thm:summary_geometry}, $\bm E_b\bm W=\bm0$ and
$\bm W^\top\bm E_b=\bm0$. Therefore
$\bm E_b=\bm Q_W\bm E_b\bm Q_W$, and
\begin{align*}
 \widetilde\ell_b(\bm C)-\ell_b(\bm C)
 &=\tfrac12\tr(\bm C^\top\bm E_b\bm C)
 =\tfrac12\tr\{(\bm Q_W\bm C)^\top\bm E_b(\bm Q_W\bm C)\},\\
 \nabla\widetilde\ell_b(\bm C)-\nabla\ell_b(\bm C)
 &=\bm E_b\bm C=\bm E_b\bm Q_W\bm C.
\end{align*}
For $\bm D=\bm Q_W\bm C$,
$|\tr(\bm D^\top\bm E_b\bm D)|\le\delta_b\|\bm D\|_F^2$ and
$\|\bm E_b\bm D\|_F\le\delta_b\|\bm D\|_F$, yielding
\eqref{eq:loss_distortion}. The projected-score identity and exactness on
$\bm C=\bm W\bm B$ follow immediately.

For the CP form, set $\bm u_r=\bm p_{Lr}\otimes\cdots\otimes\bm p_{1r}$
and $\bm v_r=\bm q_{Mr}\otimes\cdots\otimes\bm q_{1r}$. Then
\[
 \bm C=\sum_{r=1}^R\bm u_r\bm v_r^\top,\qquad
 \eta_W(\bm C)\le\sum_{r=1}^R\|\bm Q_W\bm u_r\|_2\|\bm v_r\|_2.
\]
Since $\bm Q_W$ is an orthogonal projector,
\begin{align*}
 \|\bm Q_W\bm u_r\|_2^2
 &=\|\bm u_r\|_2^2-\|\bm W^\top\bm u_r\|_2^2
 =\prod_l\|\bm p_{lr}\|_2^2-\prod_l\|\bm W_l^\top\bm p_{lr}\|_2^2,
 \qquad \|\bm v_r\|_2=\prod_m\|\bm q_{mr}\|_2.
\end{align*}
Substitution proves \eqref{eq:cp_leakage}. In columnwise vectorization,
the derivative of $\operatorname{vec}(\bm E_b\bm C)$ is
$\bm I_J\otimes\bm E_b$, which gives the Hessian assertion.
\hfill$\square$

\paragraph{Proof of Lemma~\ref{lem:completion_stability}.}
Suppress $b$. For $\bm H\succeq0$ define the oblique projector
\[
 \bm L_H=\bm I_p-\bm H\bm W(\bm W^\top\bm H\bm W)^\dagger\bm W^\top.
\]
The kernel identity above implies
$\bm L_H\bm H\bm W=\bm0$ and $\bm W^\top\bm H\bm L_H^\top=\bm0$.
Also $\bm L_H\bm H=\bm H\bm L_H^\top=\mathcal R_W(\bm H)$.
Hence
\begin{align*}
 \bm L_G\bm K\bm L_K^\top
 &=\bm K\bm L_K^\top=\mathcal R_W(\bm K),\\
 \bm L_G\bm G\bm L_K^\top
 &=\bm L_G\bm G=\mathcal R_W(\bm G),\\
 \bm L_G(\bm K-\bm G)\bm L_K^\top
 &=\mathcal R_W(\bm K)-\mathcal R_W(\bm G)=\bm S-\bm G.
\end{align*}
This is \eqref{eq:completion_error}, valid also for singular projected
cores. Submultiplicativity and $\|\bm W\|_{\op}=1$ yield
\begin{align*}
 \|\bm S-\bm G\|_{\op}
 &\le\|\bm L_G\|_{\op}\|\bm K-\bm G\|_{\op}\|\bm L_K\|_{\op}\\
 &\le(1+\|\bm G\bm W\bm B^\dagger\|_{\op})
      (1+\|\bm K\bm W\bm A^\dagger\|_{\op})\|\bm K-\bm G\|_{\op}.
\end{align*}
For example, if $\|\bm G\|_{\op},\|\bm K\|_{\op}\le M$ and
$\|\bm A^\dagger\|_{\op},\|\bm B^\dagger\|_{\op}\le\kappa$,
then the multiplicative factor is at most $(1+M\kappa)^2$.
No bound of this form with fixed $\kappa$ follows from boundedness of
$\bm G,\bm K$ alone.
\hfill$\square$

\paragraph{Renewal, storage, and change of probe space.}
The arrays in $\mathcal S_b$ are additive. Associativity and commutativity imply
\eqref{eq:summary_merge}; the normalized moments, $\bm K_b$ and
$\bm S_b$, are deterministic functions of $\mathcal S_b$ and $\bm W$.
For the dense counts, the mode arrays, action summary, cross-moment,
projected core and mode bases respectively require
\[
 \sum_l K_l^2,\quad pq,\quad pJ,\quad q^2,\quad \sum_lK_lq_l
\]
entries. Cached mode operators have the same order as the mode arrays.
For one matrix-free action, the two Kronecker products cost
$O(p\sum_lK_l)$ via mode products (each mode requires
$O(K_l^2p/K_l)=O(pK_l)$); the two multiplications by $\bm V_b$ and
one by the prepared core inverse cost $O(pq+q^2)$.
Per observation, mode-Gram formation costs $O(p\sum_lK_l)$,
forming $\bm W^\top\bm x_i$ by mode contractions costs at most
$O(p\sum_lK_l)$, and the two outer-product summaries cost
$O(pq+pJ)$. This establishes \eqref{eq:storage} and
\eqref{eq:renewal_cost}, apart from core preparation as stated.
The optional two probe arrays and their rank-one action updates
add $2pr_v$ entries and $O(n_bpr_v)$ operations.

For $\bm W'=\bm W\bm T$, the action identity is immediate.
To show nonrecoverability in general from the basic state,
consider $p=4$ with two modes of dimension two, first index fastest,
and $\bm W=\bm e_1^{[4]}$ (a product probe).
Using the canonical vectors in $\R^4$, set
\[
 \bm H=\bm e_2^{[4]}(\bm e_3^{[4]})^\top+\bm e_3^{[4]}(\bm e_2^{[4]})^\top,
 \qquad \bm G_\pm=\bm I_4\pm\epsilon\bm H,\qquad 0<\epsilon<1.
\]
The two nonzero entries of $\bm H$ connect indices differing in both
modes, so $\mathcal P_l(\bm H)=\bm0$ for $l=1,2$; also
$\bm H\bm W=\bm0$ and $\tr(\bm H)=0$. Thus
\[
 \bm G_\pm\succ0,\quad \mathcal P_l(\bm G_+)=\mathcal P_l(\bm G_-),
 \quad \bm G_+\bm W=\bm G_-\bm W.
\]
Both Grams can be realized with eight observations by taking the rows
of $2\bm G_\pm^{1/2}$ and their negatives, and setting all responses to
zero. The resulting first moments also agree. The complete basic
states (even augmented for centering) coincide, but for the new product
probe $\bm W'=\bm e_2^{[4]}$,
\[
 \bm G_+\bm W'-\bm G_-\bm W'=2\epsilon\bm e_3^{[4]}\ne\bm0.
\]
Therefore no reconstruction rule from the basic retained state can
recover every new probe action. Additional retained probes may enlarge
the recoverable span; the counterexample does not exclude such information.
\hfill$\square$

\paragraph{Exact intercept profiling.}
For $\bm r_i(\bm C)=\bm y_i-\bm C^\top\bm x_i$,
$\overline{\bm r}(\bm C)=\overline{\bm y}-\bm C^\top\overline{\bm x}$,
\begin{align*}
 \frac1{2N_b}\sum_{i\le N_b}\|\bm r_i(\bm C)-\bm\alpha\|_2^2
 &=\frac1{2N_b}\sum_{i\le N_b}
       \|\bm r_i(\bm C)-\overline{\bm r}(\bm C)\|_2^2
       +\tfrac12\|\bm\alpha-\overline{\bm r}(\bm C)\|_2^2.
\end{align*}
This gives the profiled intercept and the exact centered empirical loss.
The centered Gram and cross-moment satisfy
\begin{align*}
 \bm G_b^c&=\frac1{N_b}\sum_i(\bm x_i-\overline{\bm x})
                         (\bm x_i-\overline{\bm x})^\top
           =\bm G_b-\overline{\bm x}\,\overline{\bm x}^\top,\\
 \bm M_b^c&=\frac1{N_b}\sum_i(\bm x_i-\overline{\bm x})
                         (\bm y_i-\overline{\bm y})^\top
           =\bm M_b-\overline{\bm x}\,\overline{\bm y}^\top.
\end{align*}
Taking partial traces, the full trace and actions gives
\begin{align*}
 \mathcal P_l(\bm G_b^c)&=\bm A_{l,b}-\overline{\bm X}_{(l)}
                                    \overline{\bm X}_{(l)}^\top,\\
 \tr(\bm G_b^c)&=s_b-\|\overline{\bm x}\|_2^2,\\
 \bm G_b^c\bm W&=\bm V_b-\overline{\bm x}(\overline{\bm x}^\top\bm W),\\
 \bm G_b^c\bm Z&=\bm U_b-\overline{\bm x}(\overline{\bm x}^\top\bm Z).
\end{align*}
Also $\sum_i\|\bm y_i-\overline{\bm y}\|_2^2
=s_{yy,b}-N_b\|\overline{\bm y}\|_2^2$.
These establish \eqref{eq:centered_mode_summaries} as exact identities.
The preceding finite-sample results therefore apply to the centered
arrays; their proofs are deterministic and require no independence.
Because only additive first moments were introduced, partition
invariance is preserved. The centered surrogate still approximates
only the Gram term of the exact profiled loss.
\hfill$\square$


\section{Proofs for the induced penalty, existence, and optimization}
\label{app:optimization}

\begin{proof}[Proof of Proposition~\ref{prop:profile_geometry}]
All factor dimensions and the column bound $R\ge1$ are fixed.
For a representation $\Theta=(\bm F_1,\ldots,\bm F_D)$, let
$a_{dr}=\|\bm F_d[:,r]\|_1$ and
$p_r=\prod_{d=1}^D a_{dr}$.
The triangle inequality and the entrywise $\ell_1$ norm of an
outer product give
\[
 \|\bm C(\Theta)\|_1\le\sum_{r=1}^R p_r.
\]
The arithmetic--geometric mean inequality, followed by
$(\sum_r t_r)^D\ge\sum_r t_r^D$ for $t_r\ge0$, yields
\[
 \pen(\Theta)=\sum_{r,d}a_{dr}
 \ge D\sum_r p_r^{1/D}
 \ge D\left(\sum_r p_r\right)^{1/D}
 \ge D\|\bm C(\Theta)\|_1^{1/D}.
\]
Taking the infimum over all representations proves
\begin{equation}
 \rho_R(\bm C)\ge D\|\bm C\|_1^{1/D}.
 \label{eq:profile_coercivity_proof}
\end{equation}
The convention $\rho_R(\bm C)=+\infty$ outside $\mathcal C_R$
makes this inequality valid on the entire coefficient space.

If $\bm C\in\mathcal C_R$, choose one representation with finite
penalty and a sequence of representations approaching the infimum.
Their penalties, and hence all their entries, are bounded.
A subsequence converges in the finite-dimensional factor space.
Continuity of the CP reconstruction preserves the equality
$\bm C(\Theta)=\bm C$ at the limit; continuity of $\pen$
then shows that the infimum is attained.
In particular, for every $t\ge0$,
\begin{equation}
 \{\bm C:\rho_R(\bm C)\le t\}
 =\{\bm C(\Theta):\pen(\Theta)\le t\}.
 \label{eq:profile_sublevel_image_proof}
\end{equation}
The factor set on the right is compact and its continuous image
is compact. Thus $\rho_R$ is lower semicontinuous and has compact
sublevel sets, even when $\mathcal C_R$ itself is not closed.
For example, if $\bm C_j\in\mathcal C_R$ tends to a coefficient
outside $\mathcal C_R$, its induced penalties must tend to infinity;
otherwise \eqref{eq:profile_sublevel_image_proof} supplies a
contradictory convergent subsequence in a fixed compact sublevel.
Also $\rho_R(\bm0)=0$, and
\eqref{eq:profile_coercivity_proof} implies coercivity in the
coefficient norm.

For a nonzero rank-one coefficient, choose a one-column
representation and append zero columns if $R>1$.
If the column norms are $a_1,\ldots,a_D>0$, put
$g=(\prod_d a_d)^{1/D}$ and replace its $d$th factor by
$(g/a_d)$ times that factor. The product of these scaling
constants is one, so the coefficient is unchanged.
The new penalty is
$Dg=D\|\bm C\|_1^{1/D}$, proving equality in
\eqref{eq:profile_coercivity_proof} for rank one.

The same argument applies separately to every nonzero CP
component. Among positive rescalings with product one,
\[
 \min_{\substack{t_1,\ldots,t_D>0\\\prod_dt_d=1}}
       \sum_{d=1}^D t_d a_{dr}
 =D\left(\prod_{d=1}^D a_{dr}\right)^{1/D},
\]
and equality requires all rescaled column norms to be equal.
Consequently every representation attaining $\rho_R$ has
balanced $\ell_1$ norms within each nonzero component.
A zero component can have all its columns set to zero without
changing the coefficient, so in a penalty-minimizing
representation all factors of such a component are zero.
These statements characterize minimizing representations;
they do not authorize an arbitrary normalization of a proximal
iterate.
\end{proof}

\begin{proof}[Proof of Proposition~\ref{prop:component_penalty_geometry}]
For any CP representation of $\bm C$, normalize each nonzero
component by dividing its factor vectors by their $\ell_1$ norms.
This yields $\bm C=\sum_{r=1}^R\omega_r\bm A_r$, with
$\omega_r=\prod_d\|\bm f_{dr}\|_1$ and $\bm A_r\in\mathcal A$.
A zero component can be assigned any atom with magnitude zero.
The arithmetic--geometric mean inequality implies
\[
 \pen(\Theta)\ge D\sum_{r=1}^R\omega_r^{1/D}.
\]
Conversely, for any feasible atom decomposition in
\eqref{eq:component_penalty_representation}, write the factors of
$\bm A_r$ as $\bm u_{dr}$ and set
$\bm f_{dr}=\omega_r^{1/D}\bm u_{dr}$. These factors reconstruct
$\bm C$ and attain the penalty $D\sum_r\omega_r^{1/D}$.
The two inequalities establish \eqref{eq:component_penalty_representation},
with attainment inherited from Proposition~\ref{prop:profile_geometry}.

For $a\ne0$, multiplication of all component magnitudes by $|a|$,
with a sign change in one mode when $a<0$, gives
$\rho_R(a\bm C)\le|a|^{1/D}\rho_R(\bm C)$. Applying the same
inequality with multiplier $1/a$ gives the reverse inequality.
The case $a=0$ follows from $\rho_R(\bm0)=0$. Monotonicity in $R$
follows by padding a minimizing representation with zero columns.
Concatenating minimizing representations of $\bm C_1$ and $\bm C_2$
gives a feasible representation with rank budget $R_1+R_2$ and
proves \eqref{eq:penalty_rank_subadditivity}.

For an optimal atom decomposition, put $s=1/D\in(0,1)$.
Then
\[
 \sum_{r=1}^R\omega_r^s
 \ge\left(\sum_{r=1}^R\omega_r\right)^s
 \ge\left\|\sum_{r=1}^R\omega_r\bm A_r\right\|_1^s.
\]
The first inequality is strict whenever at least two magnitudes are
positive. Consequently equality in \eqref{eq:penalty_lower} requires
at most one nonzero component, and the converse is already proved
in Proposition~\ref{prop:profile_geometry}. Finally, for any
nonzero $\bm C\in\mathcal C_R$ and $t\in(0,1)$, homogeneity yields
$\rho_R(t\bm C)=t^{1/D}\rho_R(\bm C)>t\rho_R(\bm C)+(1-t)\rho_R(\bm0)$,
contradicting convexity.
\end{proof}


\begin{proof}[Proof of Proposition~\ref{prop:structured_existence}]
Suppress $b$ and write $\Gamma=\widetilde{\bm\Gamma}_b$,
$\bm M=\bm M_b$, $c=s_{yy,b}/(2N_b)$ and $\lambda_j=\lambda_{j,b}$.
Since $\bm M_b=N_b^{-1}\bm X_{1:b}^\top\bm Y_{1:b}$ and
$\operatorname{range}(\bm X_{1:b}^\top)=\operatorname{range}(\bm G_b)$,
Theorem~\ref{thm:summary_geometry} yields
\[
 \operatorname{range}(\bm M)\subseteq\operatorname{range}(\bm G_b)
 \subseteq\operatorname{range}(\bm S_b)\subseteq\operatorname{range}(\Gamma).
\]
Here the range of a rectangular matrix denotes its column space.
Consequently, $\Gamma\Gamma^\dagger\bm M=\bm M$ and
\begin{align}
 h_b(\bm C)
 &=c-\langle\bm M,\bm C\rangle_F+\tfrac12\tr(\bm C^\top\Gamma\bm C)\notag\\
 &=c-\tfrac12\tr(\bm M^\top\Gamma^\dagger\bm M)
    +\tfrac12\|\Gamma^{1/2}(\bm C-\Gamma^\dagger\bm M)\|_F^2.
 \label{eq:structured_square_completion_proof}
\end{align}
This proves \eqref{eq:structured_square_completion} without assuming
$\Gamma\succ0$ or $\widetilde\ell_b\ge0$. In particular,
\begin{equation}
 \widetilde F_b(\Theta)\ge\underline f_b+\lambda_{1,b}\pen(\Theta).
 \label{eq:structured_factor_coercivity_proof}
\end{equation}
Since $\pen(\Theta)=\|\bm\theta\|_1$, for any nonempty sublevel,
\[
 \{\Theta:\widetilde F_b(\Theta)\le a\}
 \subseteq\left\{\Theta:\|\bm\theta\|_1\le(a-\underline f_b)/\lambda_1\right\}.
\]
Continuity gives compact sublevels, and the nonempty zero-tuple sublevel
contains a global minimizer. In particular, all global minimizers lie in
$\{\bm\theta:\|\bm\theta\|_1\le R_b^0\}$, where
$R_b^0=(\widetilde F_b(\bm0)-\underline f_b)/\lambda_1$.
For measurability, the summaries and Moore--Penrose inverse are Borel
functions of the data. Minimizing over $\bm\theta=R_b^0\bm u$,
$\|\bm u\|_1\le1$, reduces the problem to a data-measurable,
parameter-continuous criterion on a fixed compact set. The measurable
maximum theorem gives a measurable minimizing selection, including
$R_b^0=0$.

By Proposition~\ref{prop:profile_geometry}, for each $\bm C\in\mathcal C_R$,
\[
 \min_{\Theta:\bm C(\Theta)=\bm C}\widetilde F_b(\Theta)
 =h_b(\bm C)+\lambda_1\rho_R(\bm C)=\widetilde Q_b(\bm C).
\]
Thus the two minimum values coincide, every coefficient minimizer has
a minimizing factor representation, and every factor minimizer attains
$\rho_R$ at its reconstruction. For any $\Theta$,
\begin{align*}
 \widetilde F_b(\Theta)-m_b
 &=\widetilde Q_b\{\bm C(\Theta)\}-m_b
 +\lambda_1[\pen(\Theta)-\rho_R\{\bm C(\Theta)\}],
\end{align*}
where both terms are nonnegative. This proves
\eqref{eq:profile_gap_decomposition}. Together with
\eqref{eq:structured_factor_coercivity_proof}, it gives
\begin{equation}
\begin{aligned}
 0\le\widetilde Q_b\{\bm C(\widehat\Theta_b)\}-m_b
 &\le\widetilde F_b(\widehat\Theta_b)-m_b
 \le\widetilde F_b(\widehat\Theta_b)-\underline f_b,
\end{aligned}
 \label{eq:conservative_gap_certificate_proof}
\end{equation}
which is \eqref{eq:certified_value_gap}.

For the same accumulated observations, all retained summary numerators
are partition-invariant sums. With fixed coordinates, $\bm W$, rank and
penalties, $\bm M_b$, $\bm S_b$, $s_{yy,b}$ and $N_b$ are identical, hence
so are $\widetilde F_b$, its minimum value and its argmin set.
This proves the renewal assertion.
\end{proof}

\begin{proof}[Derivation of the penalty-aware lower bound
\eqref{eq:penalty_aware_lower}]
Use the preceding notation and suppose $g_b=\|\Gamma\|_{\op}>0$.
For $u=\|\Gamma^{1/2}\bm C(\Theta)\|_F$,
\begin{align*}
 \langle\bm M,\bm C(\Theta)\rangle_F
 &=\langle(\Gamma^\dagger)^{1/2}\bm M,
              \Gamma^{1/2}\bm C(\Theta)\rangle_F\le\beta_bu,\\
 \pen(\Theta)&\ge\rho_R\{\bm C(\Theta)\}
 \ge D\|\bm C(\Theta)\|_1^{1/D}
 \ge D(u/\sqrt{g_b})^{1/D}.
\end{align*}
It follows that
\[
 \widetilde F_b(\Theta)\ge c+u^2/2-\beta_bu
                     +\lambda_1D(u/\sqrt{g_b})^{1/D}.
\]
Minimizing over $u\ge0$ yields the upper inequality
$\underline f_b^{\rm pen}\le m_b$, while
$u^2/2-\beta_bu\ge-\beta_b^2/2$ yields
$\underline f_b^{\rm pen}\ge c-\beta_b^2/2=\underline f_b$.
The scalar objective is continuous, coercive and strictly increasing for
$u>\beta_b$, so the minimum is attained on $[0,\beta_b]$.
Equivalently, with $z=u^{1/D}\ge0$ and $A=\lambda_1Dg_b^{-1/(2D)}$,
one minimizes the polynomial $z^{2D}/2-\beta_b z^D+Az$ on
$[0,\beta_b^{1/D}]$. Its endpoints and all real stationary roots in that
interval suffice for the global scalar minimum. A certified lower
numerical bound, not an arbitrary local scalar minimum, is required for
value-gap certification. If $\Gamma=0$, range compatibility gives $\bm M=0$;
then the zero tuple attains $c$.
\end{proof}

\begin{proof}[Conditional quadratics, adjoints and step bounds]
Write $\bm c=\vecop(\bm C(\Theta))=\bm T_d\bm a_d$. Since
\[
 \tr(\bm C^\top\widetilde{\bm\Gamma}_b\bm C)
 =\bm c^\top(\bm I_J\otimes\widetilde{\bm\Gamma}_b)\bm c,
\]
the block-dependent terms are exactly \eqref{eq:block_objective} with
\eqref{eq:block_quadratic}. Positivity follows from
$\widetilde{\bm\Gamma}_b\succeq0$. From \eqref{eq:block_entries},
\begin{align*}
 [\bm T_d^\top\bm T_d]_{k+(r-1)I_d,\,k'+(r'-1)I_d}
 &=\ind\{k=k'\}\prod_{e\ne d}\sum_{i_e=1}^{I_e} F_e[i_e,r]F_e[i_e,r']
 =\ind\{k=k'\}\prod_{e\ne d}[\bm F_e^\top\bm F_e]_{rr'}.
\end{align*}
Thus,
\begin{equation}
 \bm T_d^\top\bm T_d
 =\left(\mathop{\ast}_{e\ne d}\bm F_e^\top\bm F_e\right)
                    \otimes\bm I_{I_d}.
 \label{eq:optimization_block_gram_proof}
\end{equation}
This is \eqref{eq:block_ridge}; multiplying \eqref{eq:block_entries} by
$\vecop(\bm U)$ and summing the row indices gives \eqref{eq:block_adjoint}.
The chain rule gives \eqref{eq:structured_gradient}.

By the PSD residual representation in \eqref{eq:corrected_gram},
\begin{align}
 0\preceq\bm S_b&\preceq\bm K_b+\bm V_b(\bm W^\top\bm V_b)^\dagger\bm V_b^\top,\notag\\
 \|\bm H_{d,b}\|_{\op}
 &\le(\|\bm S_b\|_{\op}+\lambda_{2,b})\|\bm T_d\|_{\op}^2\notag
 \le(\overline s_b+\lambda_{2,b})
            \left\|\mathop{\ast}_{e\ne d}\bm F_e^\top\bm F_e\right\|_{\op}.
 \label{eq:optimization_step_bound_proof}
\end{align}
This proves \eqref{eq:step_bound}. Completing the square in
\eqref{eq:block_prox_majorizer} gives the proximal map of the entrywise
$\ell_1$ penalty and hence \eqref{eq:structured_prox}.
For fixed $t>0$, proximal optimality gives
\[
 \mathcal R_t(\bm\theta)=0\iff
 -\nabla f_b(\bm\theta)=\lambda_{1,b}\partial\|\bm\theta\|_1,
\]
which is \eqref{eq:joint_stationarity}.
\end{proof}

\begin{proof}[Proof of Lemma~\ref{lem:stationary_balance}]
Write $\bm G=\nabla_{\bm C}h_b\{\bm C(\Theta)\}$ and
$\bm f_{dr}=\bm F_d[:,r]$. Stationarity implies
\[
 \nabla_{\bm f_{dr}} f_b+\lambda_{1,b}\bm s_{dr}=0,
 \qquad \bm s_{dr}=\partial\|\bm f_{dr}\|_1.
\]
For any such subgradient,
$\langle\bm s_{dr},\bm f_{dr}\rangle=\|\bm f_{dr}\|_1$.
The $r$th component is linear in $\bm f_{dr}$ when the other factors are
fixed, so
\[
 \langle\nabla_{\bm f_{dr}}f_b,\bm f_{dr}\rangle
 =\langle\bm G,\bm C_r\rangle_F
 =-\lambda_{1,b}\|\bm f_{dr}\|_1.
\]
Hence all norms in a component coincide. A zero component has a zero
factor and therefore all factors zero. Otherwise their common norm is
$a_r>0$ and $\|\bm C_r\|_1=a_r^D$. By duality of entrywise norms,
\[
 \lambda_{1,b}a_r=-\langle\bm G,\bm C_r\rangle_F
 \le\|\bm G\|_{\max}a_r^D.
\]
For $D\ge2$, division by $a_r$ yields
\eqref{eq:stationary_component_lower}. If $\bm G=0$, the identity forces
all factors to vanish.
\end{proof}

\begin{proof}[Proof of Theorem~\ref{thm:optimization}]
Fix $b$ and suppress the batch index. Write
$\mathcal F(\bm\theta)=f(\bm\theta)+g(\bm\theta)$,
$g(\bm\theta)=\lambda_1\|\bm\theta\|_1$ and
$d_k=\|\bm\theta^{k+1}-\bm\theta^k\|_2$.

\emph{Sufficient descent and boundedness.}
At block $d$ of sweep $k$, set
$\bm a=\bm a_d^k$, $\bm a^+=\bm a_d^{k+1}$,
$\Delta=\bm a^+-\bm a$, $\gamma=\gamma_d^k$ and $\bm H=\bm H_d^k$.
The proximal optimality condition is
\[
 \bm0=\nabla_d f(\bm\theta^{k,d-1})+\gamma\Delta+\bm u_d^{k+1},
 \qquad \bm u_d^{k+1}=\lambda_1\partial\|\bm a^+\|_1.
\]
Convexity of the block penalty gives
\begin{align*}
 \lambda_1(\|\bm a\|_1-\|\bm a^+\|_1)
 &\ge -\langle\bm u_d^{k+1},\Delta\rangle
 =\langle\nabla_d f(\bm\theta^{k,d-1}),\Delta\rangle+\gamma\|\Delta\|_2^2.
\end{align*}
The exact block quadratic expansion then implies
\begin{align*}
 \mathcal F(\bm\theta^{k,d-1})-\mathcal F(\bm\theta^{k,d})
 &\ge\gamma\|\Delta\|_2^2-\tfrac12\Delta^\top\bm H\Delta
 \ge(\gamma-\tfrac12\|\bm H\|_{\op})\|\Delta\|_2^2\ge\nu\|\Delta\|_2^2.
\end{align*}
Each block is updated once, so $d_k^2=\sum_d\|\Delta_d^k\|_2^2$.
Summation proves \eqref{eq:descent} and
\begin{equation}
 \sum_{k\ge0}d_k^2\le\frac{\mathcal F(\bm\theta^0)-\underline f_b}{\nu}.
 \label{eq:optimization_square_summability_proof}
\end{equation}
All intermediate iterates lie in the compact set
$\mathcal L_0=\{\bm\theta:\mathcal F(\bm\theta)\le\mathcal F(\bm\theta^0)\}$,
and $\mathcal F(\bm\theta^k)\downarrow F_\infty$.
Let $P_0=(\mathcal F(\bm\theta^0)-\underline f_b)/\lambda_1$.
On $\mathcal L_0$, $\pen(\Theta)\le P_0$; for $D\ge2$,
\begin{align*}
 \left\|\mathop{\ast}_{e\ne d}\bm F_e^\top\bm F_e\right\|_{\op}
 &\le\sum_{r=1}^R\prod_{e\ne d}\|\bm f_{er}\|_2^2
 \le\prod_{e\ne d}\sum_{r=1}^R\|\bm f_{er}\|_2^2
 \le P_0^{2(D-1)}.
\end{align*}
The explicit step rules therefore satisfy
the common upper bound
$\overline\gamma_b=\nu+(\overline s_b+\lambda_{2,b})P_0^{2(D-1)}$.
For $D=1$, the empty Hadamard product is $\bm1_R\bm1_R^\top$ and the
corresponding bound uses $R$ instead of $P_0^{2(D-1)}$.

\emph{Relative error and cluster points.}
As $f$ is polynomial, $\nabla f$ is Lipschitz on
$\operatorname{conv}(\mathcal L_0)$ with a finite constant $L_b$.
The block penalty is separable, so the vector $\bm v^{k+1}$ with blocks
\[
 \bm v_d^{k+1}=\nabla_d f(\bm\theta^{k+1})
 -\nabla_d f(\bm\theta^{k,d-1})-\gamma_d^k\Delta_d^k
\]
belongs to $\partial\mathcal F(\bm\theta^{k+1})$. Since
$\|\bm\theta^{k+1}-\bm\theta^{k,d-1}\|_2^2
 =\sum_{e=d}^D\|\Delta_e^k\|_2^2\le d_k^2$,
\begin{equation}
 \operatorname{dist}(0,\partial\mathcal F(\bm\theta^{k+1}))
 \le\|\bm v^{k+1}\|_2\le(\sqrt D L_b+\overline\gamma_b)d_k=c_bd_k.
 \label{eq:optimization_relative_error_proof}
\end{equation}
By \eqref{eq:optimization_square_summability_proof}, $d_k\to0$. The cluster set
$\Omega$ is nonempty and compact, $\operatorname{dist}(\bm\theta^k,\Omega)\to0$,
and continuity gives $\mathcal F|_\Omega=F_\infty$.
The closed graph of $\nabla f+\partial g$ and \eqref{eq:optimization_relative_error_proof}
imply $0\in\partial\mathcal F(\bm\theta)$ for every $\bm\theta\in\Omega$.

\emph{Finite length via the KL inequality.}
The continuous function $\mathcal F=f+g$ is semialgebraic and hence KL.
The uniform KL property on the compact constant-value set $\Omega$
\citep{bolte2014palm} provides an increasing concave desingularizing
function $\varphi$ with $\varphi(0)=0$ and, for all sufficiently large $k$
with $r_k=\mathcal F(\bm\theta^k)-F_\infty>0$,
\[
 \varphi'(r_k)\operatorname{dist}(0,\partial\mathcal F(\bm\theta^k))\ge1.
\]
If $r_k=0$ at a finite sweep, descent forces all later increments to vanish.
If $d_k=0$, all blocks are stationary at the common tuple and subsequent
updates also leave it fixed. Otherwise, for sufficiently large $k$,
\begin{align*}
 \varphi(r_k)-\varphi(r_{k+1})
 &\ge\varphi'(r_k)(r_k-r_{k+1})
 \ge\frac{\nu d_k^2}{c_bd_{k-1}},\\
 2d_k&\le d_{k-1}+\frac{c_b}{\nu}
                     \{\varphi(r_k)-\varphi(r_{k+1})\}.
\end{align*}
The second inequality uses $2\sqrt{uv}\le u+v$. Summing from $k_0$ to $K$
yields
\[
 \sum_{k=k_0}^K d_k\le d_{k_0-1}+\frac{c_b}{\nu}\varphi(r_{k_0}).
\]
Therefore $\sum_kd_k<\infty$; the sequence is Cauchy and converges to a
single stationary tuple, proving \eqref{eq:finite_length_convergence}.

\emph{Best-iterate stationarity.}
Combining \eqref{eq:optimization_relative_error_proof} and
\eqref{eq:optimization_square_summability_proof} gives
\begin{equation}
\begin{aligned}
 \min_{1\le j\le K}\operatorname{dist}^2(0,\partial\mathcal F(\bm\theta^j))
 &\le\frac{c_b^2}{K}\sum_{k=0}^{K-1}d_k^2
 \le\frac{c_b^2\{\mathcal F(\bm\theta^0)-\underline f_b\}}{\nu K}.
\end{aligned}
 \label{eq:optimization_stationarity_rate_proof}
\end{equation}
For $\bm u=\partial g(\bm\theta)$, proximal optimality gives
$\bm\theta=\operatorname{prox}_{tg}(\bm\theta+t\bm u)$.
By nonexpansiveness of the convex proximal map,
\begin{align*}
 \|\mathcal R_t(\bm\theta)\|_2
 &\le t^{-1}\|t\bm u+t\nabla f(\bm\theta)\|_2
 =\|\bm u+\nabla f(\bm\theta)\|_2.
\end{align*}
Taking the infimum over $\bm u$ proves \eqref{eq:stationarity_rate}.
All constants are batch- and sublevel-specific. For $D\ge2$ the derivative
of the CP reconstruction at the all-zero tuple is zero; thus every
proximal update preserves that tuple. None of these stationary-convergence
claims bounds the global objective gap.
\end{proof}

\section{Proofs for statistical estimation and certification}
\label{app:statistics}

\begin{proof}[Proof of Theorem~\ref{thm:structured_rate}]
The gap decomposition \eqref{eq:profile_gap_decomposition} implies
\[
 0\le\widetilde Q_b(\widehat{\bm C}_b)-m_b
 \le\varepsilon_b-\lambda_{1,b}\zeta_b=\varepsilon_b^{\rm prof},
 \qquad \zeta_b\ge0.
\]
Since $m_b\le\widetilde Q_b(\bm C_0)$, expansion of the quadratic gives
\begin{align*}
 &\widetilde Q_b(\widehat{\bm C}_b)-\widetilde Q_b(\bm C_0)
 =\tfrac12\tr(\bm\Delta_b^\top\widetilde{\bm\Gamma}_b\bm\Delta_b)
 +\langle\widetilde{\bm\Gamma}_b\bm C_0-\bm M_b,\bm\Delta_b\rangle_F
 +\lambda_{1,b}\{\rho_R(\widehat{\bm C}_b)-\rho_0\}.
\end{align*}
By the definitions of $\bm M_b$,
$\widetilde{\bm\Gamma}_b$ and
$\bm A_b^{\rm sc}$, we have
$\bm M_b-\widetilde{\bm\Gamma}_b
\bm C_0=\bm A_b^{\rm sc}$.
This proves \eqref{eq:structured_basic}. For $\widetilde k_b>0$,
nonnegativity of $\rho_R$ and Cauchy--Schwarz yield
\[
 \tfrac12\widetilde k_b d_b^2\le a_b d_b+
                          \lambda_{1,b}\rho_0+\varepsilon_b^{\rm prof}.
\]
Solving this quadratic proves \eqref{eq:structured_global_bound}.
Under Assumption~\ref{ass:penalty}, on $\{d_b\le r_0\}$, use instead
\[
 \tfrac12\widetilde k_b d_b^2\le
                  (a_b+\lambda_{1,b}L_\rho)d_b+\varepsilon_b^{\rm prof},
\]
which proves \eqref{eq:structured_local_bound}.

For the singular case, Theorem~\ref{thm:summary_geometry} implies
$\operatorname{range}(\bm M_b)\subseteq
\operatorname{range}(\widetilde{\bm\Gamma}_b)$. Consequently,
$\bm A_b^{\rm sc}=\bm M_b-\widetilde{\bm\Gamma}_b\bm C_0$ lies
columnwise in that range. Using the spectral square roots of the
positive semidefinite matrices,
\[
 \langle\bm A_b^{\rm sc},\bm\Delta_b\rangle_F
 =\langle(\widetilde{\bm\Gamma}_b^\dagger)^{1/2}\bm A_b^{\rm sc},
          \widetilde{\bm\Gamma}_b^{1/2}\bm\Delta_b\rangle_F
 \le\chi_b v_b.
\]
Therefore $v_b^2/2\le\chi_b v_b+\lambda_{1,b}\rho_0+\varepsilon_b^{\rm prof}$.
The first line of \eqref{eq:structured_prediction} follows by solving
this quadratic. Also,
\begin{align*}
 N_b^{-1}\|\bm X_{1:b}\bm\Delta_b\|_F^2
 &=\tr(\bm\Delta_b^\top\bm G_b\bm\Delta_b)\\
 &=v_b^2-\lambda_{2,b}d_b^2
    -\tr\{(\bm Q_W\bm\Delta_b)^\top\bm E_b(\bm Q_W\bm\Delta_b)\}\\
 &\le v_b^2+\delta_b\eta_W(\bm\Delta_b)^2,
\end{align*}
where \eqref{eq:residual_distortion} was used.

For the stochastic orders, independence and the conditional mean give
\[
 \E\bm T_b^0=\bm0,\qquad
 \E\|\bm T_b^0\|_F^2=N_b^{-1}\E(\|\bm x_i\|_2^2\|\bm e_i\|_2^2),
 \qquad \|\bm T_b^0\|_F=O_p(N_b^{-1/2}).
\]
Hence $a_b\le\|\bm T_b^0\|_F+\xi_b+\lambda_{2,b}\|\bm C_0\|_F
=O_p(N_b^{-1/2}+\gamma_b+\lambda_{2,b})$. For $k>0$, $a,u\ge0$,
\begin{equation}
 B(k,a,u)\le\frac{2a}{k}+\sqrt{\frac{2u}{k}}.
 \label{eq:stat_quadratic_bound}
\end{equation}
Together with $0\le\varepsilon_b^{\rm prof}\le\varepsilon_b$ and
$\widetilde k_b^{-1}=O_p(1)$, this gives the first rate in
\eqref{eq:structured_rates}. Its right-hand side is $o_p(1)$, so
$\Prob(d_b\le r_0)\to1$. Applying \eqref{eq:stat_quadratic_bound}
to \eqref{eq:structured_local_bound} proves the second rate.

To verify the stated examples for Assumption~\ref{ass:penalty}, the
case $\bm C_0=\bm0$ follows from nonnegativity. For nonzero rank-one
$\bm C_0$, put $s_0=\|\bm C_0\|_1$, $s=\|\bm C\|_1$, $a=1/D$.
Proposition~\ref{prop:profile_geometry} gives, for $s<s_0$,
\begin{align*}
 \rho_0-\rho_R(\bm C)
 &\le D(s_0^a-s^a)\le Ds_0^{a-1}(s_0-s)
 \le D\sqrt{pJ}\,s_0^{a-1}\|\bm C-\bm C_0\|_F,
\end{align*}
since $(s/s_0)^a\ge s/s_0$. For $s\ge s_0$ the difference is nonpositive.
\end{proof}

\begin{proof}[Proof of Theorem~\ref{thm:consistency_regimes}]
Fixed dimensions and the fourth predictor moment give
\[
 \|\bm G_b-\bm\Sigma_x\|_{\op}
 +\sum_l\|\bm A_{l,b}-\mathcal P_l(\bm\Sigma_x)\|_{\op}
 +|s_b-\tr(\bm\Sigma_x)|=O_p(N_b^{-1/2}).
\]
For any $\bm H\succ0$, its partial traces are positive definite:
for $\bm v\ne\bm0$ in the $l$th mode, let $\bm L_{l,j}\bm v$ insert
$\bm v$ in the $j$th complementary coordinate fiber in the declared
ordering. Then
\[
 \bm v^\top\mathcal P_l(\bm H)\bm v
 =\sum_{j=1}^{p/K_l}(\bm L_{l,j}\bm v)^\top\bm H(\bm L_{l,j}\bm v)>0.
\]
Thus $\mathcal K(\bm H)\succ0$ and both projected cores in
\eqref{eq:population_completion_map} are positive definite.
The functions of the trace, partial traces, Kronecker products and
core inverses defining $\mathcal S_W$ are continuously differentiable on
the positive definite cone. In a sufficiently small closed ball around
$\bm\Sigma_x$ there is a constant $c_S<\infty$ such that
\begin{equation}
 \|\mathcal S_W(\bm H_1)-\mathcal S_W(\bm H_2)\|_{\op}
                 \le c_S\|\bm H_1-\bm H_2\|_{\op}.
 \label{eq:completion_local_lipschitz_statistics}
\end{equation}
With probability tending to one, $\bm G_b$ belongs to this ball and
$\bm S_b=\mathcal S_W(\bm G_b)$, so
\[
 \|\bm S_b-\bm S_*\|_{\op}=O_p(N_b^{-1/2}),\qquad
 \|\bm E_b-\bm E_*\|_{\op}=O_p(N_b^{-1/2}).
\]
Theorem~\ref{thm:summary_geometry}, applied to the positive definite
population matrices, gives $\bm S_*\succ0$. By Weyl's inequality,
$\widetilde k_b^{-1}=O_p(1)$ for $\lambda_{2,b}\ge0$. Moreover,
\[
 |\xi_b-\|\bm E_*\bm C_0\|_F|
             \le\|\bm E_b-\bm E_*\|_{\op}\|\bm C_0\|_F.
\]
This proves \eqref{eq:population_distortion_rate}.

Under separability, Proposition~\ref{prop:mode_population} gives
\[
 \mathcal K(\bm\Sigma_x)=\bm\Sigma_x
 \quad\Longrightarrow\quad
 \mathcal S_W(\bm\Sigma_x)=\bm\Sigma_x,\qquad
 \delta_b=O_p(N_b^{-1/2}).
\]
Under alignment, $\bm E_b\bm C_0=\bm E_b\bm W\bm B_0=\bm0$ exactly.
More generally, if $\bm E_*\bm C_0=\bm0$, the preceding rate gives
$\xi_b=O_p(N_b^{-1/2})$. Vanishing penalties and $\varepsilon_b=o_p(1)$
then imply consistency directly by \eqref{eq:structured_global_bound}
and \eqref{eq:stat_quadratic_bound}. The claimed root-$N_b$ rate follows
from \eqref{eq:structured_local_bound} under Assumption~\ref{ass:penalty}
and the stated penalty and numerical-gap orders.
\end{proof}

\begin{proof}[Proof of Proposition~\ref{prop:population_target}]
Omit additive constants independent of $\bm C$ and define
\[
 L_*(\bm C)=\tfrac12\tr(\bm C^\top\bm S_*\bm C)
            -\langle\bm\Sigma_x\bm C_0,\bm C\rangle_F,
 \qquad
 L_b^{\rm sm}(\bm C)=\tfrac12\tr(\bm C^\top\widetilde{\bm\Gamma}_b\bm C)
            -\langle\bm M_b,\bm C\rangle_F.
\]
The square completion with $\bm S_*\succ0$ gives
\[
 L_*(\bm C)=\tfrac12\|\bm S_*^{1/2}(\bm C-\bm C_*^{\rm lin})\|_F^2
 -\tfrac12\tr\{(\bm\Sigma_x\bm C_0)^\top\bm S_*^{-1}
                                  (\bm\Sigma_x\bm C_0)\}.
\]
Hence $L_*$ is continuous and coercive; minimizing over the nonempty
closed set $\overline{\mathcal C_R}$ gives a compact nonempty set
$\mathcal C_*$. Continuity and density give
\[
 L_*^{\min}:=\min_{\overline{\mathcal C_R}}L_*
                    =\inf_{\mathcal C_R}L_*.
\]
By Theorem~\ref{thm:consistency_regimes}, $a_b=O_p(1)$ and
$\widetilde k_b^{-1}=O_p(1)$ even when the population distortion is
nonzero. Equation~\eqref{eq:structured_global_bound} gives
$\|\widehat{\bm C}_b\|_F=O_p(1)$. Also
$\widetilde{\bm\Gamma}_b\to_p\bm S_*$ and
$\bm M_b\to_p\bm\Sigma_x\bm C_0$. For each finite $M>0$,
\begin{align*}
 \sup_{\|\bm C\|_F\le M}|L_b^{\rm sm}(\bm C)-L_*(\bm C)|
 &\le\tfrac12 M^2\|\widetilde{\bm\Gamma}_b-\bm S_*\|_{\op}
      +M\|\bm M_b-\bm\Sigma_x\bm C_0\|_F=o_p(1).
\end{align*}
For any fixed $\bm C\in\mathcal C_R$, profiling and nonnegativity give
\[
 L_b^{\rm sm}(\widehat{\bm C}_b)
 \le L_b^{\rm sm}(\bm C)+\lambda_{1,b}\rho_R(\bm C)+\varepsilon_b.
\]
Fix $\eta>0$ and take a fixed $\bm C_\eta\in\mathcal C_R$ with
$L_*(\bm C_\eta)\le L_*^{\min}+\eta$. Tightness and the uniform bound
on balls imply
\[
 0\le L_*(\widehat{\bm C}_b)-L_*^{\min}\le\eta+o_p(1).
\]
Since $\eta$ is arbitrary, the population gap is $o_p(1)$.
For $r>0$ and finite $M$, the compact set
\[
 \{\bm C\in\overline{\mathcal C_R}:\|\bm C\|_F\le M,
                   \operatorname{dist}_F(\bm C,\mathcal C_*)\ge r\}
\]
(if nonempty) has a strictly positive minimum gap above $L_*^{\min}$.
Combining this fact with tightness yields
$\operatorname{dist}_F(\widehat{\bm C}_b,\mathcal C_*)=o_p(1)$.

Finally, for $\bm D=\bm C-\bm C_0$,
\[
 L_*(\bm C)-L_*(\bm C_0)
 =\tfrac12\|\bm S_*^{1/2}\bm D\|_F^2
                         +\langle\bm E_*\bm C_0,\bm D\rangle_F.
\]
This is precisely \eqref{eq:population_target_condition}.
For $\bm C_*\in\mathcal C_*$ the left side is nonpositive, giving
$\lambda_{\min}(\bm S_*)\|\bm C_*-\bm C_0\|_F^2/2
\le\|\bm E_*\bm C_0\|_F\|\bm C_*-\bm C_0\|_F$.
The bias bound and singleton conclusion follow.

For \eqref{eq:consistent_nonzero_distortion}, the off-diagonal perturbation
has zero partial traces over either mode and annihilates $\bm W=\bm e_2^{[4]}$.
Hence $\bm K_*=\bm I_4$ and $\bm S_*=\bm I_4$. The eigenvalues of
$\bm\Sigma_x$ are $1-\epsilon,1+\epsilon,1,1$, so it is positive definite.
With scalar response, $\overline{\mathcal C_1}=\mathcal C_1$ consists of
vectorized matrices of rank at most one. Reshaping $\bm C_*^{\rm lin}$
gives $\operatorname{diag}(1,\epsilon)$. For unit vectors $\bm a,\bm b\in\R^2$
and any $t\in\R$, one has
\begin{align*}
 \|\operatorname{diag}(1,\epsilon)-t\bm a\bm b^\top\|_F^2
 &=1+\epsilon^2+t^2-2t\bm a^\top\operatorname{diag}(1,\epsilon)\bm b\\
 &\ge1+\epsilon^2-(\bm a^\top\operatorname{diag}(1,\epsilon)\bm b)^2
 \ge\epsilon^2.
\end{align*}
Equality in the last inequality forces $\bm a,\bm b$ to be signed first
coordinate vectors, since $\epsilon<1$. Equality in the first then
forces $t\bm a\bm b^\top=\bm e_1^{[2]}(\bm e_1^{[2]})^\top$. The unique population
minimizer is therefore $\bm C_0$, although $\bm E_*\bm C_0\ne\bm0$.
\end{proof}

\begin{proof}[Proof of Corollary~\ref{cor:support}]
Conditionally on the fitted coefficient, independence of the test predictor
gives the first equality in \eqref{eq:prediction_rates}. In particular,
\[
 \tr(\bm\Delta_b^\top\bm\Sigma_x\bm\Delta_b)
 \le\|\bm\Sigma_x\|_{\op}d_b^2,\qquad
 \tr(\bm\Delta_b^\top\bm G_b\bm\Delta_b)
 \le\|\bm G_b\|_{\op}d_b^2.
\]
The second operator norm is $O_p(1)$ under Assumption~\ref{ass:sampling}.
For support recovery,
$\|\widehat{\bm c}_b-\bm c_0\|_\infty\le d_b=O_p(r_b)$.
Thus $\Prob(\|\widehat{\bm c}_b-\bm c_0\|_\infty<\tau_b)\to1$.
On this event, $c_{0j}=0$ implies $|\widehat c_{bj}|<\tau_b$, while
$|c_{0j}|\ge2\tau_b$ implies $|\widehat c_{bj}|>\tau_b$ and
$\sign(\widehat c_{bj})=\sign(c_{0j})$. Both statements hold simultaneously
for all entries, proving the claim.
\end{proof}

\begin{proof}[Proof of Lemma~\ref{lem:mode_variance}]
For one unfolding write $\bm X=\bm X_{i(l)}$, $\bm A=\bm\Sigma_l$,
$\bm B=\bm\Sigma_{-l}$, and $\bm Q=\bm X\bm X^\top$. The array-normal
covariance gives $\E(X_{au}X_{cv})=A_{ac}B_{uv}$, so
$\E Q_{aa'}=A_{aa'}\tr(\bm B)$. By the Gaussian fourth-moment identity,
\begin{align*}
 \operatorname{Cov}(Q_{aa'},Q_{cc'})
 &=\sum_{u,v}\{\E(X_{au}X_{cv})\E(X_{a'u}X_{c'v})+\E(X_{au}X_{c'v})\E(X_{a'u}X_{cv})\}\\
 &=\tr(\bm B^2)(A_{ac}A_{a'c'}+A_{ac'}A_{a'c}).
\end{align*}
Independence divides the covariance by $N_b$ for the average.
Setting $(c,c')=(a,a')$ and summing over $(a,a')$ gives
\[
 \sum_{a,a'}\operatorname{Var}(Q_{aa'})
 =\tr(\bm B^2)\{[\tr(\bm A)]^2+\|\bm A\|_F^2\}.
\]
This establishes \eqref{eq:mode_variance}. Multiplicativity of the trace
under Kronecker products proves the factorization of $r_{\rm col}$.
For eigenvalues $\beta_j\ge0$ of $\bm B$, not all zero,
\[
 \sum_j\beta_j^2\le(\sum_j\beta_j)^2
                      \le (p/K_l)\sum_j\beta_j^2.
\]
Dividing by $\sum_j\beta_j^2$ yields the claimed effective column count
bounds; dividing the Frobenius variance by $[\tr(\bm B)]^2$ gives
\eqref{eq:mode_pooling_effective_size}.
\end{proof}

\begin{proof}[Proof of Proposition~\ref{prop:optimizer_comparison}]
The exact-summary minimizer exists by the factor coercivity argument of
Proposition~\ref{prop:structured_existence}, with $\bm S_b$ replaced by
$\bm G_b$ and $\operatorname{range}(\bm M_b)\subseteq
\operatorname{range}(\bm G_b)$. By \eqref{eq:profile_gap_decomposition},
$\widetilde Q_b(\widehat{\bm C}_b)\le\widetilde Q_b(\bm C_b^*)+
\varepsilon_b^{\rm prof}$. Using the objective difference and
$\bm D_b^*=\widehat{\bm C}_b-\bm C_b^*$, one obtains
\begin{align*}
 Q_b(\widehat{\bm C}_b)-Q_b(\bm C_b^*)
 &\le\varepsilon_b^{\rm prof}-\langle\bm E_b\bm C_b^*,\bm D_b^*\rangle_F
                       -\tfrac12\tr((\bm D_b^*)^\top\bm E_b\bm D_b^*)\\
 &\le\varepsilon_b^{\rm prof}+b_b\eta_W(\bm D_b^*)
                       +\tfrac12\delta_b^-\eta_W(\bm D_b^*)^2.
\end{align*}
The second inequality uses $\bm E_b=\bm Q_W\bm E_b\bm Q_W$ and
$\bm E_b\succeq-\delta_b^-\bm I_p$. By \eqref{eq:optimizer_growth},
this proves \eqref{eq:optimizer_directional_refined}. Since
$\eta_W(\bm D_b^*)\le\|\bm D_b^*\|_F$, the quadratic bound is
\[
 \tfrac12(\mu_b-\delta_b^-)\|\bm D_b^*\|_F^2
                   \le b_b\|\bm D_b^*\|_F+\varepsilon_b^{\rm prof}.
\]
Solving it gives \eqref{eq:optimizer_distance}. For the exact-summary
numerical output, \eqref{eq:optimizer_growth} and its value-gap assumption
give $\mu_b\|\widehat{\bm C}_b^{(o)}-\bm C_b^*\|_F^2/2
\le\varepsilon_b^{(o)}$.
Under the stochastic conditions, \eqref{eq:stat_quadratic_bound} and
$\mu_b^{-1}\le(\mu_b-\delta_b^-)^{-1}$ give both distances as
$o_p(N_b^{-1/2})$, and the triangle inequality proves
\eqref{eq:optimizer_first_order}.

For the stated sufficient case, $\delta_b^-=O_p(N_b^{-1/2})$ and
$\mu_b^{-1}=O_p(1)$ imply $\mu_b>\delta_b^-$ with probability tending
to one and $(\mu_b-\delta_b^-)^{-1}=O_p(1)$. Also
\[
 b_b\le\delta_b\eta_W(\bm C_b^*)
 \le\delta_b\|\bm C_b^*-\bm C_0\|_F=o_p(N_b^{-1/2}),
\]
since $\bm Q_W\bm C_0=\bm0$.
\end{proof}

\begin{proof}[Proof of Proposition~\ref{prop:centered_renewal_rates}]
Write $\bm d_{x,b}=\bar{\bm x}_b-\bm\mu_x$. Global sample centering gives
$\bm y_i-\bar{\bm y}_b=\bm C_0^\top(\bm x_i-\bar{\bm x}_b)
+\bm e_i-\bar{\bm e}_b$. Expanding products yields
\[
 \bm M_b^c=\bm G_b^c\bm C_0+\bm T_b^c,\quad
 \bm T_b^c=\bm T_b^\circ-\bm d_{x,b}\bar{\bm e}_b^\top,\quad
 \bm G_b^c=\bm G_b^\circ-\bm d_{x,b}\bm d_{x,b}^\top,
\]
where $\bm T_b^c=N_b^{-1}\sum_{i\le N_b}(\bm x_i-\bar{\bm x}_b)
(\bm e_i-\bar{\bm e}_b)^\top$. These are
\eqref{eq:centered_score_identity}. By the moment conditions,
$\|\bm d_{x,b}\|_2+\|\bar{\bm e}_b\|_2=O_p(N_b^{-1/2})$; consequently
\[
 \|\bm T_b^c-\bm T_b^\circ\|_F=\|\bm d_{x,b}\|_2\|\bar{\bm e}_b\|_2,
 \qquad
 \|\bm G_b^c-\bm G_b^\circ\|_{\op}=\|\bm d_{x,b}\|_2^2.
\]
Both quantities are $O_p(N_b^{-1})$. The i.i.d. population-centered
variables have finite fourth predictor moment and finite mixed moment,
so $\|\bm T_b^\circ\|_F+\|\bm G_b^\circ-\bm\Sigma_{x,c}\|_{\op}
=O_p(N_b^{-1/2})$. This proves the first two rates in
\eqref{eq:centered_moment_rates} without assuming independence after
sample centering.

Equation~\eqref{eq:completion_local_lipschitz_statistics} applies in
a neighborhood of $\bm\Sigma_{x,c}\succ0$. With probability tending to
one, both $\bm G_b^c$ and $\bm G_b^\circ$ are in this neighborhood and
\[
 \|\bm S_b^c-\bm S_b^\circ\|_{\op}
 \le c_S\|\bm G_b^c-\bm G_b^\circ\|_{\op}=O_p(N_b^{-1}).
\]
It also gives $\|\bm S_b^c-\mathcal S_W(\bm\Sigma_{x,c})\|_{\op}
=O_p(N_b^{-1/2})$. Theorem~\ref{thm:summary_geometry} implies
$\mathcal S_W(\bm\Sigma_{x,c})\succ0$. For separable $\bm\Sigma_{x,c}$,
$\mathcal S_W(\bm\Sigma_{x,c})=\bm\Sigma_{x,c}$, so
$\|\bm S_b^c-\bm G_b^c\|_{\op}=O_p(N_b^{-1/2})$. Under alignment,
$(\bm S_b^c-\bm G_b^c)\bm C_0=(\bm S_b^c-\bm G_b^c)\bm W\bm B_0=\bm0$
for every sample. These prove \eqref{eq:centered_directional_error}.
The slope rates follow from the deterministic comparison bounds via
\eqref{eq:centered_statistical_substitution}. In the population-target proof,
$\bm M_b^c\to_p\bm\Sigma_{x,c}\bm C_0$ and $\bm S_b^c\to_p\bm S_c^*\succ0$,
so the same tightness and uniform-on-balls argument applies. No independence
of the globally sample-centered observations is needed.

For \eqref{eq:centered_prediction_risk}, condition on the fitted quantities
and write $\bm x=\bm\mu_x+(\bm x-\bm\mu_x)$. The cross term vanishes since
$\E_{\bm x}(\bm x-\bm\mu_x)=\bm0$, and
\[
 \widehat{\bm\alpha}_b-\bm\alpha_0+\bm\Delta_b^\top\bm\mu_x
 =\bar{\bm e}_b-\bm\Delta_b^\top\bm d_{x,b}.
\]
Consequently the squared mean term is $O_p(N_b^{-1}+r_b^2N_b^{-1})$,
while the covariance term is bounded by
$\|\bm\Sigma_{x,c}\|_{\op}d_b^2=O_p(r_b^2)$, proving the stated order.
\end{proof}

\begin{proof}[Proof of Proposition~\ref{prop:certificate}]
Condition on the production data and $\bm W$. The matrix $\bm E_b$ is
fixed and the validation vectors $\bm z_j^{(v)}$ remain i.i.d.
$N(\bm0,\bm I_p)$. If $\delta_b=0$, the claim is immediate. Otherwise
choose unit singular vectors $\bm u,\bm v$ with
$\bm u^\top\bm E_b=\delta_b\bm v^\top$. Then
\[
 \|(\bm S_b\bm Z-\bm U_b)_{:j}\|_2
 =\|\bm E_b\bm z_j^{(v)}\|_2
 \ge\delta_b|\bm v^\top\bm z_j^{(v)}|.
\]
The scalars $\bm v^\top\bm z_j^{(v)}$ are i.i.d. $N(0,1)$.
For $c=c_{\alpha,r_v}>0$, the conditional failure probability satisfies
\begin{align*}
 \Prob_{\bm Z}(\overline\delta_b<\delta_b)
 &=\Prob_{\bm Z}\!\left(\max_{j\le r_v}\|\bm E_b\bm z_j^{(v)}\|_2
                               <c\delta_b\right)\\
 &\le\Prob_{\bm Z}\!\left(\max_{j\le r_v}|\bm v^\top\bm z_j^{(v)}|<c\right)
 =[2\Phi(c)-1]^{r_v}=\alpha.
\end{align*}
On the complementary event the deterministic operator bound holds for
all coefficients, including a coefficient chosen using the probes,
provided the construction of $\bm S_b$ is independent of them.
For deterministic analysis times, conditioning on the data and fixed
basis and using the union bound gives
\[
 \Prob_{\bm Z}\!\left(\bigcup_b\{\delta_b>\overline\delta_b(\alpha_b)\}\right)
 \le\sum_b\alpha_b\le\alpha.
\]
No independence across analysis times is required.
\end{proof}

\section{Proofs for asymptotic inference and tangent computation}
\label{app:tangent_inference}

\begin{proof}[Proof of Lemma~\ref{lem:calibration_accuracy}]
Define the calibration criterion
\[
 L_{n_0}^{\rm cal}(\bm u)
 =\frac{1}{2n_0}\sum_{i=1}^{n_0}
 \left\|
 \bm y_i^{\rm cal}
 -\bm C(\bm u)^\top\bm x_i^{\rm cal}
 \right\|_2^2
\]
and its population counterpart
\[
 L^{\rm cal}(\bm u)
 =\frac12\E
 \left\|\bm y_i-\bm C(\bm u)^\top\bm x_i\right\|_2^2.
\]
By the conditional mean-zero condition,
\[
 L^{\rm cal}(\bm u)-L^{\rm cal}(\bm u_0)
 =\frac12
 \left\|
 \bm\Sigma_x^{1/2}
 \{\bm C(\bm u)-\bm C_0\}
 \right\|_F^2.
\]
Since $\bm\Sigma_x\succ0$ and the coefficient map
$\bm c(\bm u)$ is one-to-one, $\bm u_0$ is the
unique population minimizer over $\mathcal U_{\rm cal}$.
The compactness of $\mathcal U_{\rm cal}$, continuity
of the coefficient map and the moment conditions
in Assumption~\ref{ass:sampling} imply
\[
 \sup_{\bm u\in\mathcal U_{\rm cal}}
 \left|L_{n_0}^{\rm cal}(\bm u)
       -L^{\rm cal}(\bm u)\right|
 =o_p(1).
\]
The consistency of the calibration estimator follows:
\(
 \widetilde{\bm u}
 \xrightarrow{\ p\ }\bm u_0.
\)
Since $\bm u_0$ lies in the interior of
$\mathcal U_{\rm cal}$, the first-order condition
\(
 \nabla L_{n_0}^{\rm cal}(\widetilde{\bm u})=\bm0
\)
holds with probability tending to one. Define
\[
 \bm H_{n_0}^{\rm cal}
 =\int_0^1
 \nabla^2 L_{n_0}^{\rm cal}
 \{\bm u_0+t(\widetilde{\bm u}-\bm u_0)\}\,dt.
\]
A Taylor expansion of the gradient gives
\[
 \bm0
 =\nabla L_{n_0}^{\rm cal}(\bm u_0)
 +\bm H_{n_0}^{\rm cal}
  (\widetilde{\bm u}-\bm u_0).
\]
By the moment conditions,
\[
 \nabla L_{n_0}^{\rm cal}(\bm u_0)
 =-\bm J_0^\top
 \frac{1}{n_0}\sum_{i=1}^{n_0}
 \vecop\{\bm x_i^{\rm cal}
          (\bm e_i^{\rm cal})^\top\}
 =O_p(n_0^{-1/2}).
\]
The consistency of $\widetilde{\bm u}$, the $C^2$
regularity of the coefficient map and the convergence
of the empirical moments yield
\[
 \bm H_{n_0}^{\rm cal}
 \xrightarrow{\ p\ }\bm H\succ0.
\]
It follows that
\[
 \widetilde{\bm u}-\bm u_0
 =-(\bm H_{n_0}^{\rm cal})^{-1}
   \nabla L_{n_0}^{\rm cal}(\bm u_0)
 =O_p(n_0^{-1/2})
\]
on an event whose probability tends to one.
Finally, since $N/n_0^2\to0$,
\[
 N^{1/4}\|\widetilde{\bm u}-\bm u_0\|_2
 =O_p\left\{
 \left(\frac{N}{n_0^2}\right)^{1/4}
 \right\}
 =o_p(1).
\]
This establishes \eqref{eq:tangent_pilot_accuracy}.
\end{proof}

\begin{proof}[Proof of Theorem~\ref{thm:tangent_inference}]
Let $a_N=\|\widetilde{\bm u}-\bm u_0\|_2$.
By Lemma~\ref{lem:calibration_accuracy},
\[
 a_N=O_p(n_0^{-1/2})=o_p(N^{-1/4}),
 \qquad
 a_N=o_p(1),\qquad \sqrt N a_N^2=o_p(1).
\]
For the proof, define
\[
 \bm G_N=N^{-1}\sum_{i=1}^N\bm x_i\bm x_i^\top,
 \qquad
 \bm L_N=\bm I_J\otimes\bm G_N,\qquad
 \bm L_*=\bm I_J\otimes\bm\Sigma_x,
\]
and let $\bm c_0=\bm c(\bm u_0)$ and
$\widetilde{\bm c}=\bm c(\widetilde{\bm u})$.
These matrices are not retained by the renewable
inference algorithm. The conditional mean and moment
conditions in Assumption~\ref{ass:sampling} imply
\begin{equation}
 \|\bm L_N-\bm L_*\|_{\op}=O_p(N^{-1/2}),\qquad
 \|\bm t_N\|_2=O_p(N^{-1/2}),\qquad
 \E\vecop(\bm x_i\bm e_i^\top)=\bm0.
 \label{eq:tangent_moment_orders_proof}
\end{equation}
The fourth moment of the predictors ensures the
first bound, while the second follows from
\[
 \E\|\vecop(\bm x_i\bm e_i^\top)\|_2^2
 =\E(\|\bm x_i\|_2^2\|\bm e_i\|_2^2)<\infty.
\]

The Kronecker product and vectorization identities give
\begin{equation}
 \overline{\bm H}_N
 =\widetilde{\bm J}^\top\bm L_N\widetilde{\bm J},
 \qquad
 \overline{\bm g}_N
 =\widetilde{\bm J}^\top
 \{\bm L_N(\bm c_0-\widetilde{\bm c})+\bm t_N\}.
 \label{eq:tangent_exact_identities_proof}
\end{equation}
Choose a closed ball centered at $\bm u_0$ and
contained in $\mathcal U$. By the $C^2$ regularity
of $\bm c$, its first two derivatives are bounded
on this ball. The consistency of the calibration
estimator ensures that $\widetilde{\bm u}$ belongs
to the ball with probability tending to one.
A Taylor expansion at $\widetilde{\bm u}$ gives
\begin{equation}
\begin{aligned}
 \bm c_0-\widetilde{\bm c}
 &=\widetilde{\bm J}
   (\bm u_0-\widetilde{\bm u})+\bm R_N,\qquad
 \|\bm R_N\|_2=O_p(a_N^2),\qquad
 \|\widetilde{\bm J}-\bm J_0\|_{\op}=O_p(a_N).
\end{aligned}
\label{eq:tangent_taylor_proof}
\end{equation}
The last two bounds follow from deterministic Taylor
inequalities on the chosen ball, with constants
independent of $N$.
By \eqref{eq:tangent_exact_identities_proof} and
\eqref{eq:tangent_moment_orders_proof},
\[
 \|\overline{\bm H}_N-\bm H\|_{\op}
 =O_p(a_N+N^{-1/2}),\qquad
 \overline{\bm H}_N\xrightarrow{\ p\ }
 \bm H\succ0.
\]
It follows that $\overline{\bm H}_N\succ0$ with
probability tending to one and
\(
 \|\overline{\bm H}_N^{-1}\|_{\op}=O_p(1).
\)
Moreover,
\[
 \overline{\bm H}_N^{-1}-\bm H^{-1}
 =\overline{\bm H}_N^{-1}
  (\bm H-\overline{\bm H}_N)\bm H^{-1},
\]
which implies
\[
 \|\overline{\bm H}_N^{-1}-\bm H^{-1}\|_{\op}
 =O_p(a_N+N^{-1/2}).
\]
Substituting \eqref{eq:tangent_taylor_proof} into
\eqref{eq:tangent_exact_identities_proof} and using
\eqref{eq:tangent_onestep} yields the exact cancellation
identity
\begin{equation}
 \check{\bm u}_N-\bm u_0
 =\overline{\bm H}_N^{-1}
  \widetilde{\bm J}^\top\bm t_N
 +\overline{\bm H}_N^{-1}
  \widetilde{\bm J}^\top\bm L_N\bm R_N.
 \label{eq:tangent_cancellation_proof}
\end{equation}
The first term on the right-hand side satisfies
\[
 \overline{\bm H}_N^{-1}
 \widetilde{\bm J}^\top\bm t_N
 =\bm H^{-1}\bm J_0^\top\bm t_N
 +O_p(a_NN^{-1/2}+N^{-1}),
\]
whereas the second term is $O_p(a_N^2)$. Hence,
\[
 \check{\bm u}_N-\bm u_0
 =\bm H^{-1}\bm J_0^\top\bm t_N
 +O_p(a_N^2+a_NN^{-1/2}+N^{-1}),
\]
which proves \eqref{eq:tangent_remainder}.
By Lemma~\ref{lem:calibration_accuracy},
the remainder satisfies
\[
 a_N^2+a_NN^{-1/2}+N^{-1}=o_p(N^{-1/2}).
\]
Therefore,
\[
 \check{\bm u}_N-\bm u_0=O_p(N^{-1/2}),
 \qquad
 \sqrt N(\check{\bm u}_N-\bm u_0)
 =\bm H^{-1}\bm J_0^\top\sqrt N\bm t_N+o_p(1).
\]
Since $\mathcal U$ is open and contains $\bm u_0$,
we have $\Prob(\check{\bm u}_N\in\mathcal U)\to1$.
On exceptional events where the one-step estimator
is not well defined, it may be assigned a fixed
value in $\mathcal U$ without affecting the
asymptotic results.

Since
$\vecop(\bm x_i\bm e_i^\top)=\bm e_i\otimes\bm x_i$,
the conditional mean-zero condition gives
\[
 \operatorname{Cov}\{\vecop(\bm x_i\bm e_i^\top)\}
 =\E\{(\bm e_i\bm e_i^\top)\otimes
       (\bm x_i\bm x_i^\top)\}.
\]
By the i.i.d. multivariate central limit theorem,
\[
 \bm J_0^\top\sqrt N\bm t_N
 \xrightarrow{\ d\ }
 \mathcal N(\bm0,\bm V).
\]
Combining this result with the asymptotic linear
representation and applying Slutsky's theorem yields
\[
 \sqrt N(\check{\bm u}_N-\bm u_0)
 \xrightarrow{\ d\ }
 \mathcal N(\bm0,\bm H^{-1}\bm V\bm H^{-1}),
\]
which establishes \eqref{eq:tangent_clt}.
The argument allows conditional heteroskedasticity
and does not require $\bm V$ to be positive definite.

Consider the unpenalized least-squares criterion
based on all production observations,
\[
 L_N(\bm u)
 =\frac{1}{2N}\sum_{i=1}^N
 \|\bm y_i-\bm C(\bm u)^\top\bm x_i\|_2^2.
\]
Let $\bm d(\bm u)=\bm c(\bm u)-\bm c_0$. Then
\begin{equation}
 L_N(\bm u)-L_N(\bm u_0)
 =\tfrac12\bm d(\bm u)^\top
          \bm L_N\bm d(\bm u)
 -\bm t_N^\top\bm d(\bm u).
 \label{eq:local_ls_criterion_proof}
\end{equation}
Its gradient and Hessian are
\begin{align*}
 \nabla L_N(\bm u)
 &=\bm J(\bm u)^\top
   \{\bm L_N\bm d(\bm u)-\bm t_N\},\\
 \nabla^2 L_N(\bm u)
 &=\bm J(\bm u)^\top\bm L_N\bm J(\bm u)
 +\sum_{j=1}^{pJ}
 [\bm L_N\bm d(\bm u)-\bm t_N]_j
 \nabla^2c_j(\bm u).
\end{align*}
Define the population excess criterion by
\(
 L_*(\bm u)
 =\tfrac12\bm d(\bm u)^\top
          \bm L_*\bm d(\bm u).
\)
By Assumption~\ref{ass:chart},
\[
 \nabla^2L_*(\bm u_0)=\bm H\succ0.
\]
The continuity of the population Hessian ensures
the existence of a sufficiently small closed ball
$B$ of radius $r>0$ centered at $\bm u_0$ and
contained in $\mathcal U$, such that
\[
 \nabla^2L_*(\bm u)\succeq c\bm I_d,
 \qquad \bm u\in B,
\]
for some constant $c>0$.
By \eqref{eq:tangent_moment_orders_proof} and the
boundedness of the chart derivatives on $B$,
\begin{equation}
 \sup_{\bm u\in B}
 \|\nabla^2L_N(\bm u)-\nabla^2L_*(\bm u)\|_{\op}
 =O_p(N^{-1/2}).
 \label{eq:local_ls_uniform_hessian_proof}
\end{equation}
Thus, with probability tending to one, $L_N$ is
strongly convex on $B$ with curvature at least $c/2$.
By continuity and compactness, its constrained
minimizer over $B$ exists. For any $\bm u$ on the
boundary of $B$, strong convexity gives
\[
 L_N(\bm u)-L_N(\bm u_0)
 \ge -r\|\bm J_0^\top\bm t_N\|_2+cr^2/4>0
\]
with probability tending to one.
Hence the constrained minimizer lies in the
interior of $B$ and is a local full-data
least-squares minimizer. By strong convexity,
\[
 \|\widehat{\bm u}_N^{\rm LS}-\bm u_0\|_2
 \le (2/c)\|\bm J_0^\top\bm t_N\|_2
 =O_p(N^{-1/2}).
\]
Any consistent local minimizer belongs to the
interior of $B$ with probability tending to one
and therefore coincides with this unique
minimizer on $B$.

The first-order condition and a Taylor expansion
of the gradient give
\[
 \bm0
 =-\bm J_0^\top\bm t_N
 +\bm H_N^{\rm LS}
  (\widehat{\bm u}_N^{\rm LS}-\bm u_0),
\]
where
\[
 \bm H_N^{\rm LS}
 =\int_0^1\nabla^2L_N
 \{\bm u_0+s(\widehat{\bm u}_N^{\rm LS}-\bm u_0)\}
 \,ds.
\]
Equation~\eqref{eq:local_ls_uniform_hessian_proof},
the consistency of $\widehat{\bm u}_N^{\rm LS}$
and the continuity of the population Hessian yield
\[
 \bm H_N^{\rm LS}
 \xrightarrow{\ p\ }\bm H\succ0.
\]
Thus,
\[
 \widehat{\bm u}_N^{\rm LS}-\bm u_0
 =(\bm H_N^{\rm LS})^{-1}\bm J_0^\top\bm t_N
 =\bm H^{-1}\bm J_0^\top\bm t_N+o_p(N^{-1/2}).
\]
Comparison with the asymptotic linear representation
in \eqref{eq:tangent_clt} gives
\[
 \sqrt N(\check{\bm u}_N-\widehat{\bm u}_N^{\rm LS})
 =o_p(1),
\]
which proves \eqref{eq:tangent_ls_equivalence}.
This equivalence concerns the prespecified regular
local coefficient model rather than an arbitrary
global CP least-squares minimizer.

Define
\(
 \bm g_{i0}
 =\bm J_0^\top\vecop(\bm x_i\bm e_i^\top).
\)
The definition of $\bm g_i$ and the local
boundedness of the chart Jacobian imply
\[
 \|\bm g_i-\bm g_{i0}\|_2
 \le
 \|\widetilde{\bm J}-\bm J_0\|_{\op}
 \|\bm x_i\|_2\|\bm e_i\|_2
 +c_1a_N\|\bm x_i\|_2^2
\]
on the chosen ball, for some constant $c_1<\infty$.
Squaring and averaging yields
\begin{align*}
 &N^{-1}\sum_{i=1}^N
 \|\bm g_i-\bm g_{i0}\|_2^2
 \le
 2\|\widetilde{\bm J}-\bm J_0\|_{\op}^2
 N^{-1}\sum_{i=1}^N
 \|\bm x_i\|_2^2\|\bm e_i\|_2^2
 +
 2c_1^2a_N^2N^{-1}\sum_{i=1}^N
 \|\bm x_i\|_2^4
 =o_p(1),
\end{align*}
where the last equality follows from
\eqref{eq:tangent_taylor_proof}, the consistency
of the calibration estimator and the moment
conditions in Assumption~\ref{ass:sampling}.
By the law of large numbers,
\[
 N^{-1}\sum_{i=1}^N\|\bm g_{i0}\|_2^2=O_p(1),
 \qquad
 N^{-1}\sum_{i=1}^N\bm g_{i0}\bm g_{i0}^\top
 \xrightarrow{\ p\ }\bm V.
\]
For any vectors $\bm a$ and $\bm b$,
\[
 \|\bm a\bm a^\top-\bm b\bm b^\top\|_{\op}
 \le\|\bm a-\bm b\|_2
       (\|\bm a\|_2+\|\bm b\|_2).
\]
Applying this inequality and the Cauchy--Schwarz
inequality gives
\begin{align*}
 &\left\|
 N^{-1}\sum_{i=1}^N
 (\bm g_i\bm g_i^\top-\bm g_{i0}\bm g_{i0}^\top)
 \right\|_{\op}\\
 &\quad\le
 \left\{N^{-1}\sum_{i=1}^N
 \|\bm g_i-\bm g_{i0}\|_2^2\right\}^{1/2}
 \left\{N^{-1}\sum_{i=1}^N
 (\|\bm g_i\|_2+\|\bm g_{i0}\|_2)^2\right\}^{1/2}
 =o_p(1).
\end{align*}
It follows that
\[
 N^{-1}\bm V_N^{\rm tan}
 \xrightarrow{\ p\ }\bm V.
\]
Moreover, \eqref{eq:tangent_exact_identities_proof}
and the consistency of the calibration estimator
imply $\overline{\bm g}_N=o_p(1)$. Hence,
\[
 \widehat{\bm V}_N
 =N^{-1}\bm V_N^{\rm tan}
 -\overline{\bm g}_N\overline{\bm g}_N^\top
 \xrightarrow{\ p\ }\bm V.
\]
Since
$\overline{\bm H}_N\xrightarrow{\  p\ }\bm H\succ0$,
the continuous mapping theorem yields
\[
 \widehat{\bm\Omega}_N
 \xrightarrow{\ p\ }
 \bm H^{-1}\bm V\bm H^{-1}=\bm\Omega.
\]
In addition, the identity
\[
 \widehat{\bm V}_N
 =N^{-1}\sum_{i=1}^N
 (\bm g_i-\overline{\bm g}_N)
 (\bm g_i-\overline{\bm g}_N)^\top\succeq0
\]
establishes its finite-sample positive semidefiniteness.

A Taylor expansion of $\bm c(\check{\bm u}_N)$
at $\bm u_0$ gives
\[
 \sqrt N\{\bm c(\check{\bm u}_N)-\bm c_0\}
 =\bm J_0\sqrt N(\check{\bm u}_N-\bm u_0)+o_p(1).
\]
By \eqref{eq:tangent_clt} and Slutsky's theorem,
\[
 \sqrt N\{\vecop(\check{\bm C}_N)-\vecop(\bm C_0)\}
 \xrightarrow{\ d\ }
 \mathcal N(\bm0,\bm\Xi),
 \qquad
 \bm\Xi=\bm J_0\bm\Omega\bm J_0^\top.
\]
The continuity of $\bm J$ and the consistency of
$\check{\bm u}_N$ imply
\[
 \check{\bm J}_N
 =\bm J(\check{\bm u}_N)
 \xrightarrow{\ p\ }\bm J_0.
\]
Combining this result with the consistency of
$\widehat{\bm\Omega}_N$ yields
\[
 \widehat{\bm\Xi}_N
 =\check{\bm J}_N\widehat{\bm\Omega}_N
  \check{\bm J}_N^\top
 \xrightarrow{\ p\ }\bm\Xi.
\]
This establishes \eqref{eq:tangent_coefficient_clt}.
For any fixed contrast $\bm a\in\R^{pJ}$ satisfying
$\bm a^\top\bm\Xi\bm a>0$, Slutsky's theorem gives
\[
 \frac{
 \sqrt N\,\bm a^\top
 \{\vecop(\check{\bm C}_N)-\vecop(\bm C_0)\}
 }{
 \sqrt{\bm a^\top\widehat{\bm\Xi}_N\bm a}
 }
 \xrightarrow{\ d\ }\mathcal N(0,1).
\]
The stated asymptotic coverage probability
$1-\alpha$ follows immediately.
\end{proof}

Let $\bm Z_{i0}=(\bm I_J\otimes\bm x_i^\top)\bm J_0$,
$\bm Z_{i0}^{\rm aug}=[\bm I_J,\bm Z_{i0}]$ and
$\bm A=\E\bm Z_{i0}$. The augmented population curvature
and its intercept Schur complement are
\begin{equation}
 \bm H^{\rm aug}
 =\begin{pmatrix}
 \bm I_J&\bm A\\
 \bm A^\top&\bm H
 \end{pmatrix},
 \qquad
 \bm H-\bm A^\top\bm A
 =\bm J_0^\top
 (\bm I_J\otimes\bm\Sigma_{x,c})\bm J_0.
 \label{eq:tangent_intercept_schur_proof}
\end{equation}
Thus $\bm H^{\rm aug}\succ0$ if and only if its
Schur complement is positive definite.

For the augmented parameter
$\bm v=(\bm\alpha^\top,\bm u^\top)^\top$,
define the joint calibration estimator by least squares
over a prespecified compact parameter set containing
the true parameter in its interior.
Under the corresponding identifiability, moment and
curvature conditions, Lemma~\ref{lem:calibration_accuracy}
and Theorem~\ref{thm:tangent_inference} extend to the
augmented model. The joint asymptotic covariance is
\[
 \bm\Omega^{\rm aug}
 =(\bm H^{\rm aug})^{-1}
 \bm V^{\rm aug}
 (\bm H^{\rm aug})^{-1},
 \qquad
 \bm V^{\rm aug}
 =\E\{(\bm Z_{i0}^{\rm aug})^\top
 \bm e_i\bm e_i^\top\bm Z_{i0}^{\rm aug}\}.
\]
The slope block of $(\bm H^{\rm aug})^{-1}$ is the
inverse of the Schur complement in
\eqref{eq:tangent_intercept_schur_proof}.
No independence assumption on sample-centred
observations is required.

For $D\ge3$, consider a prespecified representation
with $R$ nonzero CP components. Normalising a nonzero
pivot entry in each of the first $D-1$ factor vectors
of every component and fixing a local component
ordering gives
\[
 d=R\left(\sum_{d'=1}^D I_{d'}-D+1\right)
\]
free coordinates. The reconstruction map is polynomial
in these coordinates. If its Jacobian has full column
rank at $\bm u_0$, the inverse function theorem applied
to a nonsingular $d\times d$ row minor yields a
one-to-one local parameterisation. Thus regularity
requires full Jacobian rank in addition to pivot
normalisation. For $D=2$, a regular rank-$R$ matrix
chart has dimension $R(I_1+I_2-R)$.

For the normalised CP coordinates, let
$\bm f_{d'r}=\bm F_{d'}[:,r]$. The derivative associated
with a free coordinate $F_{d'}[k,r]$ is
\begin{equation}
 \frac{\partial\cB}{\partial F_{d'}[k,r]}
 =\bm f_{1r}\circ\cdots\circ\bm f_{d'-1,r}
 \circ\bm e_k^{[I_{d'}]}
 \circ\bm f_{d'+1,r}\circ\cdots\circ\bm f_{Dr}.
 \label{eq:cp_tangent_derivative_proof}
\end{equation}
Each column of the tangent design $\bm Z_i$ is
obtained by contracting the corresponding derivative,
evaluated at the calibration estimator, with $\cX_i$
over the predictor modes. Hence the dense
$pJ\times d$ Jacobian need not be formed.

Let $\bm z_{ij}^{\rm row}\in\R^d$ denote the transpose
of the $j$th row of $\bm Z_i$. The identities
\[
 \bm Z_i^\top\bm Z_i
 =\sum_{j=1}^J
 \bm z_{ij}^{\rm row}(\bm z_{ij}^{\rm row})^\top,
 \qquad
 \bm g_i=\sum_{j=1}^Jr_{ij}\bm z_{ij}^{\rm row}
\]
allow the tangent summaries to be accumulated row by
row without storing the full tangent design.
The persistent storage is
$O(d^2+R\sum_{d'=1}^D I_{d'})$, and a conservative
per-observation operation bound is
$O\{(R+d)(Lp+MJ)+Jd^2\}$.
For contrast variance estimation, the adjoint action
$\check{\bm J}_N^\top\bm a$ is computed directly
using \eqref{eq:cp_tangent_derivative_proof}, without
forming the $pJ\times pJ$ covariance matrix.

\bibliographystyle{plainnat}
\bibliography{reference}

\end{document}